\documentclass[letterpaper]{article}

\ifdefined\aaaianonymous
    \usepackage[submission]{aaai2027}
\else
    \usepackage[preprint]{aaai2027}
\fi

\usepackage[hyphens]{url}
\usepackage{graphicx}
\usepackage{natbib}
\usepackage{caption}
\usepackage{algorithm}
\usepackage{algorithmic}

\usepackage{newfloat}
\usepackage{listings}
\DeclareCaptionStyle{ruled}{labelfont=normalfont,labelsep=colon,strut=off}
\floatstyle{ruled}
\newfloat{listing}{tb}{lst}{}
\floatname{listing}{Listing}

\usepackage{amsmath}
\usepackage{amssymb}
\usepackage{amsfonts}
\usepackage{booktabs}
\usepackage{multirow}
\usepackage{subcaption}
\usepackage{xcolor}
\usepackage{colortbl}
\definecolor{dpos}{RGB}{0,128,116}
\definecolor{dneg}{RGB}{192,64,42}
\newcommand{\dshtint}[2]{%
  \edef\dshD{\fpeval{#2-(#1)}}%
  \edef\dshT{\fpeval{min(32,max(3,round(abs(\dshD)*1.6)))}}%
  \edef\dshC{\ifdim\dshD pt<0pt \noexpand\cellcolor{dneg!\dshT}\else
  \ifdim\dshD pt>0pt \noexpand\cellcolor{dpos!\dshT}\fi\fi}\dshC}
\DeclareRobustCommand{\dkey}[2]{{\setlength{\fboxsep}{1.2pt}\colorbox{#1!32}{#2}}}
\newcommand{\dsh}[2]{\dshtint{#1}{#2}#2}
\newcommand{\dshb}[2]{\dshtint{#1}{#2}\textbf{#2}}

\definecolor{seargray}{gray}{0.55}

\definecolor{searq}{RGB}{0,95,106}
\definecolor{seark}{RGB}{178,52,44}
\definecolor{searv}{RGB}{184,134,11}
\definecolor{searm}{RGB}{232,114,12}
\definecolor{searz}{RGB}{214,51,132}

\usepackage{xspace}
\newcommand{\sear}{SEAR-VLM\xspace}
\newcommand{\searsig}{SEAR-SigLIP2\xspace}
\newcommand{\searclip}{SEAR-CLIP\xspace}
\newcommand{\seardino}{SEAR-DINOv3\xspace}
\newcommand{\searevaclip}{SEAR-EVA-CLIP\xspace}
\newcommand{\strap}{STRAP\xspace}
\newcommand{\strapfull}{STructured Region Annotations single Pass (\strap)\xspace}

\usepackage[nolist]{acronym}

\acrodef{VLM}{vision--language model}
\acrodef{MLLM}{multimodal large language model}
\acrodef{LLM}{large language model}
\acrodef{ViT}{Vision Transformer}

\acrodef{MAP}{multi-head attention pooling}
\acrodef{GAP}{global average pooling}
\acrodef{AMG}{automatic mask generation}
\acrodef{LET}{localized embedding token}

\acrodef{OOD}{out-of-distribution}
\acrodef{GT}{ground-truth}
\acrodef{IoU}{intersection over union}
\acrodef{mIoU}{mean intersection over union}
\acrodef{AP}{average precision}
\acrodef{mAP}{mean average precision}
\acrodef{MRR}{mean reciprocal rank}
\acrodef{REC}{referring-expression comprehension}

\acrodef{VG}{Visual Genome}

\usepackage[capitalise,noabbrev]{cleveref}

\crefname{appendix}{appendix}{appendices}
\Crefname{appendix}{Appendix}{Appendices}

\newcommand{\suppsecentry}[2]{\smallskip\noindent\hbox to\columnwidth{\textbf{\labelcref{#1}\hspace{0.7em}#2}\ \dotfill\ \pageref{#1}}\par}
\newcommand{\suppsubentry}[2]{\noindent\hbox to\columnwidth{\hspace*{1.4em}\labelcref{#1}\hspace{0.7em}#2\ \dotfill\ \pageref{#1}}\par}

\makeatletter
\let\AC@undonewlabel@orig\AC@undonewlabel
\renewcommand*\AC@undonewlabel[1]{%
  \AC@undonewlabel@orig{#1}\AC@undonewlabel@orig{#1@cref}}
\makeatother

\usepackage{multibib}
\newcites{supp}{Supplementary References}

\ifdefined\aaaianonymous
    \title{\sear: Semantic Embedding for Any Region\\
    Learned with Structured MLLM Annotations}
\else
    \title{\sear: Semantic Embedding for Any Region\\
    Learned with Structured MLLM Annotations}
\fi

\author{
    Klara Janouskova\equalcontrib,
    Zuzana Moravcikova\equalcontrib,
    Nikita Kisel,
    Jiri Matas
}
\affiliations{
    Visual Recognition Group, Faculty of Electrical Engineering\\
    Czech Technical University in Prague\\
    \{janoukl1, moravzu5, kiselnik, matas\}@fel.cvut.cz
}

\begin{document}

\maketitle

\begin{abstract}
We introduce \textbf{\sear}, which turns a pretrained \ac{VLM} into a region encoder by conditioning its pooling head on the query region. Each image
is encoded once, after which the supplied
boxes or masks restrict pooling attention over its cached patch tokens to
produce embeddings in the pretrained image--text space.
To supply its supervision, we
introduce \textbf{\strapfull} dataset. A single pass of an open-weight \ac{MLLM}
returns a machine-readable record that jointly localizes and describes the
objects in each image, avoiding multi-stage annotation pipelines. We
annotate 2M web images with no human labels.\footnote{Code and data: \url{https://klarajanouskova.github.io/SEAR-VLM}}
When finetuning only the pooling head,
\searsig  improves over the frozen SigLIP2 readout
on five fine-grained benchmarks
by 15.2 percentage points on average and by 11.8 percentage points on seven
open-vocabulary region-recognition benchmarks. We also apply \sear to DINOv3 and CLIP, outperforming all evaluated region embedding methods.

\end{abstract}

\acresetall

\section{Introduction}
\label{sec:intro}

\begin{figure}[!t]
    \centering
    \includegraphics[width=\columnwidth]{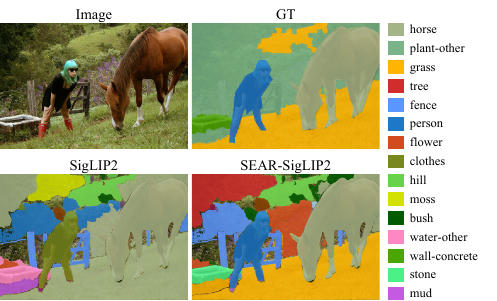}
    \caption{\textbf{\sear encodes the image once and gives every region a text-aligned embedding.}
    All class-agnostic SAM2 masks share that pass and are classified zero-shot on COCO-Stuff$_{171}$.
    \searsig gains $14.9$ \acs{mIoU} over the frozen SigLIP2 readout, see \Cref{tab:recognition}.}
    \label{fig:teaser-ovseg}
\end{figure}

\begin{figure}[!t]
    \centering
    \includegraphics[width=\columnwidth]{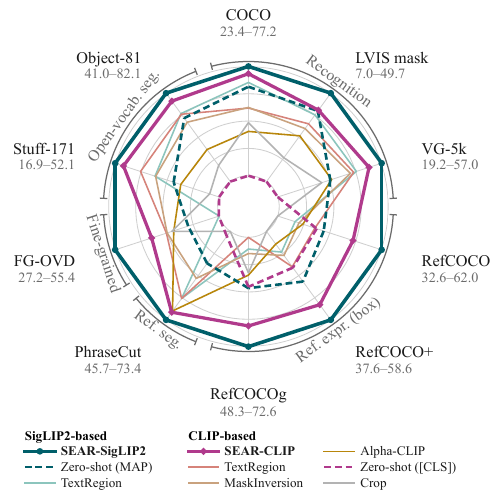}
    \caption{\textbf{\sear performance} on 5 tasks and 10 benchmarks.
    The outer ring indicates top performance, achieved by \searsig everywhere. Benchmark names with min-max values of its main metric are on the outside.
    \searclip outperforms all baselines with the same backbone.
    Published methods, including the SOTA, are named for the tower they read out.
    Zero-shot MAP and [CLS] pooling are ablations,  implementing \sear method with no finetuning.
    Crop has no LVIS mask run, so its LVIS vertex is the box-conditioned score.
    }
    \label{fig:teaser}
\end{figure}

Many core vision tasks deal with regions rather than
with the whole image; consider
e.g., segmentation~\citep{lvis}, detection~\citep{voc}, counting~\citep{counting},
caption grounding~\citep{refcoco}, region captioning~\citep{densecap}, region retrieval~\citep{rretrieval},
 and object interaction understanding~\citep{hointeraction}.
Regions also play a role in localized text-driven editing~\citep{tdediting} and layout-conditioned
generation~\citep{gligen}.
Embodied agents ground language instructions in
the object regions they act on, and region-level retrieval underlies
annotation and data curation at scale~\citep{datacomp}.

For all these tasks in an open-vocabulary setting, the standard approach includes computing a dot product, or other similarity, of region embeddings with task-dependent text embeddings.
Contrastive \acp{VLM} such as
CLIP~\citep{clip} and SigLIP~\citep{siglip} have been trained
to provide such aligned embeddings.
Their objectives focus on an embedding that is a single global vector pooled over all tokens.
Descriptors for an arbitrary region are therefore not explicitly optimized for.

Recent \acp{VLM} do include local objectives:
self-distillation in TIPS~\citep{tips}, masked predictions and a location-aware captioning
decoder~\citep{locca} in SigLIP2~\citep{siglip2}.
These objectives act either at
\emph{token} level, or through a
separate autoregressive decoder predicting text tokens. The
pooling operator is not trained to map a region to a single
text-aligned vector.

Many strategies have
been proposed to bridge this gap.
Most training-free readouts derive region embeddings from post-encoder \ac{VLM}
features by attention surgery or iterative test-time optimization~\citep{maskclip,textregion,maskinversion}, but remain constrained to representations learned from image-level supervision;
while input-conditioned methods require a per-region encoder pass~\citep{redcircle}.

Other methods explicitly finetune \acp{VLM} for region-text alignment.
Alpha-CLIP~\citep{alphaclip}, PixCLIP~\citep{pixclip} and SteerViT~\citep{steervit} condition the
visual encoder on a mask or text query, requiring a separate
forward pass for each query.
RegionCLIP~\citep{regionclip} and CLOC~\citep{cloc} instead reuse shared image
features across regions, but both are limited to rectangular regions. CLOC further relies on a partly proprietary,
multi-stage pseudo-labeling pipeline and its weights are unreleased.
None explores recent backbones like  SigLIP2~\citep{siglip2} and DINOv3~\citep{dinov3}.

State-of-the-art open-vocabulary localization is achieved by models such as SAM3~\citep{sam3} and OWLv2~\citep{owlv2}, but these  tie semantic queries to object proposals, either mask or box, and do not provide a mapping of an
arbitrary user-specified region to a reusable text-aligned embedding. Moreover, SAM3 performs
concept-specific decoding, so its inference cost grows with the number of
text queries.

We propose \sear, which turns a pretrained \ac{VLM} into a region encoder by
conditioning its post-encoder pooling on a box or mask. Each region gets one
text-aligned embedding (\Cref{fig:teaser-ovseg}).
The image backbone and the text embedding space stay fixed. This allows retention of the original global-alignment head, yielding both region and whole-image embeddings in a single encoder inference pass. With SigLIP2-L, each extra region costs
only ${\sim}0.06$\,ms on an A100 GPU,
compared with $7.1$\,ms for per-region re-encoding
(\Cref{sec:results-runtime}).
Alternatively, to further boost region-level performance, the visual backbone can be LoRA~\citep{lora} adapted.
We instantiate \sear primarily on SigLIP2, but the recipe needs only patch
tokens and a trainable
pooling operator. We show auxiliary experiments with CLIP and DINOv3.

We further introduce a new data-annotation pipeline to facilitate region-level finetuning.
\strapfull
operates in a single \ac{MLLM} pass, unlike prior methods~\citep{kosmos2,glamm,grain,pixclip}.
For each image, it produces a list of structured
object-centric annotations alongside full-image properties.
Each object is localized with a bounding box and annotated with a rich set of
structured fields, including hierarchical labels, a free-form description,
and confusable categories for training-time hard negatives. We train on 2M Qwen3.6-35B-A3B~\citep{qwen36}-annotated images from the public CC3M~\citep{cc3m} and
DataComp-1B~\citep{datacomp} corpora, and we will release the annotations together
with the prompt and schema used to generate them.

Across the evaluated benchmarks, \sear trained on \strap achieves
state-of-the-art performance among region-\acs{VLM} methods
(\Cref{fig:teaser}), consistently outperforming both training-free SigLIP2
readouts and previously trained region encoders. It remains competitive with
specialized localization models.

\textbf{Our contributions are:}
\begin{itemize}
  \item \sear, a region encoder that produces
        text-aligned embeddings for arbitrary masks.
        By pooling regions from shared patch tokens, it encodes an image only
        once and supports efficient parallel region readout. We demonstrate the
        approach with SigLIP2, CLIP, and DINOv3.

  \item \strap, a structured region-annotation dataset.
        Its annotations are generated by a single-pass
        \ac{MLLM} prompting procedure, replacing
        multi-stage pipelines based on separate captioning, parsing, and
        localization components. We release the 2M image dataset and the
        annotations.

  \item We establish state-of-the-art performance on open-vocabulary region
        recognition by a large margin.
    \item We show a pretrained SigLIP2 is a strong initialization for a region encoder -
        region-text supervision, not backbone modification, unlocks it, and beats all baselines while requiring $100\times$ less compute
        per-region than methods that condition pre-encoder.
\end{itemize}

\section{Related Work}
\label{sec:related}

We review the work closest to \sear and \strap: methods that map regions
into the shared image--text embedding space of contrastive \acp{VLM}, and
annotation pipelines that produce region--text supervision at scale.

\noindent\textbf{Training-free approaches.}
ReCLIP~\citep{reclip} isolates each region by cropping it or blurring its
surroundings, while red-circle prompting~\citep{redcircle} marks it with a
red circle. Both modify the input and require one encoder pass per region.
MaskInversion~\citep{maskinversion} encodes the image once, but optimizes each
region embedding at test time until its explainability map~\citep{legrad}
matches the mask. MaskCLIP~\citep{maskclip} bypasses the final attention
pooling and treats each patch's value projection as a dense, text-aligned
feature. Building on this, TextRegion~\citep{textregion} pools final-layer value
projections within a supplied mask to produce one token per region. All these
methods are demonstrated with CLIP, and only TextRegion also supports
SigLIP2.

Like TextRegion, \sear pools region tokens from post-encoder patch
features, requiring neither per-region image re-encoding nor test-time
optimization. Unlike TextRegion, \sear trains this readout directly with
region--text supervision.

\noindent\textbf{Trained methods.} Alpha-CLIP~\citep{alphaclip} and PixCLIP~\citep{pixclip} inject a spatial
mask before the visual encoder, using an additional image channel and a
parallel mask-embedding layer, respectively.
RegionCLIP~\citep{regionclip} and CLOC~\citep{cloc}
reuse encoded image features but accept only box prompts. RegionCLIP uses
RoIAlign over CLIP's earlier convolutional backbones, whereas CLOC jointly
processes each box and all patch tokens with a transformer prompter,
incurring quadratic attention cost per region.
CLOC's weights are
not publicly available. FineCLIP~\citep{fineclip} and CLIPSelf~\citep{clipself}
finetune the backbone for dense features.

In contrast, \sear supports both boxes and arbitrary masks, reuses cached
patch features, and pools each region in linear time by adapting the
pretrained pooling head.

\noindent\textbf{Annotation pipelines.} Web-scale \ac{VLM} datasets pair
images with noisy or weakly aligned text.
DreamLIP~\citep{dreamlip} and Recap-DataComp~\citep{recapdatacomp} use
\acp{MLLM} to re-caption 30M and 1.3B images, but their captions stay
free-form and image-level, without region--text pairs.

Region-level supervision typically relies on multi-stage pipelines.
GrIT~\citep{kosmos2} grounds noun phrases extracted from captions.
GranD~\citep{glamm} chains tagging, detection, segmentation, captioning,
and language-model stages to produce 810M region annotations over 11M
images. OWL-ST~\citep{owlv2} scales detector self-training to over one
billion pseudo-labels. GRAIN~\citep{grain} describes the primary subject
via two-stage \ac{MLLM} prompting and localizes the descriptions with
OWLv2, mainly to improve global rather than region representations.
PixCLIP~\citep{pixclip} builds LongGRIT with several large models that
generate, validate, contextualize, and merge object descriptions into
1.5M long-form mask--text pairs.

In contrast, \strap uses a single invocation of the open-weight
Qwen3.6-35B-A3B~\citep{qwen36} with a fixed prompt and schema, producing a
machine-readable record that binds each object localization to semantic
labels. This avoids the cross-model matching, detector thresholds, and
corpus-specific retuning of multi-stage pipelines.

\section{Method}
\label{sec:method}

\begin{figure*}[t]
    \centering
    \includegraphics[width=\textwidth]{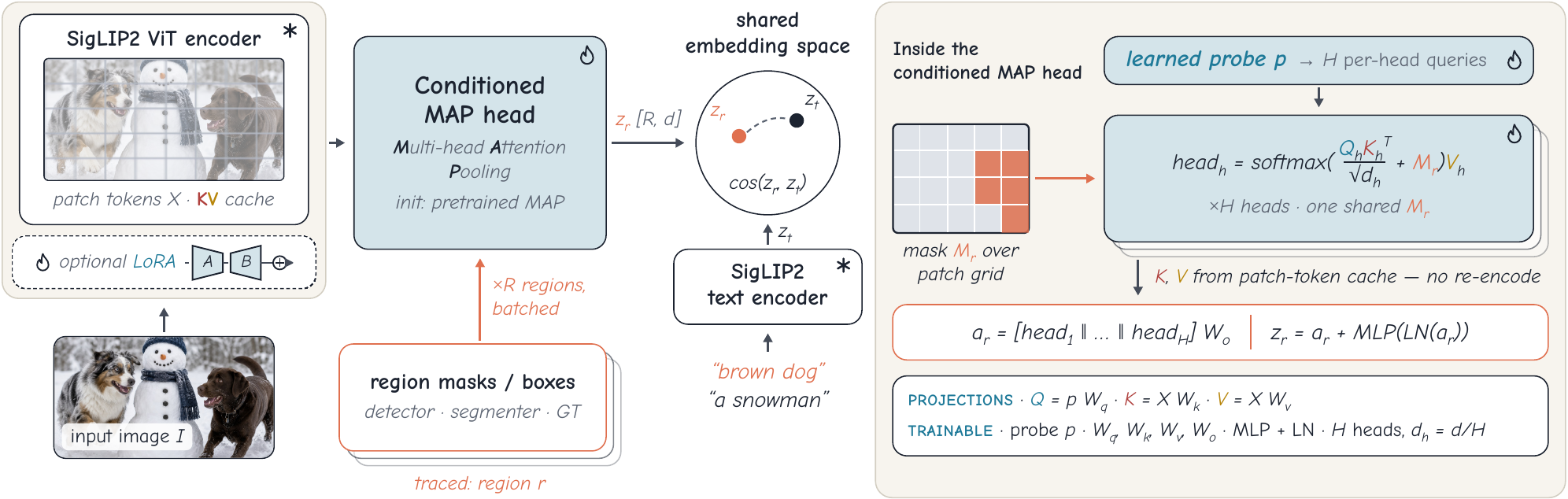}
    \caption{\textbf{The \sear pipeline.}
     instantiated on SigLIP2 --  \searsig.
    A by default frozen ViT encoder maps the input image to patch
    tokens in a single pass, caching the output keys and values. The
    readout is  the SigLIP2 pretrained MAP head, left architecturally unchanged (no new parameters).
    The sole addition is a conditioning on the query region: an additive attention
    mask $\mathbf{M}_r$ keeps the in-region logits and sets the off-region ones to
    $-\infty$. This is equivalent to dropping the off-region tokens and pooling
    over the region alone, but allows for efficient inference:
    The $R$ region masks of an image (from a detector, a segmenter, a user, or
    ground truth) are pooled in one batched pass of this \emph{trainable}
    conditioned head, reusing the cached keys and values with no re-encoding.
    Region embedding $\mathbf{z}_r$ shares the  space with
    the \emph{frozen} SigLIP2 text tower and it is directly scored against region text embeddings
    (e.g., ``brown dog''). LoRA finetuning of the ViT is optional and adds a little. The
    \searclip and \seardino instantiations are described in
    \Cref{sec:supp-crossbackbone}.}
    \label{fig:method_pipeline}
\end{figure*}

\sear adapts the final pooling of a pretrained contrastive \ac{VLM} into a
region readout (\Cref{fig:method_pipeline}). The  \ac{VLM} has an image encoder
$f_i$ which maps an image $x$ to $N$ patch tokens
$\mathbf{X} = f_i(x) \in \mathbb{R}^{N \times d}$, a pooling operator $m$ that reduces a set of patch tokens to a single
$d$-dimensional embedding, and a text encoder $f_t$ that maps a string into the
same space. A query region
$\textcolor{searm}{r}$ is an arbitrary binary mask and is
consumed by $m$ alone: $f_i$ runs once per image, and each of an image's
$R$ query regions adds only one lightweight pooling pass, batched across
regions, with no backward pass and no crop re-encoding. Recognizing a
region therefore means scoring its embedding against arbitrary text.

\subsection{Backbone}
\label{sec:backbone}

We instantiate \sear on SigLIP2~\citep{siglip2}, one of the strongest openly
available contrastive \acp{VLM} and known for the quality of its dense
features. Its family is the standard vision tower of current \acp{MLLM},
SigLIP2 itself in Qwen3-VL~\citep{qwen3vl} and SigLIP in
Gemma~3~\citep{gemma3}, SmolVLM~\citep{smolvlm} and
LLaVA-OneVision~\citep{llavaonevision}.
\sear needs only a pooling operator over patch tokens whose inputs can be
restricted to a subset of them, and a text encoder aligned with its output.
Current contrastive \acp{VLM} satisfy this.
\Cref{sec:supp-crossbackbone} instantiates \sear on the CLS-token
backbones CLIP~\citep{clip} and DINOv3~\citep{dinov3,dinotxt}.

\subsection{Region Readout}
\label{sec:architecture}

The pooling operator $m$ is SigLIP2's pretrained \acf{MAP} head with one
modification: restricting attention to the query region, using an
additive attention mask~\citep{transformer}.
Inside $m$, the learned probe $\mathbf{p}$ forms the query, while keys
and values are projected from the cached patch tokens $\mathbf{X}$, so
no region is ever re-encoded. Attention head $h$ of $H$ has width
$d_h = d/H$ and its own projections:
$\textcolor{searq}{\mathbf{Q}_h} = \mathbf{p}\mathbf{W}_q^h$,
$\textcolor{seark}{\mathbf{K}_h} = \mathbf{X}\mathbf{W}_k^h$,
$\textcolor{searv}{\mathbf{V}_h} = \mathbf{X}\mathbf{W}_v^h$. The region
enters as an additive attention mask $\textcolor{searm}{\mathbf{M}_r}$
shared by all $H$ heads, with
$(\textcolor{searm}{\mathbf{M}_r})_j = 0$ for
$j \in \mathcal{P}(\textcolor{searm}{r})$, the set of patches the
region covers, and $-\infty$ otherwise. The head outputs are
concatenated and projected out:
\begin{align}
    \mathrm{head}_h &= \mathrm{softmax}\!\left(
    \frac{\textcolor{searq}{\mathbf{Q}_h}\,
    \textcolor{seark}{\mathbf{K}_h}^{\top}}{\sqrt{d_h}}
    + \textcolor{searm}{\mathbf{M}_r} \right)
    \textcolor{searv}{\mathbf{V}_h},
    \label{eq:maskpool} \\
    \mathbf{a}_r &= \mathrm{Concat}(\mathrm{head}_1, \dots,
    \mathrm{head}_H)\,\mathbf{W}_o.
    \label{eq:mapconcat}
\end{align}
A residual block then yields the region embedding
$\textcolor{searz}{\mathbf{z}_r} = \mathbf{a}_r +
\mathrm{MLP}(\mathrm{LN}(\mathbf{a}_r))$. Because $\mathbf{z}_r$ leaves
$m$ in the shared image--text space, it is $\ell_2$-normalized and
scored directly against the text embedding $f_t(t)$.
We finetune $m$ in place. Where whole-image capabilities also matter, a
copy of $m$ can be trained instead, leaving the whole-image embedding
$m(\mathbf{X})$ untouched.

The patch set $\mathcal{P}(\textcolor{searm}{r})$ holds the patches that
$\textcolor{searm}{r}$ overlaps by at least $\tau = 0.25$ of their area,
$\mathcal{P}(\textcolor{searm}{r}) = \{\, j : |b_j \cap
\textcolor{searm}{r}| / |b_j| \ge \tau \,\}$, where $b_j$ is the image
area of patch $j$. Boxes and masks are handled identically. If no patch
qualifies, $\mathcal{P}(\textcolor{searm}{r})$ falls back to the patches that the
bounding box of $\textcolor{searm}{r}$ intersects.

\subsection{Training Objective}
\label{sec:objective}

A training batch holds $B$ regions pooled across images, each paired
with one positive text. The regions and their texts come from the
structured annotations of \Cref{sec:annotation}. A single readout covers
both basic-level naming and fine-grained description, unlike
TIPSv2~\citep{tipsv2}, which pretrains one per caption source.
We extend the batch text queries with $C$ negative-only texts, the
\emph{confusable-with} categories of the batch regions in \strap. Each
region is scored against $B{+}C$ texts: its own positive, the $B{-}1$
positives of the other batch regions, and the $C$ hard negatives.
With region embedding $\mathbf{z}_r^{i}$ and frozen text embedding
$\mathbf{z}_t^{j}$, we reuse the pairwise sigmoid objective of
SigLIP2~\citep{siglip2}, with scale $s$ and bias $\beta$ initialized from
the pretrained model:
\begin{equation}
    \mathcal{L} = -\frac{1}{B(B{+}C)} \sum_{i=1}^{B} \sum_{j=1}^{B+C}
    \log \sigma\!\left( y_{ij} \left( s\,
    {\mathbf{z}_r^{i}}^{\!\top} \mathbf{z}_t^{j}
    + \beta \right) \right),
    \label{eq:region}
\end{equation}
where $y_{ij} = +1$ for the matched pair $i = j$ and $y_{ij} = -1$
otherwise. Positives stay on the diagonal. The batch negatives include
the texts of regions from the same image.
\Cref{sec:supp-experiments} ablates the hard-negative columns.

\section{Structured \acs{MLLM} Annotation}
\label{sec:annotation}

\begin{figure*}[!t]
    \centering
    \includegraphics[width=\textwidth]{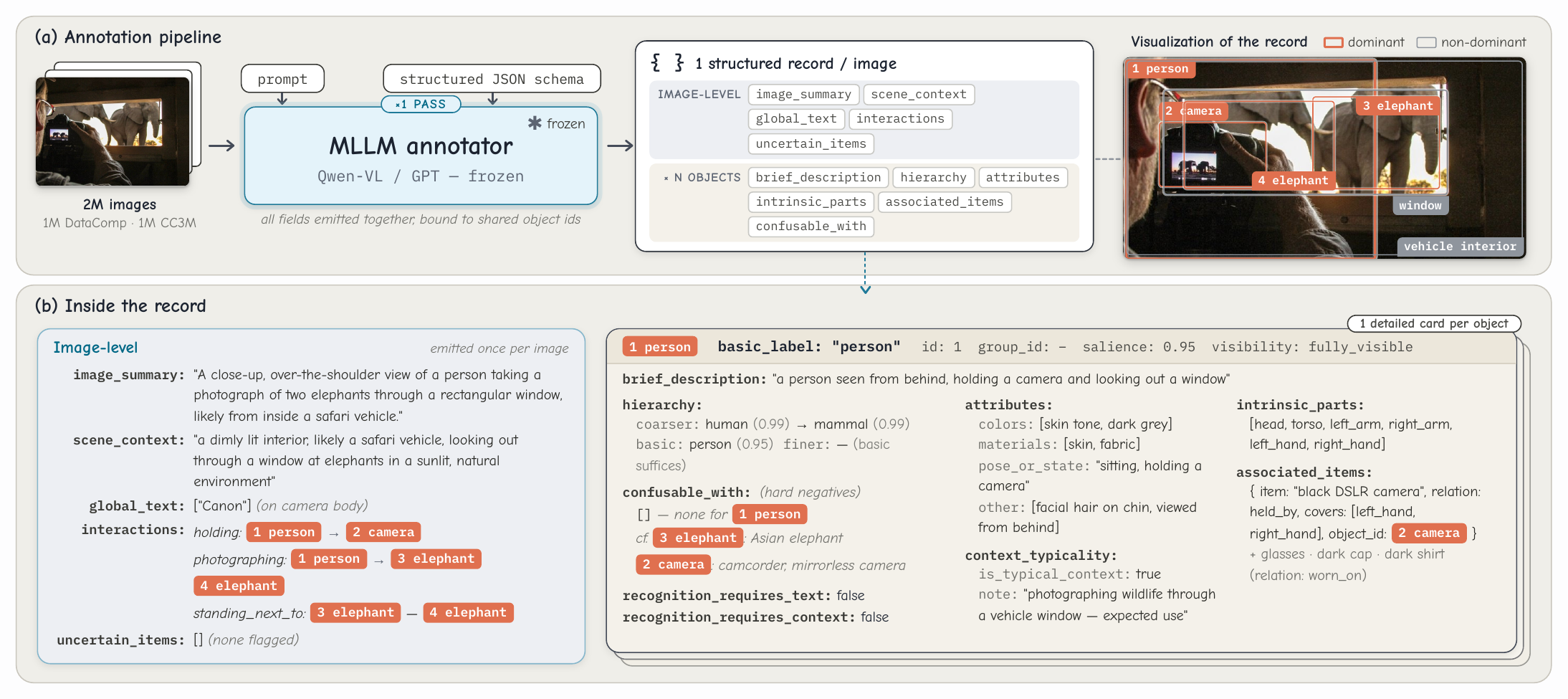}
    \caption{\textbf{STructured Region Annotations single Pass dataset (STRAP).} An MLLM
    (Qwen-VL / GPT) sees each image once, with a fixed text prompt and
    JSON schema, and returns \emph{one structured record per image}: image-level
    fields (bottom left)
    and one card per object (bottom right). All fields are emitted jointly
    and are keyed by a shared object id, so a relation such as \texttt{holding} binds
    \texttt{person\#1} to \texttt{camera\#2} by construction, with no cross-model
    matching. Prior region-annotation pipelines combine multiple models, each
    with its own hyperparameters.
     \Cref{sec:supp-dataset} describes one such
    pipeline, which we built and compare against. We annotate and train on
     2M images,
    1M each from DataComp-1B and CC3M.}
    \label{fig:annot_pipeline}
\end{figure*}

The readout of \Cref{sec:method} is trained on region--text pairs.
We obtain them from a single structured pass of a frozen \ac{MLLM}. For each
web image, the model receives the image, a fixed text prompt, and a fixed JSON
schema that defines the output format. It returns one machine-readable record
that localizes and describes the objects and the image as a whole
(\Cref{fig:annot_pipeline}). Commercial APIs and local inference frameworks
alike support decoding constrained to such a schema, so every record parses
without post-editing. The result is \strap, a structured dataset with region
annotations.

\noindent\textbf{Annotation schema.}
\label{sec:annotation-schema}
Each record carries two kinds of fields. \emph{Image-level} fields hold a short
summary, the scene context, and the interactions between objects.
\emph{Object-level} fields give each object a normalized bounding box, a
basic-level label~\citep{rosch1976basic}, coarser and finer hierarchy levels,
and a caption-style description of the region. The basic level is the one people
name by default, \emph{dog} rather than \emph{animal} or \emph{retriever}.
All fields of one object share an object id, so each stays bound to its region.
We release the prompt and the schema with the dataset.

\noindent\textbf{Implementation and datasets.}
\label{sec:annotation-impl}
Any \ac{MLLM} that can follow a prompt-specified output schema can generate
these records. We compare two against \ac{VG} ground truth
(\Cref{sec:supp-dataset}): GPT-5.4, a closed API model, and
Qwen3.6-35B-A3B~\citep{qwen36}, an openly available $\sim$35B-parameter model
that runs locally. The open model localizes better and the closed one is
slightly better on semantics. The semantics margin is small, and localization can be
refined further with a promptable segmenter~\citep{sam3}. Cost settles the
choice. Annotating 2M images through a paid API is prohibitively expensive, so
we generate \strap with Qwen3.6-35B-A3B. Local inference also makes the
annotation run exactly reproducible.
We annotate 2M web images in total, 1M sampled from each of two standard
image--text corpora, CC3M~\citep{cc3m} and DataComp-1B~\citep{datacomp}. Both
are common training sources for open vision--language models. We use their
images only, not their captions.

\section{Experiments}
\label{sec:experiments}

We instantiate \sear on SigLIP2-L/16-384~\citep{siglip2} and evaluate it on
two sets of benchmarks, fifteen datasets in total: fine-grained and compositional language
(\Cref{sec:results-finegrained}), and open-vocabulary category naming
(\Cref{sec:results-recognition}), where two segmentation columns replace
ground-truth geometry with region proposals. We then compare against
prior region methods at matched CLIP-L~\citep{clip} and base-size backbones
(\Cref{sec:results-priorwork}). A third backbone, DINOv3~\citep{dinov3}, follows in \Cref{sec:supp-experiments}.

\label{sec:benchmarks}

\noindent\textbf{Models.}
\sear denotes the backbone-agnostic method. A trained model is named after its
trunk, and the name carries the training scope. \searsig, \searclip and
\seardino train the region-pooling head alone (12.6M trainable on SigLIP2-L).
The suffix \mbox{-LoRA}, as in \searsig-LoRA, adds low-rank
adapters~\citep{lora} ($r{=}16$, $\alpha{=}32$) on all 24 vision blocks of
\mbox{SigLIP2-L} (15.7M trainable), so the trunk is adapted too and the model is no
longer a readout on the released weights. The text encoder is frozen in both
scopes, so the pretrained text embedding space is never modified.
\emph{SigLIP2 - baseline} is the released tower under the same
region-conditioned readout, with nothing trained. Each trunk has one, and it is
the line its block is read against. All backbones are the public
\texttt{timm}/Hugging Face releases~\citep{timm,huggingface}. Every row of
\Cref{tab:finegrained,tab:recognition} uses SigLIP2-L/16-384
(\texttt{google/siglip2-large-patch16-384}).

\noindent\textbf{Training setup.}
No human annotation is used for the finetuning. The headline models train in a
single stage on the \strap database, and that one source is where the region ability comes
from. Each object record becomes a region--text pair. The text is sampled from
three registers of that record: a basic-level label, a finest-level label, or a
free-form description. The same region therefore sees all three over training.
The record's \emph{confusable-with} categories are appended as
negative-only columns of \Cref{eq:region}, which buys hard negatives for
a few extra encoded texts and no extra images, the same for both training
scopes. A conventional stage, which pretrains category naming on further
concept-grounded annotations, can run before \strap training.
Every SigLIP2 number in this section skips it.
\Cref{sec:ablations-brief} quantifies why. The optimizer,
schedule, and every hyperparameter are in \Cref{sec:supp-trainsetup}.

\noindent\textbf{Validation suite.}
Model selection and hyper-parameter tuning use a dev suite disjoint from the
main evaluation suite, with two equally weighted axes. Basic-level naming comes
from SACo-Gold \emph{metaclip} ($\mathrm{SACo}$, 606 images, mask-conditioned,
evaluated in full) and
from synset-level recognition ($\mathrm{VG}_{\mathrm{rec}}$) on a frozen
500-image \ac{VG} shard (${\approx}6$--$7$k box-conditioned regions).
Fine-grained understanding comes from two further signals on the VG shard,
attribute recognition ($\mathrm{VG}_{\mathrm{attr}}$) and within-image
region--caption retrieval ($\mathrm{VG}_{\mathrm{ret}}$) over \ac{VG}'s human
region descriptions. The selection score is the unweighted mean of the four.
Validation loss improves long after the downstream region quality has peaked.

\noindent\textbf{Train--test overlap.}
We audit all 5.88M training images against every benchmark image with exact
hashes and SSCD copy detection~\citep{sscd}. No evaluated image has an exact
training copy. Removing all near-copies lowers no reported gain by more than
0.4 points (\Cref{sec:supp-protocol}).

\noindent\textbf{Evaluation protocol.}
Unless noted we evaluate full splits with
ground-truth (GT) region geometry. We condition on
GT masks where the dataset provides them, and fall back to
GT boxes where it does not. Where a dataset ships no geometry,
masks come from SAM~3~\citep{sam3} prompted by the GT label. Box
against mask conditioning is compared on its own in \Cref{sec:supp-protocol}.
Class names are
lowercased and wrapped in the single SigLIP template \texttt{`This is a photo
of \{\}.'}. We report micro top-1 throughout. Other metrics, splits, region counts
 and vocabulary construction are detailed in
\Cref{sec:supp-protocol}.

\subsection{Fine-Grained and Compositional Language}
\label{sec:results-finegrained}

\noindent\textbf{Benchmarks.}
Referring expressions on box-conditioned RefCOCO/RefCOCO+ (UNC \emph{val}) and
RefCOCOg (UMD \emph{val}), and mask-conditioned
PhraseCut~\citep{referitgame,refcoco,refcocogumd,phrasecut}. Given an
expression, the model ranks the ground-truth regions
of that image and we report top-1, as in MaskInversion~\citep{maskinversion}.
FG-OVD~\citep{fgovd} pairs each ground-truth box with one positive caption and
up to ten negatives formed by substituting a single attribute, over eight
tracks. We report top-1 over the
caption set, macro-averaged over tracks.

\noindent\textbf{Results.}
Region tuning helps most where the query is compositional. \searsig gains
between $9$ and $20$ points over the baseline on every column.
The attribute-substitution negatives of FG-OVD move furthest. Encoder tuning
buys little on top: \searsig-LoRA stays within $1.5$ of \searsig on
every column and gains on four of the five.
Fine-grained language is therefore mostly a readout problem,
not a representation problem.

\begin{table}[t]
    \centering
    \footnotesize
    \setlength{\tabcolsep}{2pt}
    \renewcommand{\arraystretch}{1.15}
    \begin{tabular}{@{}l *{5}{w{c}{26pt}}@{}}
        \toprule
        \multirow{2}{*}{\emph{\shortstack[l]{region-conditioned\\\acs{MAP} readout}}}
                                  &  PhraseCut & \multicolumn{3}{c}{RefCOCO} & FG-OVD \\
        \cmidrule(lr){3-5}\cmidrule(lr){6-6}
                                  &&  & + & g &  average \\
        \midrule
                      SigLIP2 - baseline & 55.7 & 45.6 & 49.5 & 59.6 & 35.6 \\
        \midrule
        \searsig                      & \textbf{73.4} & 62.0 & 58.6 & 72.6 & 55.4 \\
        \searsig-LoRA             & 72.8 & \textbf{63.3} & \textbf{59.5} & \textbf{73.8} & \textbf{56.9} \\
        \bottomrule
    \end{tabular}
    \caption{\textbf{Fine-grained and compositional language recognition on GT
    regions.} All models are based on SigLIP2-L/16-384~\citep{siglip2}.
    \searsig trains the pooling head alone; \searsig-LoRA also adapts the vision blocks. + and g refer to the RefCOCO+ and RefCOCOg benchmarks. Top-1 accuracy.}
    \label{tab:finegrained}
\end{table}

\subsection{Open-Vocabulary Category Naming}
\label{sec:results-recognition}

\noindent\textbf{Benchmarks.}
COCO val2017~\citep{coco} and LVIS~v1 val~\citep{lvis} follow the region
classification protocol of CLOC~\citep{cloc}. Each ground-truth region is scored
on its own against the full dataset vocabulary. SACo-Gold~\citep{sam3} adds
seven concept domains with exhaustive masks and \emph{verified-absent} hard
negatives. We report the mean over the six held-out domains, on annotator~a.
A frozen 5{,}000-image \ac{VG} shard~\citep{visualgenome} tests synset-level
naming against per-image sampled negatives, on boxes. On
COCO-Stuff$_{171}$~\citep{cocostuff} and COCO-Object$_{81}$~\citep{groupvit} the region
is the union of one class's ground-truth masks, so one region per present class.
Those two add stuff classes and large amorphous regions. From
ReImageNet~\citep{reimagenet} we take the hard box-level subset, the
ImageNet~\citep{imagenet} val images with $\geq$2 distinct classes.

\noindent\textbf{Results.}
Region tuning wins on every genuinely region-level benchmark of
\Cref{tab:recognition}. \searsig gains between $3.5$ and $19.8$ points over the
baseline, least on the SACo mean and most on COCO-Stuff$_{171}$. The gap widens
with vocabulary size and with region density. \searsig-LoRA again buys little.

\noindent\textbf{Dominant-object controls.}
ImageNet-A~\citep{imageneta}, ObjectNet~\citep{objectnet} and
ImageNet-S$_{919}$~\citep{imagenets} come from classification data, so the region
is the dominant object, whose naming is what the original SigLIP2 embedding was
optimized for. On the three Dominant-object columns of \Cref{tab:recognition},
region tuning loses, \searsig and \searsig-LoRA alike, most
on the two distribution-shift sets and at worst by $10.3$ on ImageNet-A. Since
\searsig leaves the trunk untouched, the pretrained head shares the encoder
(\Cref{sec:architecture}) and this cost need not be paid.
Interpolating finetuned and pretrained weights~\citep{wiseft} controls the trade
and can beat both ends, at the price of tuning per benchmark
(\Cref{sec:supp-trainsetup}).

\noindent\textbf{Beyond GT geometry.}
\label{sec:results-semseg}
SAM2~\citep{sam2} generates class-agnostic mask proposals on COCO
val2017~\citep{coco}, and each proposal is scored against the full dataset
vocabulary, with overlaps resolved in favor of the most confident proposal.
\searsig nearly doubles \ac{mIoU} over the baseline on both label spaces
(last two columns of \Cref{tab:recognition}). Qualitative examples are in
\Cref{sec:supp-experiments}.
\begin{table*}[t]
    \centering
    \footnotesize
    \setlength{\tabcolsep}{3.5pt}
    \renewcommand{\arraystretch}{1.15}
    \begin{tabular}{@{}l ccccccc ccc @{\hspace{5pt}}|@{\hspace{5pt}} cc@{}}
        \toprule
        \multirow{2}{*}{\emph{\shortstack[l]{region-conditioned\\\acs{MAP} readout}}}
        & \multicolumn{7}{c}{\emph{Region benchmarks}} & \multicolumn{3}{c}{\emph{Dominant-object controls}} & \multicolumn{2}{c}{\emph{SAM2 prop.}, mIoU} \\
        \cmidrule(lr){2-8}\cmidrule(lr){9-11}\cmidrule(lr){12-13}
         & COCO & LVIS & SACo & ReIN-hard & VG-5k & Stuff$_{171}$ & Object$_{81}$ & IN-S$_{919}$ & IN-A & ObjNet & Stuff$_{171}$ & Object$_{81}$ \\
        \midrule
         SigLIP2 - baseline                          & 67.2 & 41.1 & 55.9 & 58.4 & 38.3 & 32.3 & 70.5 & \textbf{86.9} & \textbf{73.7} & \textbf{64.5} & 17.0 & 24.1 \\
        \midrule
        \searsig & \dsh{67.2}{77.2} & \dsh{41.1}{49.7} & \dsh{55.9}{59.4} & \dshb{58.4}{68.7} & \dsh{38.3}{57.0} & \dsh{32.3}{52.1} & \dsh{70.5}{82.1} & \dsh{86.9}{84.9} & \dsh{73.7}{66.1} & \dsh{64.5}{58.7} & \dsh{17.0}{31.9} & \dsh{24.1}{43.7} \\
        \searsig-LoRA & \dshb{67.2}{78.5} & \dshb{41.1}{50.0} & \dshb{55.9}{60.2} & \dsh{58.4}{67.3} & \dshb{38.3}{57.1} & \dshb{32.3}{52.9} & \dshb{70.5}{82.4} & \dsh{86.9}{84.5} & \dsh{73.7}{63.4} & \dsh{64.5}{59.7} & \dshb{17.0}{32.8} & \dshb{24.1}{44.6} \\
        \bottomrule
    \end{tabular}
    \caption{\textbf{Open-vocabulary region category naming.}
    Top-1 accuracy on GT regions (left) and \ac{mIoU} on class-agnostic SAM2 proposals (right).
    GT regions are masks, or boxes on ReIN-hard and VG-5k. Shading: \dkey{dpos}{gain} or \dkey{dneg}{loss} over the baseline.}
    \label{tab:recognition}
\end{table*}

\subsection{Comparison to Prior Region Methods}
\label{sec:results-priorwork}

Prior region methods were proposed for CLIP, or only ever trained on it by their
authors. We therefore instantiate \sear on CLIP-L/14-336 as well, so the
comparison is backbone-controlled. Only the readout changes:
MaskInversion~\citep{maskinversion}, TextRegion~\citep{textregion}, region
crops and the authors' Alpha-CLIP-L~\citep{alphaclip}, against \searclip.
\Cref{sec:supp-experiments} prints all six readouts on the
ten benchmarks \Cref{fig:teaser} plots.
\searclip is best on all ten.
The informative comparison is not the ranking but the sign. Read against
\texttt{[CLS]} pooling of the same frozen tower, every prior method is
\emph{negative} on
all three RefCOCO benchmarks, and \searclip is the only readout positive on all
ten. Prior readouts buy region localization by giving up phrase-level
language, and a trained pooling head does not have to make that trade.

\noindent\textbf{Base size.}
The comparison repeats at base size against PixCLIP~\citep{pixclip}, its authors'
finetune of an EVA02-CLIP-B/16-based model~\citep{evaclip} (\Cref{tab:priorwork-base}). PixCLIP makes the same
trade against the EVA02 baseline. It gains on referring expressions and loses
on the four other task groups. \searevaclip leads both rows on four groups, and
\searevaclip-LoRA on all five.

\begin{table}[t]
    \centering
    \footnotesize
    \setlength{\tabcolsep}{1.2pt}
    \renewcommand{\arraystretch}{1.15}
    \begin{tabular}{@{}l ccccc@{}}
        \toprule
                                 & Recog. & RefExp & Phrase & FG-OVD & OV-seg       \\
                                 & (3)    & box (3)& Cut     & macro  & (2)    \\
        \midrule
        EVA02 (baseline)         & 20.1 & 49.5 & 48.5 & 27.9 & 29.5 \\
        PixCLIP & \dsh{20.1}{16.4} & \dsh{49.5}{54.7} & \dsh{48.5}{43.5} & \dsh{27.9}{26.1} & \dsh{29.5}{20.6} \\
        \midrule
        \searevaclip & \dsh{20.1}{46.4} & \dsh{49.5}{54.6} & \dsh{48.5}{67.5} & \dsh{27.9}{44.7} & \dsh{29.5}{55.4} \\
        \searevaclip-LoRA & \dshb{20.1}{49.6} & \dshb{49.5}{57.9} & \dshb{48.5}{68.9} & \dshb{27.9}{45.7} & \dshb{29.5}{58.1} \\
        \bottomrule
    \end{tabular}
    \caption{\textbf{Comparison to PixCLIP} \cite{pixclip} of models based on  EVA02-CLIP-B/16 @224~\citep{evaclip}.
    PixCLIP reads out its alpha channel, the other models
    the [CLS] token, region-conditioned in \searevaclip.
    \mbox{Top-1} accuracy, averaged per task group (benchmark count in parentheses).
    Shading: \dkey{dpos}{gain} or \dkey{dneg}{loss} over the baseline.
    Recog. = \{COCO, LVIS, VG-5k\}, RefExp = \{RefCOCO, RefCOCO+, RefCOCOg\}, OV-seg = \{Stuff-171, Object-81\}.
    Per-benchmark values
    are in \Cref{sec:supp-experiments}.}
    \label{tab:priorwork-base}
\end{table}

\noindent\textbf{Cost.}
\label{sec:results-runtime}
Crops and Alpha-CLIP re-encode each region, so the image encoder runs $R$ times.
MaskInversion encodes once but needs a backward pass and test-time optimization.
A pooled readout encodes once and adds only a feed-forward, backprop-free head.
On one A100 GPU over full COCO val2017, pooling costs ${\sim}0.06$\,ms per
region against $7.1$\,ms for crop re-encoding and $13.6$\,ms for MaskInversion
at $384$px. The gap compounds linearly with region density.

\noindent\textbf{Baseline configuration.}
Running prior methods under one protocol required choices their sources do not
determine. We re-tuned MaskInversion's learning rate and ran it at $448$px,
above CLIP-L's native $336$, which buys it a finer patch grid
(\Cref{sec:supp-experiments}). We sometimes modified the class names and
templates. Every choice favors the baselines.

\noindent\textbf{Further experiments.}
Per-track FG-OVD and per-domain SACo breakdowns are in
\Cref{sec:supp-experiments}. The two agree on where the gain comes from, over
all three backbones. It concentrates on the dense domains and at the hard end of
the difficulty axis (${+}22.5$ on \emph{hard} against ${+}10.4$ on
\emph{trivial}). Region tuning loses in two places. Fine-grained food is the one
SACo domain where a baseline is not beaten. \emph{Transparency} is the
one FG-OVD track the \mbox{-LoRA} scope breaks, on CLIP and SigLIP2
($46.5 \to 38.9$ on SigLIP2), and the one track where the CLIP baseline beats the
other two backbones. Both are decided by vocabulary the pretrained tower already
carries, not by localization. Box against mask conditioning is compared in
\Cref{sec:supp-protocol}, on the two benchmarks that ship both. Masks win on
both, and the margin shrinks as the readout improves: ${+}3.5 \to {+}1.6$ on
LVIS and ${+}7.5 \to {+}3.4$ on FG-OVD, baseline against \searsig.

\subsection{Ablations}
\label{sec:ablations-brief}
The supplementary carries the ablations in full.
\noindent\textbf{Grounded-concept data alternative (\Cref{sec:supp-experiments}).}
Against \emph{concept grounding}, which parses a caption into concepts and
localizes each with OWLv2~\citep{owlv2}, \strap is the strongest annotation
source at equal image count on CC3M: grounding is bounded by its caption, since
what the caption omits is never annotated. Run instead as a pretraining stage
before \strap, on $5.88$M further images, it buys stronger naming (${+}1.8$ on
COCO, ${+}3.4$ on VG-5k) at a cost of $5.2$ on RefCOCO and $1.2$ on RefCOCOg. We
train on \strap alone.

\section{Conclusion}
\label{sec:conclusion}

We introduced the \sear method and the \strap database. \sear turns the global pooling head of a contrastive
\ac{VLM} into an effective and efficient promptable region embedder. A region enters as an attention mask
over cached patch tokens, so boxes and masks are handled alike, the image is
encoded once, and each additional region costs only one head feed-forward pass. \strap
supplies the supervision that trains it. One \ac{MLLM} pass per image returns a
structured record binding each object bounding box to its labels and description, replacing separate captioning, parsing, and localization stages. We annotate 2M
web images -- the annotations are released.

\searsig is the best performer on every region-level benchmark in a broad suite, except for dominant-object controls where the original, untuned models perform best. \searclip outperforms all evaluated competitors, including the most recent state-of-the-art, with a matching backbone. Training the head alone
provides most of the gain; the optional LoRA on the vision trunk
marginally improves results.

\paragraph{Limitations.}
Region tuning lowers accuracy on the dominant-object controls
(\Cref{tab:recognition}). Weight
interpolation trades it against region accuracy (\Cref{sec:supp-trainsetup}).
Our finetuning runs on a single
H200 GPU, which limits the batch size, and contrastive objectives are known to
profit from large batches.

\section*{Acknowledgments}
This work was supported by the CTU grant SGS26/074/OHK3/1T/13, by the
Technology Agency of the Czech Republic within the SIGMA Programme, project
No.~TQ28000003 NCIU National Center for Artificial Intelligence, and by
EquiLibre Technologies. The access to the computational infrastructure of the
OP VVV funded project CZ.02.1.01/0.0/0.0/16\_019/0000765 ``Research Center for
Informatics'' is gratefully acknowledged.

\bibliography{references}

\begin{thebibliography}{66}
\providecommand{\natexlab}[1]{#1}

\bibitem[{Avrahami, Lischinski, and Fried(2022)}]{tdediting}
Avrahami, O.; Lischinski, D.; and Fried, O. 2022.
\newblock Blended Diffusion for Text-Driven Editing of Natural Images.
\newblock In \emph{CVPR}, 18208--18218.

\bibitem[{Bai et~al.(2025)Bai, Cai, Chen et~al.}]{qwen3vl}
Bai, S.; Cai, Y.; Chen, R.; et~al. 2025.
\newblock {Qwen3-VL} Technical Report.
\newblock \emph{arXiv preprint arXiv:2511.21631}.

\bibitem[{Barbu et~al.(2019)Barbu, Mayo, Alverio et~al.}]{objectnet}
Barbu, A.; Mayo, D.; Alverio, J.; et~al. 2019.
\newblock {ObjectNet}: A Large-Scale Bias-Controlled Dataset for Pushing the
  Limits of Object Recognition Models.
\newblock In \emph{NeurIPS}.

\bibitem[{Bianchi et~al.(2024)Bianchi, Carrara, Messina, Gennaro, and
  Falchi}]{fgovd}
Bianchi, L.; Carrara, F.; Messina, N.; Gennaro, C.; and Falchi, F. 2024.
\newblock The Devil is in the Fine-Grained Details: Evaluating Open-Vocabulary
  Object Detectors for Fine-Grained Understanding.
\newblock In \emph{CVPR}.

\bibitem[{Bousselham et~al.(2025)Bousselham, Boggust, Chaybouti, Strobelt, and
  Kuehne}]{legrad}
Bousselham, W.; Boggust, A.; Chaybouti, S.; Strobelt, H.; and Kuehne, H. 2025.
\newblock {LeGrad}: An Explainability Method for Vision Transformers via
  Feature Formation Sensitivity.
\newblock In \emph{ICCV}, 20336--20345.

\bibitem[{Bousselham et~al.(2026)Bousselham, Chaybouti, Rupprecht, Ferrari, and
  Kuehne}]{maskinversion}
Bousselham, W.; Chaybouti, S.; Rupprecht, C.; Ferrari, V.; and Kuehne, H. 2026.
\newblock MaskInversion: Localized Embeddings via Optimization of
  Explainability Maps.
\newblock In \emph{ICLR}.

\bibitem[{Caesar, Uijlings, and Ferrari(2018)}]{cocostuff}
Caesar, H.; Uijlings, J.; and Ferrari, V. 2018.
\newblock {COCO-Stuff}: Thing and Stuff Classes in Context.
\newblock In \emph{CVPR}.

\bibitem[{Cao et~al.(2026)Cao, Chen, Maninis et~al.}]{tipsv2}
Cao, B.; Chen, K.; Maninis, K.-K.; et~al. 2026.
\newblock {TIPSv2}: Advancing Vision-Language Pretraining with Enhanced
  Patch-Text Alignment.
\newblock In \emph{CVPR}.

\bibitem[{Carion et~al.(2026)Carion, Gustafson, Hu et~al.}]{sam3}
Carion, N.; Gustafson, L.; Hu, Y.-T.; et~al. 2026.
\newblock {SAM} 3: Segment Anything with Concepts.
\newblock In \emph{ICLR}.
\newblock ArXiv:2511.16719.

\bibitem[{Chao et~al.(2018)Chao, Liu, Liu, Zeng, and Deng}]{hointeraction}
Chao, Y.-W.; Liu, Y.; Liu, X.; Zeng, H.; and Deng, J. 2018.
\newblock Learning to Detect Human-Object Interactions.
\newblock In \emph{WACV}, 381--389.

\bibitem[{Chen et~al.(2025)Chen, Lai, Zhang et~al.}]{cloc}
Chen, H.-Y.; Lai, Z.; Zhang, H.; et~al. 2025.
\newblock Contrastive Localized Language-Image Pre-Training.
\newblock In \emph{ICML}, 8386--8402.

\bibitem[{Everingham et~al.(2010)Everingham, Van~Gool, Williams, Winn, and
  Zisserman}]{voc}
Everingham, M.; Van~Gool, L.; Williams, C. K.~I.; Winn, J.; and Zisserman, A.
  2010.
\newblock The {Pascal} Visual Object Classes ({VOC}) Challenge.
\newblock \emph{IJCV}, 88(2): 303--338.

\bibitem[{Gadre et~al.(2023)Gadre, Ilharco, Fang et~al.}]{datacomp}
Gadre, S.~Y.; Ilharco, G.; Fang, A.; et~al. 2023.
\newblock DataComp: In search of the next generation of multimodal datasets.
\newblock In Oh, A.; Naumann, T.; Globerson, A.; Saenko, K.; Hardt, M.; and
  Levine, S., eds., \emph{Advances in Neural Information Processing Systems},
  volume~36, 27092--27112. Curran Associates, Inc.

\bibitem[{Gao et~al.(2023)Gao, Li, Yang, Cheng, Han, and Torr}]{imagenets}
Gao, S.; Li, Z.-Y.; Yang, M.-H.; Cheng, M.-M.; Han, J.; and Torr, P. 2023.
\newblock Large-scale Unsupervised Semantic Segmentation.
\newblock \emph{IEEE TPAMI}, 45(6): 7457--7476.

\bibitem[{{Gemma Team}(2025)}]{gemma3}
{Gemma Team}. 2025.
\newblock {Gemma 3} Technical Report.
\newblock \emph{arXiv preprint arXiv:2503.19786}.

\bibitem[{Gupta, Dollar, and Girshick(2019)}]{lvis}
Gupta, A.; Dollar, P.; and Girshick, R. 2019.
\newblock {LVIS}: A Dataset for Large Vocabulary Instance Segmentation.
\newblock In \emph{CVPR}.

\bibitem[{Halbe et~al.(2026)Halbe, Tian, Joseph et~al.}]{grain}
Halbe, S.; Tian, J.; Joseph, K.~J.; et~al. 2026.
\newblock Grounding Descriptions in Images informs Zero-Shot Visual
  Recognition.
\newblock In \emph{WACV}.

\bibitem[{Hendrycks et~al.(2021)Hendrycks, Zhao, Basart, Steinhardt, and
  Song}]{imageneta}
Hendrycks, D.; Zhao, K.; Basart, S.; Steinhardt, J.; and Song, D. 2021.
\newblock Natural Adversarial Examples.
\newblock In \emph{CVPR}.

\bibitem[{Hu et~al.(2022)Hu, Shen, Wallis et~al.}]{lora}
Hu, E.~J.; Shen, Y.; Wallis, P.; et~al. 2022.
\newblock Lo{RA}: Low-Rank Adaptation of Large Language Models.
\newblock In \emph{ICLR}.

\bibitem[{Hu et~al.(2016)Hu, Xu, Rohrbach, Feng, Saenko, and
  Darrell}]{rretrieval}
Hu, R.; Xu, H.; Rohrbach, M.; Feng, J.; Saenko, K.; and Darrell, T. 2016.
\newblock Natural Language Object Retrieval.
\newblock In \emph{CVPR}, 4555--4564.

\bibitem[{Jing et~al.(2024)Jing, He, Luo, Fei, Yang, Wei, Zhao, and
  Lu}]{fineclip}
Jing, D.; He, X.; Luo, Y.; Fei, N.; Yang, G.; Wei, W.; Zhao, H.; and Lu, Z.
  2024.
\newblock {FineCLIP}: Self-distilled Region-based {CLIP} for Better
  Fine-grained Understanding.
\newblock In \emph{NeurIPS}.

\bibitem[{Johnson, Karpathy, and Fei-Fei(2016)}]{densecap}
Johnson, J.; Karpathy, A.; and Fei-Fei, L. 2016.
\newblock {DenseCap}: Fully Convolutional Localization Networks for Dense
  Captioning.
\newblock In \emph{CVPR}, 4565--4574.

\bibitem[{Jose et~al.(2025)Jose, Moutakanni, Kang et~al.}]{dinotxt}
Jose, C.; Moutakanni, T.; Kang, D.; et~al. 2025.
\newblock {DINOv2} Meets Text: A Unified Framework for Image- and Pixel-Level
  Vision-Language Alignment.
\newblock In \emph{CVPR}.

\bibitem[{Kazemzadeh et~al.(2014)Kazemzadeh, Ordonez, Matten, and
  Berg}]{referitgame}
Kazemzadeh, S.; Ordonez, V.; Matten, M.; and Berg, T.~L. 2014.
\newblock {ReferItGame}: Referring to Objects in Photographs of Natural Scenes.
\newblock In \emph{EMNLP}.

\bibitem[{Krishna et~al.(2017)Krishna, Zhu, Groth et~al.}]{visualgenome}
Krishna, R.; Zhu, Y.; Groth, O.; et~al. 2017.
\newblock Visual Genome: Connecting Language and Vision Using Crowdsourced
  Dense Image Annotations.
\newblock \emph{IJCV}, 123(1): 32--73.

\bibitem[{Li et~al.(2025{\natexlab{a}})Li, Zhang, Guo, Zhang, Li, Zhang, Zhang,
  Zhang, Li, Liu, and Li}]{llavaonevision}
Li, B.; Zhang, Y.; Guo, D.; Zhang, R.; Li, F.; Zhang, H.; Zhang, K.; Zhang, P.;
  Li, Y.; Liu, Z.; and Li, C. 2025{\natexlab{a}}.
\newblock {LL}a{VA}-OneVision: Easy Visual Task Transfer.
\newblock \emph{Transactions on Machine Learning Research}.

\bibitem[{Li et~al.(2025{\natexlab{b}})Li, Tu, Hui et~al.}]{recapdatacomp}
Li, X.; Tu, H.; Hui, M.; et~al. 2025{\natexlab{b}}.
\newblock What If We Recaption Billions of Web Images with {LLaMA-3}?
\newblock In \emph{ICML}, 35957--35976.

\bibitem[{Li et~al.(2023)Li, Liu, Wu et~al.}]{gligen}
Li, Y.; Liu, H.; Wu, Q.; et~al. 2023.
\newblock {GLIGEN}: Open-Set Grounded Text-to-Image Generation.
\newblock In \emph{CVPR}, 22511--22521.

\bibitem[{Lin et~al.(2014)Lin, Maire, Belongie et~al.}]{coco}
Lin, T.-Y.; Maire, M.; Belongie, S.; et~al. 2014.
\newblock Microsoft {COCO}: Common Objects in Context.
\newblock In \emph{ECCV}.

\bibitem[{Maninis et~al.(2025)Maninis, Chen, Ghosh et~al.}]{tips}
Maninis, K.-K.; Chen, K.; Ghosh, S.; et~al. 2025.
\newblock {TIPS}: Text-Image Pretraining with Spatial Awareness.
\newblock In \emph{ICLR}.

\bibitem[{Marafioti et~al.(2025)Marafioti, Zohar, Farr\'e et~al.}]{smolvlm}
Marafioti, A.; Zohar, O.; Farr\'e, M.; et~al. 2025.
\newblock {SmolVLM}: Redefining Small and Efficient Multimodal Models.
\newblock \emph{arXiv preprint arXiv:2504.05299}.

\bibitem[{Minderer, Gritsenko, and Houlsby(2023)}]{owlv2}
Minderer, M.; Gritsenko, A.; and Houlsby, N. 2023.
\newblock Scaling Open-Vocabulary Object Detection.
\newblock In \emph{NeurIPS}.

\bibitem[{Nagaraja, Morariu, and Davis(2016)}]{refcocogumd}
Nagaraja, V.~K.; Morariu, V.~I.; and Davis, L.~S. 2016.
\newblock Modeling Context Between Objects for Referring Expression
  Understanding.
\newblock In \emph{ECCV}.

\bibitem[{Peng et~al.(2024)Peng, Wang, Dong et~al.}]{kosmos2}
Peng, Z.; Wang, W.; Dong, L.; et~al. 2024.
\newblock Grounding Multimodal Large Language Models to the World.
\newblock In \emph{ICLR}.

\bibitem[{Pizzi et~al.(2022)Pizzi, Roy, Ravindra, Goyal, and Douze}]{sscd}
Pizzi, E.; Roy, S.~D.; Ravindra, S.~N.; Goyal, P.; and Douze, M. 2022.
\newblock A Self-Supervised Descriptor for Image Copy Detection.
\newblock In \emph{CVPR}, 14532--14542.

\bibitem[{{Qwen Team}(2026)}]{qwen36}
{Qwen Team}. 2026.
\newblock {Qwen3.6-35B-A3B}: Agentic Coding Power, Now Open to All.

\bibitem[{Radford et~al.(2021)Radford, Kim, Hallacy et~al.}]{clip}
Radford, A.; Kim, J.~W.; Hallacy, C.; et~al. 2021.
\newblock Learning Transferable Visual Models From Natural Language
  Supervision.
\newblock In \emph{ICML}, 8748--8763.

\bibitem[{Ranjan et~al.(2021)Ranjan, Sharma, Nguyen, and Hoai}]{counting}
Ranjan, V.; Sharma, U.; Nguyen, T.; and Hoai, M. 2021.
\newblock Learning To Count Everything.
\newblock In \emph{CVPR}, 3394--3403.

\bibitem[{Rasheed et~al.(2024)Rasheed, Maaz, Shaji~Mullappilly et~al.}]{glamm}
Rasheed, H.; Maaz, M.; Shaji~Mullappilly, S.; et~al. 2024.
\newblock {GLaMM}: Pixel Grounding Large Multimodal Model.
\newblock In \emph{CVPR}.

\bibitem[{Ravi et~al.(2025)Ravi, Gabeur, Hu et~al.}]{sam2}
Ravi, N.; Gabeur, V.; Hu, Y.-T.; et~al. 2025.
\newblock {SAM} 2: Segment Anything in Images and Videos.
\newblock In \emph{ICLR}.
\newblock ArXiv:2408.00714.

\bibitem[{Rosch et~al.(1976)Rosch, Mervis, Gray, Johnson, and
  Boyes-Braem}]{rosch1976basic}
Rosch, E.; Mervis, C.~B.; Gray, W.~D.; Johnson, D.~M.; and Boyes-Braem, P.
  1976.
\newblock Basic Objects in Natural Categories.
\newblock \emph{Cognitive Psychology}, 8(3): 382--439.

\bibitem[{Russakovsky et~al.(2015)Russakovsky, Deng, Su et~al.}]{imagenet}
Russakovsky, O.; Deng, J.; Su, H.; et~al. 2015.
\newblock {ImageNet} Large Scale Visual Recognition Challenge.
\newblock \emph{IJCV}, 115(3): 211--252.

\bibitem[{Ruthardt et~al.(2026)Ruthardt, Gaur, Ramanan, Tapaswi, and
  Asano}]{steervit}
Ruthardt, J.; Gaur, M.; Ramanan, D.; Tapaswi, M.; and Asano, Y.~M. 2026.
\newblock Steerable Visual Representations.
\newblock \emph{arXiv:2604.02327}.

\bibitem[{Sharma et~al.(2018)Sharma, Ding, Goodman, and Soricut}]{cc3m}
Sharma, P.; Ding, N.; Goodman, S.; and Soricut, R. 2018.
\newblock Conceptual Captions: A Cleaned, Hypernymed, Image Alt-text Dataset
  for Automatic Image Captioning.
\newblock In \emph{ACL}, 2556--2565.

\bibitem[{Shtedritski, Rupprecht, and Vedaldi(2023)}]{redcircle}
Shtedritski, A.; Rupprecht, C.; and Vedaldi, A. 2023.
\newblock What does {CLIP} know about a red circle? Visual prompt engineering
  for {VLMs}.
\newblock In \emph{ICCV}.

\bibitem[{Sim{\'e}oni et~al.(2025)Sim{\'e}oni, Vo, Seitzer et~al.}]{dinov3}
Sim{\'e}oni, O.; Vo, H.~V.; Seitzer, M.; et~al. 2025.
\newblock {DINOv3}.
\newblock \emph{arXiv:2508.10104}.

\bibitem[{Subramanian et~al.(2022)Subramanian, Merrill, Darrell, Gardner,
  Singh, and Rohrbach}]{reclip}
Subramanian, S.; Merrill, W.; Darrell, T.; Gardner, M.; Singh, S.; and
  Rohrbach, A. 2022.
\newblock {ReCLIP}: A Strong Zero-Shot Baseline for Referring Expression
  Comprehension.
\newblock In \emph{ACL}.

\bibitem[{Sun et~al.(2023)Sun, Fang, Wu, Wang, and Cao}]{evaclip}
Sun, Q.; Fang, Y.; Wu, L.; Wang, X.; and Cao, Y. 2023.
\newblock {EVA-CLIP}: Improved Training Techniques for {CLIP} at Scale.
\newblock \emph{arXiv:2303.15389}.

\bibitem[{Sun et~al.(2024)Sun, Fang, Wu et~al.}]{alphaclip}
Sun, Z.; Fang, Y.; Wu, T.; et~al. 2024.
\newblock Alpha-{CLIP}: A {CLIP} Model Focusing on Wherever You Want.
\newblock In \emph{CVPR}.

\bibitem[{Tschannen et~al.(2025)Tschannen, Gritsenko, Wang et~al.}]{siglip2}
Tschannen, M.; Gritsenko, A.; Wang, X.; et~al. 2025.
\newblock {SigLIP} 2: Multilingual Vision-Language Encoders with Improved
  Semantic Understanding, Localization, and Dense Features.
\newblock \emph{arXiv:2502.14786}.

\bibitem[{Vaswani et~al.(2017)Vaswani, Shazeer, Parmar et~al.}]{transformer}
Vaswani, A.; Shazeer, N.; Parmar, N.; et~al. 2017.
\newblock Attention Is All You Need.
\newblock In \emph{NeurIPS}.

\bibitem[{{VRG, FEE CTU in Prague}(2026)}]{reimagenet}
{VRG, FEE CTU in Prague}. 2026.
\newblock {ReImageNet}.

\bibitem[{Wan et~al.(2024)Wan, Tschannen, Xian et~al.}]{locca}
Wan, B.; Tschannen, M.; Xian, Y.; et~al. 2024.
\newblock {LocCa}: Visual Pretraining with Location-aware Captioners.
\newblock In \emph{NeurIPS}.

\bibitem[{Wightman(2019)}]{timm}
Wightman, R. 2019.
\newblock {PyTorch} Image Models.
\newblock \url{https://github.com/huggingface/pytorch-image-models}.

\bibitem[{Wolf et~al.(2020)Wolf, Debut, Sanh et~al.}]{huggingface}
Wolf, T.; Debut, L.; Sanh, V.; et~al. 2020.
\newblock Transformers: State-of-the-Art Natural Language Processing.
\newblock In \emph{EMNLP System Demonstrations}, 38--45.

\bibitem[{Wortsman et~al.(2022)Wortsman, Ilharco, Kim et~al.}]{wiseft}
Wortsman, M.; Ilharco, G.; Kim, J.~W.; et~al. 2022.
\newblock Robust Fine-Tuning of Zero-Shot Models.
\newblock In \emph{CVPR}, 7959--7971.

\bibitem[{Wu et~al.(2020)Wu, Lin, Cohen, Bui, and Maji}]{phrasecut}
Wu, C.; Lin, Z.; Cohen, S.; Bui, T.; and Maji, S. 2020.
\newblock {PhraseCut}: Language-Based Image Segmentation in the Wild.
\newblock In \emph{CVPR}.

\bibitem[{Wu et~al.(2024)Wu, Zhang, Xu, Jin, Li, Liu, and Loy}]{clipself}
Wu, S.; Zhang, W.; Xu, L.; Jin, S.; Li, X.; Liu, W.; and Loy, C.~C. 2024.
\newblock {CLIPSelf}: Vision Transformer Distills Itself for Open-Vocabulary
  Dense Prediction.
\newblock In \emph{ICLR}.

\bibitem[{Xiao et~al.(2025{\natexlab{a}})Xiao, Chen, Ma et~al.}]{pixclip}
Xiao, Y.; Chen, Y.; Ma, H.; et~al. 2025{\natexlab{a}}.
\newblock {PixCLIP}: Achieving Fine-grained Visual Language Understanding via
  Any-granularity Pixel-Text Alignment Learning.
\newblock \emph{arXiv:2511.04601}.

\bibitem[{Xiao et~al.(2025{\natexlab{b}})Xiao, Fu, Tao, Wu, Zhu, and
  Hoiem}]{textregion}
Xiao, Y.; Fu, Q.; Tao, H.; Wu, Y.; Zhu, Z.; and Hoiem, D. 2025{\natexlab{b}}.
\newblock TextRegion: Text-Aligned Region Tokens from Frozen Image-Text Models.
\newblock \emph{Transactions on Machine Learning Research}.

\bibitem[{Xu et~al.(2022)Xu, De~Mello, Liu et~al.}]{groupvit}
Xu, J.; De~Mello, S.; Liu, S.; et~al. 2022.
\newblock {GroupViT}: Semantic Segmentation Emerges from Text Supervision.
\newblock In \emph{CVPR}.

\bibitem[{Yu et~al.(2016)Yu, Poirson, Yang, Berg, and Berg}]{refcoco}
Yu, L.; Poirson, P.; Yang, S.; Berg, A.~C.; and Berg, T.~L. 2016.
\newblock Modeling Context in Referring Expressions.
\newblock In \emph{ECCV}.

\bibitem[{Zhai et~al.(2023)Zhai, Mustafa, Kolesnikov, and Beyer}]{siglip}
Zhai, X.; Mustafa, B.; Kolesnikov, A.; and Beyer, L. 2023.
\newblock Sigmoid Loss for Language Image Pre-Training.
\newblock In \emph{ICCV}, 11975--11986.

\bibitem[{Zheng et~al.(2024)Zheng, Zhang, Wu et~al.}]{dreamlip}
Zheng, K.; Zhang, Y.; Wu, W.; et~al. 2024.
\newblock {DreamLIP}: Language-Image Pre-training with Long Captions.
\newblock In \emph{ECCV}.

\bibitem[{Zhong et~al.(2022)Zhong, Yang, Zhang et~al.}]{regionclip}
Zhong, Y.; Yang, J.; Zhang, P.; et~al. 2022.
\newblock RegionCLIP: Region-based Language-Image Pretraining.
\newblock In \emph{CVPR}, 16793--16803.

\bibitem[{Zhou, Loy, and Dai(2022)}]{maskclip}
Zhou, C.; Loy, C.~C.; and Dai, B. 2022.
\newblock Extract Free Dense Labels from {CLIP}.
\newblock In \emph{ECCV}, 696--712.

\end{thebibliography}


\begin{thebibliography}{7}
\providecommand{\natexlab}[1]{#1}

\bibitem[{Beyer et~al.(2020)Beyer, H{\'e}naff, Kolesnikov, Zhai, and van~den
  Oord}]{real}
Beyer, L.; H{\'e}naff, O.~J.; Kolesnikov, A.; Zhai, X.; and van~den Oord, A.
  2020.
\newblock Are We Done with {ImageNet}?
\newblock \emph{arXiv:2006.07159}.

\bibitem[{Chen et~al.(2024)Chen, Li, Dong et~al.}]{sharegpt4v}
Chen, L.; Li, J.; Dong, X.; et~al. 2024.
\newblock {ShareGPT4V}: Improving Large Multi-modal Models with Better
  Captions.
\newblock In \emph{ECCV}, 370--387.

\bibitem[{Kirillov et~al.(2023)Kirillov, Mintun, Ravi et~al.}]{sam}
Kirillov, A.; Mintun, E.; Ravi, N.; et~al. 2023.
\newblock Segment Anything.
\newblock In \emph{ICCV}.

\bibitem[{Ramanathan et~al.(2023)Ramanathan, Kalia, Petrovic et~al.}]{paco}
Ramanathan, V.; Kalia, A.; Petrovic, V.; et~al. 2023.
\newblock {PACO}: Parts and Attributes of Common Objects.
\newblock In \emph{CVPR}.

\bibitem[{Xu et~al.(2024)Xu, Xie, Tan et~al.}]{metaclip}
Xu, H.; Xie, S.; Tan, X.~E.; et~al. 2024.
\newblock Demystifying {CLIP} Data.
\newblock In \emph{ICLR}.

\bibitem[{Yu et~al.(2018)Yu, Lin, Shen et~al.}]{mattnet}
Yu, L.; Lin, Z.; Shen, X.; et~al. 2018.
\newblock {MAttNet}: Modular Attention Network for Referring Expression
  Comprehension.
\newblock In \emph{CVPR}.

\bibitem[{Zhao et~al.(2026)Zhao, Lin, Chan, and Hsiao}]{sffclip}
Zhao, C.; Lin, W.; Chan, A.~B.; and Hsiao, J.~H. 2026.
\newblock Fine-grained CLIP fine-tuning with self-annotated region alignment.
\newblock arXiv:2607.13661.

\end{thebibliography}

\clearpage

\appendix
\crefalias{section}{appendix}
\crefalias{subsection}{appendix}
\section*{Supplementary Material}
\suppsecentry{sec:supp-dataset}{Region Annotation Sources}
\suppsubentry{sec:supp-strap-records}{\strap: Prompt, Schema, and Records}
\suppsubentry{sec:supp-mllm}{The \strap \acs{MLLM}: Qwen vs.\ GPT}
\suppsubentry{sec:supp-annotsource}{The Concept-Grounding Alternative}
\suppsecentry{sec:supp-experiments}{Additional Experiments \& Prior Methods}
\suppsubentry{sec:supp-sourcecomp}{Source Comparison at Equal Image Count}
\suppsubentry{sec:supp-trainsource}{Training-Source Ablation}
\suppsubentry{sec:supp-granularity}{Text Granularity for Region-Level Supervision}
\suppsubentry{sec:supp-priorwork}{Comparison to Prior Region Methods}
\suppsubentry{sec:supp-ovseg-qual}{Qualitative Segmentation}
\suppsubentry{sec:supp-saco-per-domain}{SACo-Gold Per-Domain Breakdown}
\suppsubentry{sec:supp-fgovd-tracks}{FG-OVD Per-Track Breakdown}
\suppsubentry{sec:supp-objectsize}{Accuracy by Region Size}
\suppsubentry{sec:supp-datascale}{Training-Data Scaling}
\suppsubentry{sec:supp-repro}{MaskInversion's Learning Rate}
\suppsubentry{sec:supp-vocab}{The Class-Name Vocabulary}
\suppsubentry{sec:supp-pixclip}{PixCLIP's Readout Protocol}
\suppsubentry{sec:supp-mi-siglip2}{MaskInversion on SigLIP2}
\suppsecentry{sec:supp-crossbackbone}{Backbone Generalization: Details}
\suppsecentry{sec:supp-protocol}{Evaluation Protocol}
\suppsubentry{sec:supp-benchmarks}{Benchmarks, Metrics, Vocabularies}
\suppsubentry{sec:supp-metrics}{Secondary Metrics}
\suppsubentry{sec:supp-geometry}{Box versus Mask Conditioning}
\suppsubentry{sec:supp-dedup}{Train--Test Overlap Audit}
\suppsecentry{sec:supp-trainsetup}{Training Setup}
\suppsubentry{sec:supp-training}{Training Details}
\suppsubentry{sec:supp-hardneg}{Training-Time Hard Negatives}
\suppsubentry{sec:supp-wiseft}{WiSE-FT and the $\alpha$ Grid}
\bigskip

\section{Region Annotation Sources}
\label{sec:supp-dataset}

This appendix documents how the \strap annotations of \Cref{sec:annotation}
are produced and evaluated, and describes the caption-grounded
alternative. The comparisons between the two sources are in
\Cref{sec:supp-experiments}.

\subsection{\strap: Prompt, Schema, and Records}
\label{sec:supp-strap-records}

\paragraph{Prompt and schema.}
To instruct the \ac{MLLM}, we provide two fixed texts along with the image. The
prompt states the annotation rules, one block per group of fields. The schema
states the shape of the answer, and the \ac{MLLM} decodes under it.
The schema is closed. It fixes the field set and asks for every field, so each
object fills the same slots and marks a detail absent rather than leaving it out.
Boxes and points are normalized, so a record stays valid at whatever resolution
the image is later loaded at. Each object also carries an anchor point at the
center of its visible mass and a textual location such as ``center-left
foreground''. \Cref{fig:supp-prompt,fig:supp-schema} show the abridged
prompt and the layout of the schema.

\begin{figure*}[t]
  \newcommand{\pphead}[1]{\par\vspace{2.5pt}{\noindent\bfseries #1\par}}
  \newcommand{\ppline}[1]{{\hangindent=1em\hangafter=1\noindent #1\par}}
  \newcommand{\ppdots}{{\normalfont\itshape\color{seargray}\ldots}}
  \centering
  \begin{minipage}[t]{0.485\textwidth}
    \scriptsize\ttfamily\raggedright
    \ppline{Analyze the input image and return a structured inventory of
      visible objects with hierarchical classification, confidence scores,
      spatial location, salience-based detail tiering, contextual typicality,
      confusable alternatives, structured attributes, interactions, readable
      text, and part-level annotation for salient objects.}
    \ppline{Instructions:}
    \pphead{Object identification}%
    \ppline{- Identify all objects that are visible or partially visible in
      the image, including background elements.}
    \ppline{\ppdots}%
    \pphead{Detail tiering by salience}%
    \pphead{Intrinsic parts and associated items (salient objects only)}%
    \pphead{Grouping}%
    \pphead{Renditions}%
    \pphead{Basic label}%
    \pphead{Hierarchical naming (salient objects only)}%
  \end{minipage}\hfill
  \begin{minipage}[t]{0.485\textwidth}
    \scriptsize\ttfamily\raggedright
    \pphead{Recognition basis}%
    \pphead{Confusable classes (salient objects only)}%
    \pphead{Location}%
    \pphead{Contextual typicality (salient objects only)}%
    \pphead{Attributes}%
    \pphead{Text}%
    \pphead{Interactions}%
    \pphead{Scene context}%
    \pphead{Uncertain items}%
    \pphead{Output rules:}%
    \ppline{- Include only what is visible in the image.}
    \ppline{- Return valid JSON only.}
    \ppline{- Follow the JSON schema exactly.}
    \ppline{- Do not add extra keys.}
    \ppline{- Use null where the schema allows null and the detail is not
      visually supportable.}
    \ppline{- Set intrinsic\_parts and associated\_items to empty arrays for
      low-salience objects (salience < 0.5).}
  \end{minipage}
  \caption{\textbf{The \strap annotation prompt, abridged.} Lines shown are
  verbatim. Middle blocks are reduced to their names. The full 138-line prompt
  is in the non-technical supplementary.}
  \label{fig:supp-prompt}
\end{figure*}

\begin{figure*}[t]
  \newcommand{\pptree}[2]{{\hangindent=#1\hangafter=1\noindent #2\par}}
  \centering
  \begin{minipage}{0.9\textwidth}
    \scriptsize\ttfamily\raggedright
    \pptree{0em}{record}
    \pptree{1.8em}{|-~image\_summary, scene\_context}
    \pptree{1.8em}{|-~objects[]}
    \pptree{3.6em}{|~~|-~id, count, group\_id, salience}
    \pptree{3.6em}{|~~|-~basic\_label, brief\_description}
    \pptree{3.6em}{|~~|-~rendition \{medium, depicts\}}
    \pptree{3.6em}{|~~|-~recognition\_requires\_text,
      recognition\_requires\_context}
    \pptree{3.6em}{|~~|-~hierarchy \{coarser\_levels[], basic\_confidence,
      finer\_levels[], confidence\_note\}}
    \pptree{3.6em}{|~~|-~confusable\_with[] \{class, reason\}}
    \pptree{3.6em}{|~~|-~context\_typicality \{is\_typical\_context,
      context\_note\}}
    \pptree{3.6em}{|~~|-~location \{anchor\_point, bounding\_box\},
      bounding\_description}
    \pptree{3.6em}{|~~|-~visibility, occluded\_by\_id}
    \pptree{3.6em}{|~~|-~intrinsic\_parts[]}
    \pptree{3.6em}{|~~|-~associated\_items[] \{item, relation, covers,
      object\_id\}}
    \pptree{3.6em}{|~~|-~attributes \{colors, materials, pose\_or\_state,
      size\_cue, expression, markings, clothing, condition, other\}}
    \pptree{3.6em}{|~~|-~text\_on\_object[] \{text, location\_on\_object,
      legibility\}}
    \pptree{1.8em}{|-~interactions[] \{object\_ids, kind,
      direction \{from\_object\_id, to\_object\_id, is\_directional\}, note\}}
    \pptree{1.8em}{|-~global\_text[] \{text, location, legibility\}}
    \pptree{1.8em}{|-~uncertain\_or\_ambiguous\_items[] \{description,
      possible\_classes, reason\}}
  \end{minipage}
  \caption{\textbf{Layout of the \strap JSON schema.} \texttt{[]} marks
  an array and \texttt{\{\}} the fields of a nested object. The full 478-line
  schema is in the non-technical supplementary.}
  \label{fig:supp-schema}
\end{figure*}

\paragraph{Object entries.}
The prompt asks for a salience score per object and ties the amount of detail to
it. Objects at $0.5$ and above get the full entry. Objects below it get a label,
a box, a visibility flag and their colors. The threshold bounds the output length
on crowded images and spends the token budget on the objects a region query is
most likely to name. Beyond the fields of \Cref{sec:annotation}, a full entry
records what the object is made of, what state it is in, and what it could be
mistaken for. Parts come in two kinds. \emph{Intrinsic parts} are the visible
structural components of the object. \emph{Associated items} are things worn,
carried or mounted, each bound to the parts it covers and to its own object id
when it is annotated separately. A backpack on a person is tied to that person's
back rather than left as a nearby object. State covers visibility, the occluder,
the visible attributes such as color, material, pose and condition, and any text
on the object. \emph{Confusable categories} name the visually similar
alternatives, with a reason for each. Repeated instances stay separate entries
and share a group id, and only large sets of indistinguishable instances collapse
into one entry with a count. A depiction is labeled by its medium, so a painting
of a dog is a painting that depicts a dog and the readout never learns it is a
dog. Two flags mark objects whose identity rests on reading text or on the
surrounding scene. Of these fields, the readout uses the box, label fields,
and description, with the confusable categories serving as negatives
(\Cref{sec:supp-hardneg}). Parts and attributes are released unused, so the same
2M records already support part-level and attribute-level supervision with no
second annotation pass.

\paragraph{Image-level entries.}
A record also describes the image as a whole. The summary and the scene context
are one sentence each. The interaction list names the pairs of objects that
visibly interact, with the kind of interaction and which object is its subject.
Text that belongs to no single object is kept apart from text on an object. What
the model cannot commit to goes into a list of uncertain items instead of being
guessed into an object entry. No image-level field feeds the readout.

\paragraph{Running the pipeline on a new collection.}
The pipeline requires only an \ac{MLLM}, the prompt and schema, and sufficient
inference compute. It requires no captions, class list, detector, or
corpus-specific knowledge, so it can be applied to any natural-image
collection, including domains not covered by existing caption corpora. Nothing
is tuned per corpus, unlike the grounding alternative in
\Cref{sec:supp-annotsource}. With local compute, the pipeline can use an
open-weight model and incurs only GPU cost. Otherwise, a paid API can process
the same prompt and schema.

\paragraph{Limitations.}
A record is only as good as its \ac{MLLM}. The model can hallucinate an object or
an attribute. \Cref{sec:supp-mllm} measures that gap against \ac{VG} ground
truth. We did not explore prompt design extensively, because every variant costs a
full inference run. The prompt can still be rewritten to give better output on
the same task, or extended with new fields for a different one.

\subsection{The \strap \acs{MLLM}: Qwen vs.\ GPT}
\label{sec:supp-mllm}

We compare two \acp{MLLM}. \textbf{GPT-5.4} is a paid, closed-API model with
undisclosed weights and size. \textbf{Qwen3.6-35B-A3B}~\citep{qwen36} is an openly available
$\sim$35B-parameter model that can be run locally. We run the annotation pipeline
with both over \ac{VG} images~\citep{visualgenome} and evaluate the records
against \ac{VG} ground truth on the shared 43{,}717-image intersection covered by
both models. The matching protocol is stated in the caption of
\Cref{tab:mllm-anno}.

\Cref{tab:mllm-anno} reports aggregate
statistics. The open $\sim$35B model wins on every box-matched metric: it has
higher precision ($54.6$ vs.\ $36.0$), higher recall ($18.8$ vs.\ $15.3$),
better localization (mean \ac{IoU} $76.6$ vs.\ $71.0$), and better label
agreement ($64.0$ vs.\ $60.0$), despite emitting fewer predictions overall
($332$K vs.\ $411$K). When box geometry is excluded from matching, the closed
model leads on semantics alone (concept F1 $42.5$ vs.\ $39.7$). The open model
therefore gains on localization and loses slightly on semantics. Both models under-annotate
relative to \ac{VG}'s dense labeling ($7.6$ and $9.4$ objects per image vs.\ $22.1$ in
\ac{GT}), which caps recall. Matched-pair \ac{IoU} is high for both while
precision and recall remain low, so errors are dominated by label and
coverage mismatch rather than by localization.

We annotate \strap with the open model. It runs locally, so the exact weights
behind every record are known and the run can be repeated at any time. A closed
API offers neither guarantee, because the model served under a given name can
change between runs.

\begin{table}[t]
    \centering
    \small
    \setlength{\tabcolsep}{5pt}
    \begin{tabular}{lcc}
        \toprule
        Metric & GPT-5.4 & Qwen3.6-35B-A3B  \\
               & \emph{(closed, paid)} & \emph{(open, $\sim$35B)} \\
        \midrule
        \multicolumn{3}{l}{\emph{Counts}}\\
        Objects / image (avg)      & 9.4       & 7.6 \\
        Predicted objects          & 411{,}457 & 332{,}273 \\
        Matched objects            & 148{,}028 & \textbf{181{,}584} \\
        \midrule
        \multicolumn{3}{l}{\emph{Localization $+$ semantics (box-matched)}}\\
        Precision (\%)             & 36.0      & \textbf{54.6} \\
        Recall (\%)                & 15.3      & \textbf{18.8} \\
        F1 (\%)                    & 21.5      & \textbf{28.0} \\
        Mean IoU (\%)              & 71.0      & \textbf{76.6} \\
        Label agreement (\%)       & 60.0      & \textbf{64.0} \\
        Precision, salient (\%)    & 48.5      & \textbf{67.4} \\
        \midrule
        \multicolumn{3}{l}{\emph{Semantics only (no box matching)}}\\
        Concept precision (\%)        & \textbf{39.2} & 36.9 \\
        Concept recall (\%)        & \textbf{46.3} & 42.9 \\
        Concept f1 (\%)        & \textbf{42.5} & 39.7 \\
        \bottomrule
    \end{tabular}
    \caption{\textbf{Comparison of GPT-5.4 and
    Qwen3.6-35B-A3B~\citep{qwen36} for structured object annotation.}
    Both models are evaluated against Visual Genome ground
    truth on the 43{,}717 images they jointly annotated. Box-based metrics use
    one-to-one Hungarian matching that maximizes total IoU. Label agreement
    measures heuristic word overlap between matched object names. Concept
    metrics evaluate object names without box matching, isolating semantics
    from localization. All metrics below the counts are
    percentages. Bold denotes the better model where one direction is better.}
    \label{tab:mllm-anno}
\end{table}

\subsection{The Concept-Grounding Alternative}
\label{sec:supp-annotsource}

Region-pool training needs, for every image, a set of boxes and a short
text for each box. Before settling on \strap, we built the standard
alternative, \emph{concept grounding}, which recovers regions from an
image caption instead of asking for them directly. Applied at scale it
annotates $2.83$M CC3M images and $3.03$M DataComp-1B images.

Concept grounding proceeds in two steps. First, an \ac{LLM}
(Qwen3-4B-Instruct-2507) decomposes the caption into a structured list of
concepts, one per distinct visible thing, background and scene elements
included. A concept is deliberately more than a bare noun: it also
carries the adjectives describing the object, the actions bound to it,
its basic-level category, how many instances the caption implies, and a
rich referring expression, the most complete description the caption
supports. A grounding prompt can then be composed at any granularity,
from the bare noun to the rich expression. Second, an open-vocabulary
detector (OWLv2~\citep{owlv2}) localizes the concepts in a single forward
pass that takes all concept phrases of the image as its text queries. The
detector emits a fixed set of box proposals, each carrying a
class-agnostic objectness score and a similarity score against every
query. We keep the proposals with the highest objectness, deduplicate
them by non-maximum suppression, and assign every surviving box the
concept it scores highest against, capping the boxes kept per concept by
the number of instances the caption implies.

The original captions of both corpora are short and noisy, so we ground
re-captions instead. For CC3M, we ground both the short and long
ShareGPT4V~\citepsupp{sharegpt4v} variants of the DreamLIP~\citep{dreamlip}
re-captions (\emph{shortSV} and \emph{longSV}). The longSV captions mention
more objects per image. For DataComp-1B we ground the UCSC-VLAA
Recap-DataComp-1B~\citep{recapdatacomp} re-captions.

\begin{figure*}[t]
    \centering
    {\footnotesize
    \hspace*{0.004664\textwidth}%
    \makebox[0.326493\textwidth]{shortSV grounded concepts}%
    \hspace{0.005597\textwidth}%
    \makebox[0.326493\textwidth]{longSV grounded concepts}%
    \hspace{0.005597\textwidth}%
    \makebox[0.326493\textwidth]{\strap}%
    \par\vspace{2pt}}
    \includegraphics[width=\textwidth]{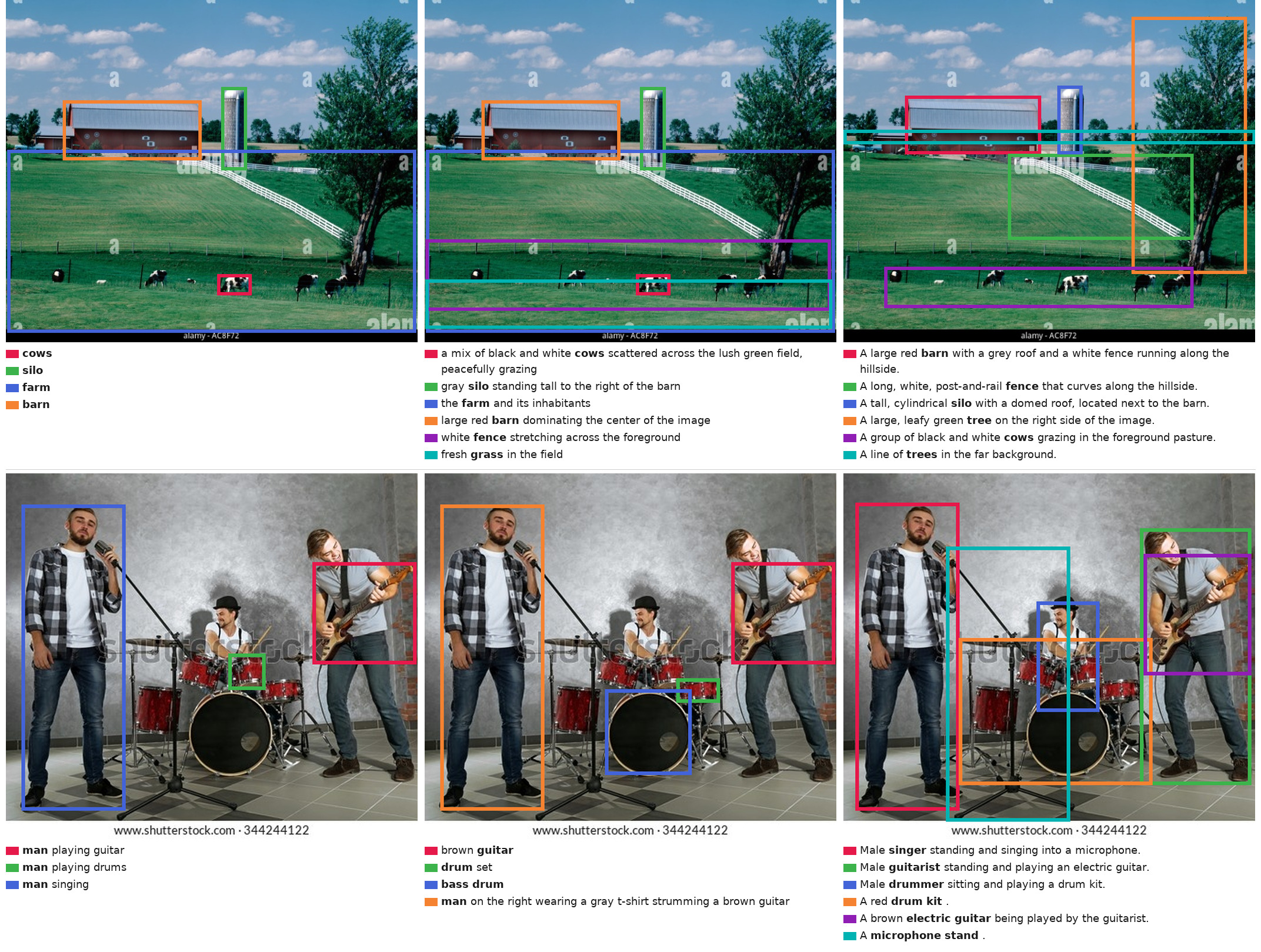}
    \caption{\textbf{Qualitative comparison of annotation sources on two CC3M images.}
    Concept grounding extracts phrases from shortSV (left) or longSV (middle)
    DreamLIP re-captions~\citep{dreamlip} and localizes them with
    OWLv2~\citep{owlv2}. \strap (right) annotates each
    object directly in one MLLM pass. Matching colors associate each
    box with its text below the image. Zoom in for better readability.}
    \label{fig:supp-annotsource}
\end{figure*}

The pipeline is bounded by the caption on both sides: what the caption
does not mention is never annotated, and each region's text is only as
specific as the sentence it was extracted from.
\Cref{fig:supp-annotsource} shows what the two pipelines produce on
the same CC3M images. Grounding annotates the terms the caption supplies,
scene-level ones included, and inherits the detector's localization
errors, whereas \strap returns one box and one description per object. It
is also the more brittle pipeline to operate: it exposes many more
choices than a single \ac{MLLM} pass, among them the caption source, the
granularity of the grounding prompt, the detection-score threshold, and
how plurals are turned into boxes, and the settings that work for one
caption style do not transfer to another, so each new corpus needs
retuning.

\section{Additional Experiments and Prior Methods}
\label{sec:supp-experiments}

\Cref{sec:supp-dataset} builds two region annotation pipelines: \strap, one
\ac{MLLM} pass over each image (\Cref{sec:supp-strap-records}), and concept
grounding, which decomposes an image caption into concepts and localizes them
with a detector (\Cref{sec:supp-annotsource}). Concept grounding is not our
design. It follows the caption-grounding pipelines of \Cref{sec:related} and
stands in here for the conventional recipe.

This appendix first compares the two sources as training data, at equal image
count (\Cref{sec:supp-sourcecomp}) and at native scale
(\Cref{sec:supp-trainsource}). It then presents \Cref{tab:priorwork}, the
comparison to prior region recognition methods. Next it extends the reported
results of \Cref{tab:recognition,tab:finegrained}, breaking their means down
by domain, by track, and by region size. It closes with documentation of how
each baseline was configured and reproduced, and with a transfer of the
annotations to a detector head.

\subsection{Source Comparison at Equal Image Count}
\label{sec:supp-sourcecomp}

\Cref{tab:app-annotsource,tab:app-annotsource-bench} read the same finetunes two
ways, on the development suite and on the test benchmarks. Both vary only the
annotation pipeline.
\Cref{sec:supp-trainsource} does the same at each pipeline's native scale.

\paragraph{\strap leads the development suite.}
\Cref{tab:app-annotsource} scores the runs on the suite that selected every
checkpoint in this paper. \strap leads the balanced dev mean at $41.9$, against
$40.6$ for the stronger grounding arm and $37.4$ for the weaker. It leads five
of the six columns and ties on the negative-outrank rate, though three of those
leads sit under a point.

\paragraph{Neither source dominates the test suite.}
The split is uneven. Against the stronger
grounding arm \strap takes RefCOCO, RefCOCOg, FG-OVD and ImageNet-A by $3.8$ to
$15.2$ points, and gives up the six remaining columns by $1.4$ to $3.0$.
The two suites disagree because they weight the tasks differently. The dev mean
is two naming probes against two fine-grained ones, whereas the test suite is six
naming columns against four.
Caption-derived concepts inherit the caption's object
vocabulary, which is what naming rewards, whereas a model describing each
region freely emits far more attribute-bearing text.
\Cref{sec:supp-granularity} separates those two effects inside \strap, where
the pipeline is fixed and only the text field changes. A record's category
labels beat its free-form description on region naming, and the description
beats them on attributes. A \strap-trained readout is asked to serve both
category naming and fine-grained description at once (\Cref{sec:objective}), so
a gain on one text type can cost the other. TIPSv2~\citep{tipsv2} splits
the two, learning a separate \texttt{[CLS]} token per caption source.
Grounding long captions
beats grounding short ones, which is expected: the longer caption mentions more
of the image, so more regions are recovered.

\paragraph{Confounds.}
Only the
structured records carry \emph{confusable-with}
categories, so the \strap arms train with hard negatives the grounded arms
cannot supply. We keep them on. The one \ac{MLLM} pass that names a region also
names what it could be mistaken for, from the same visual evidence, so the hard
negatives are a property of the pipeline rather than an extra granted to one
arm. Removing them would understate what the source delivers. They do confound
the comparison. A control at Base scale puts their effect at
${\approx}0.5$ points on the composite selection metric
(\Cref{sec:supp-hardneg}), well below the gaps reported here.

\begin{table*}[t]
\centering
\setlength{\tabcolsep}{4pt}
\begin{tabular}{lcccccc@{\hspace{1em}}c}
\toprule
Annotation source & \multicolumn{3}{c}{SACo (metaclip)} & VG region & VG attribute & VG reg.$\to$phrase & Dev mean \\
\cmidrule(lr){2-4}
 & top-1 $\uparrow$ & top-5 $\uparrow$ & neg-outrank $\downarrow$ & top-1 $\uparrow$ & top-1 $\uparrow$ & top-1 $\uparrow$ & $\uparrow$ \\
\midrule
Untuned SigLIP2-B/16-384        & 23.6 & 62.0 & 47.0 & 27.8 & 41.6 & 25.2 & 29.6 \\
\midrule
concept grounding (shortSV) & 27.1 & 67.7 & 40.6 & 42.6 & 49.4 & 30.3 & 37.4 \\
concept grounding (longSV)  & 29.3 & 69.9 & \textbf{38.4} & 46.8 & 51.9 & 34.4 & 40.6 \\
\strap (ours)               & \textbf{29.9} & \textbf{70.1} & \textbf{38.4} & \textbf{47.2} & \textbf{53.7} & \textbf{36.6} & \textbf{41.9} \\
\midrule
\multicolumn{8}{l}{\textit{Two-stage curriculum, not a single annotation source}} \\
grounded (longSV) $\rightarrow$ \strap & 29.7 & 68.2 & 41.3 & 49.6 & 61.1 & 39.6 & 45.0 \\
\bottomrule
\end{tabular}
\caption{\textbf{Controlled comparison of training-annotation sources on the
same fixed set of 362k CC3M images: development-suite results.}
This table and \Cref{tab:app-annotsource-bench} evaluate the same finetuned
models: here on the validation suite used for model selection, and there on the
held-out test benchmarks. Only the source of the boxes and region texts changes.
Concept grounding extracts concepts from shortSV or longSV DreamLIP
re-captions~\citep{dreamlip} with an LLM and localizes them with
OWLv2~\citep{owlv2}, whereas \strap uses one structured MLLM
pass. The final row is a two-stage curriculum with three epochs of
longSV-grounded pretraining followed by one epoch on \strap. \emph{Dev mean} is
the checkpoint-selection score. Bold marks the best single-source result.}
\label{tab:app-annotsource}
\end{table*}

\begin{table*}[t]
    \centering
    \footnotesize
    \begin{tabular}{@{}l cccc c cccc cc@{}}
        \toprule
        & \multicolumn{4}{c}{\emph{Fine-grained language}} & & \multicolumn{6}{c}{\emph{Category naming}} \\
        \cmidrule(lr){2-5}\cmidrule(lr){7-12}
        & Ref & Ref & Phrase & FG-OVD & & COCO & LVIS & SACo & VG & Object & IN-A \\
        Annotation source & COCO & COCOg & Cut & macro & & val2017 & v1 & & 5k & 81 & \\
        \midrule
        \multicolumn{12}{@{}l}{\emph{Untuned SigLIP2-B/16-384, as released}} \\
        SigLIP2 - baseline & 42.0 & 59.9 & 61.1 & 42.2 & & 67.5 & 39.3 & 55.4 & 38.4 & 69.3 & 58.8 \\
        \midrule
        \multicolumn{12}{@{}l}{\emph{Concept grounding: re-caption $\to$ \ac{LLM} concepts $\to$ OWLv2 boxes}} \\
        shortSV & 40.9 & 61.9 & 70.9 & 44.9 & & 67.4 & 40.6 & 56.5 & 51.9 & 74.7 & 46.7 \\
        longSV  & 48.1 & 64.8 & \textbf{72.5} & 50.4 & & \textbf{68.6} & \textbf{41.4} & \textbf{57.3} & \textbf{55.0} & \textbf{76.8} & 43.3 \\
        \midrule
        \multicolumn{12}{@{}l}{\emph{One structured \ac{MLLM} pass}} \\
        \strap (ours) & \textbf{63.3} & \textbf{73.0} & 70.9 & \textbf{56.4} & & 67.2 & 39.0 & 55.8 & 52.0 & 74.5 & \textbf{47.1} \\
        \midrule
        \multicolumn{12}{@{}l}{\emph{Two-stage curriculum, not a fourth annotation source}} \\
        grounded (longSV) $\to$ \strap & 60.8 & 72.9 & 73.0 & 55.1 & & 70.1 & 41.9 & 57.1 & 57.4 & 74.9 & 42.7 \\
        \bottomrule
    \end{tabular}
    \caption{\textbf{Controlled comparison of training-annotation sources on the
    same fixed set of 362k CC3M images: test-benchmark results.}
    This table evaluates the same models as \Cref{tab:app-annotsource}.
    SigLIP2-B/16-384 is trained on images annotated using
    grounded shortSV or longSV DreamLIP re-captions~\citep{dreamlip}, or a
    single structured MLLM pass (\strap). All
    single-source runs use the same settings; only the annotation source
    changes. \strap performs best on most fine-grained-language benchmarks,
    whereas grounded supervision is generally stronger for category naming,
    whose basic object labels are often present in the re-captions. The final
    row is a separate two-stage curriculum: it first trains on $2.83$M
    longSV-grounded images and then on the same \strap data. Its additional
    gains likely reflect exposure to a larger and more diverse set of concepts,
    rather than the annotation source alone. This curriculum is included only
    as an ablation; reported \strap results throughout the other experiments
    use single-stage \strap training. The untuned SigLIP2 row is a reference,
    not a competitor. All scores are percentages and higher is better. Bold
    denotes the best of the three single-source runs in each column, so neither
    reference row competes for it.}
    \label{tab:app-annotsource-bench}
\end{table*}

\subsection{Training Source: Grounded Concepts, \strap, or Both}
\label{sec:supp-trainsource}

\Cref{tab:app-annotsource-bench} compares annotation sources in isolation at
equal image count. Every reported model trains on \strap alone. This section
asks what that choice costs. The conventional alternative grounds concepts from
re-captions. A third recipe runs both, grounding first and finetuning on \strap
after. \Cref{tab:app-trainsource} scores all three on the reported test
benchmarks.
Only the training data changes across the six trained rows.
Each run selects its checkpoint on the dev
suite of \Cref{sec:benchmarks}, as everywhere else in the paper.

\paragraph{Effect of the \strap finetune.}
Adding a \strap stage on top of grounded concepts gains most in fine-grained
language: ${+}9.6$ on FG-OVD and ${+}6.2$ on
RefCOCO for the head-only models, ${+}9.3$ and ${+}7.2$ with LoRA. Category
naming moves less, from ${-}0.9$ to ${+}5.8$. ImageNet-A recovers by
${+}6.1$ head-only, because concept pretraining alone damages the
dominant-object controls most.

\paragraph{\strap is the stronger single source.}
Against grounded concepts alone, \strap wins seven of the
ten columns at both training scopes, on a third as many images. It loses
PhraseCut, VG-5k and Object-81, the same three at both scopes. The SACo margin
is under half a point and COCO is narrow head-only. The rest are wide, up to
${+}14.1$ on RefCOCO. One \ac{MLLM} pass therefore yields more region ability than
a caption-grounding pipeline over nearly three times as many images.

\paragraph{The two sources trade off.}
\strap alone is the better source for referring expressions, by ${+}5.2$ on
RefCOCO and ${+}1.2$ on RefCOCOg relative to the two-stage recipe in the
head-only setting, and
${+}6.9$/${+}2.4$ with LoRA. The two-stage recipe is the better one for naming,
by ${+}1.8$ on COCO and ${+}3.4$ on VG-5k head-only, and it wins every naming
column of \Cref{tab:app-trainsource} except ImageNet-A. The five naming
benchmarks omitted from that table follow the same pattern, with one exception:
ImageNet-S$_{919}$, where the two-stage LoRA model is $1.0$ behind. The grounded
stage covers far more distinct images, so we read the naming edge as concept
coverage rather than annotation quality. The second stage is short: the
two-stage model reaches its best checkpoint after $976$ optimizer steps of
\strap finetuning, under half an epoch.
We still keep the single stage. It is the simpler claim, one annotation source
and one training stage, and it is stronger on the language-focused benchmarks.
We expect the balance to shift further as more \strap data is
generated.

\paragraph{Confounds.}
The concepts-only rows are not a one-variable change against the \strap rows.
They differ in annotation source, in image count ($5.88$M against $2.00$M), and
in hard negatives, which only \strap supplies
(\Cref{sec:supp-sourcecomp}). They therefore bound what the conventional recipe
delivers under our training setup rather than isolate the effect of the
annotation pipeline. \Cref{tab:app-annotsource-bench} is the controlled comparison, at equal
image count on one frozen CC3M index.

\begin{table*}[t]
    \centering
    \footnotesize
    \setlength{\tabcolsep}{4pt}
    \renewcommand{\arraystretch}{1.15}
    \begin{tabular}{@{}l cccc c cccc cc@{}}
        \toprule
        & \multicolumn{4}{c}{\emph{Fine-grained language}} & & \multicolumn{6}{c}{\emph{Category naming}} \\
        \cmidrule(lr){2-5}\cmidrule(lr){7-12}
        & Ref & Ref & Phrase & FG-OVD & & COCO & LVIS & SACo & VG & Object & IN-A \\
        Training source & COCO & COCOg & Cut & macro & & val2017 & v1 & & 5k & 81 & \\
        \midrule
        \multicolumn{12}{@{}l}{\emph{Frozen SigLIP2-L/16-384, as released}} \\
        SigLIP2 - baseline & 45.6 & 59.6 & 55.7 & 35.6 & & 67.2 & 41.1 & 55.9 & 38.3 & 70.5 & 73.7 \\
        \midrule
        \multicolumn{12}{@{}l}{\emph{Grounded concepts only ($5.88$M images, no hard negatives)}} \\
        MAP head         & 50.6 & 67.6 & 73.5 & 44.7 & & 76.9 & 46.7 & 59.1 & 60.4 & \textbf{85.2} & 59.2 \\
        \quad ${+}$ LoRA & 49.2 & 66.2 & 73.9 & 46.7 & & 76.7 & 46.4 & 59.9 & 61.0 & 82.7 & 54.6 \\
        \midrule
        \multicolumn{12}{@{}l}{\emph{\strap only ($2.00$M images), the headline recipe}} \\
        MAP head         & 62.0 & 72.6 & 73.4 & 55.4 & & 77.2 & 49.7 & 59.4 & 57.0 & 82.1 & \textbf{66.1} \\
        \quad ${+}$ LoRA & \textbf{63.3} & \textbf{73.8} & 72.8 & \textbf{56.9} & & 78.5 & 50.0 & 60.2 & 57.1 & 82.4 & 63.4 \\
        \midrule
        \multicolumn{12}{@{}l}{\emph{Grounded concepts $\to$ \strap ($5.88$M then $2.00$M images), the optional extra stage}} \\
        MAP head         & 56.8 & 71.4 & 74.3 & 54.3 & & 79.0 & 50.1 & 61.0 & 60.4 & 84.3 & 65.3 \\
        \quad ${+}$ LoRA & 56.4 & 71.4 & \textbf{74.9} & 56.0 & & \textbf{79.9} & \textbf{52.2} & \textbf{62.2} & \textbf{61.7} & 83.6 & 61.6 \\
        \bottomrule
    \end{tabular}
    \caption{\textbf{Comparison of grounded-concept and \strap training.}
    We train SigLIP2-L/16-384 using: (1) grounded concepts only ($5.88$M
    images), (2) \strap only ($2.00$M images), or (3) grounded-concept
    pretraining followed by \strap finetuning. The recipes therefore differ in
    both annotation source and number of annotated images. \strap-only training
    is strongest on most fine-grained-language benchmarks and outperforms
    grounded-concept training on several category-naming benchmarks despite
    using fewer images. Adding grounded-concept pretraining generally improves
    category naming because its larger image set exposes the model to a broader
    and more diverse range of concepts. The two-stage recipe is included as an
    ablation; all headline results in the main paper use single-stage \strap
    training. The frozen SigLIP2 row evaluates the released backbone with the
    \sear readout and serves as a reference. All scores are percentages and
    higher is better. Bold denotes the best trained result in each column.}
    \label{tab:app-trainsource}
\end{table*}

\subsection{Text Granularity for Region-Level Supervision}
\label{sec:supp-granularity}

Each \strap record carries three text fields per region: a basic-level label, a
finest-level label, and a brief free-form description. Training draws one of the three
uniformly per region (\Cref{sec:supp-training}). \Cref{tab:granularity} is the
ablation that settled that choice. It trains the pooling head under each text choice
in turn and scores the result on the dev suite of
\Cref{sec:supp-benchmarks}. No test benchmark appears here, because the text
granularity was fixed before any test number was read.

\paragraph{Uniform sampling beats every individual text field.}
\emph{Mix} leads region recognition on both dev probes, gives the lowest SACo
negative-outrank rate, and leads region-caption retrieval in both directions. No
individual text field matches it on those five columns. The three fields teach
different things, so drawing from all of them is worth more than committing to
the best one.

\paragraph{Attributes favor the brief description.}
\emph{Brief} is the exception. It leads attribute recognition and trails
\emph{mix} everywhere else. Attribute accuracy rewards text that names the
attribute and little else, while recognition and retrieval reward the variety.
We keep \emph{mix} and accept the attribute cost, since naming is the headline
claim and attributes are one column of the suite.

\paragraph{Location clauses hurt.}
Appending a bounding-box or textual-location clause to a text field reduces
region-recognition performance on both probes and raises the negative-outrank
rate on both. The readout already
receives the region as geometry, so restating it in words adds tokens that carry
nothing the model needs. We compose no location clause into the training text.

\begin{table*}[t]
\centering
\footnotesize
\setlength{\tabcolsep}{5pt}
\renewcommand{\arraystretch}{1.15}
\begin{tabular}{@{}lccccccc@{}}
\toprule
Text granularity & \multicolumn{2}{c}{SACo (metaclip)} & \multicolumn{2}{c}{VG region} & VG attribute & VG cap.\ i2t & VG cap.\ t2i \\
\cmidrule(lr){2-3}\cmidrule(lr){4-5}\cmidrule(lr){6-6}\cmidrule(lr){7-7}\cmidrule(lr){8-8}
 & top-1 $\uparrow$ & neg-outrank $\downarrow$ & top-1 $\uparrow$ & neg-outrank $\downarrow$ & top-1 & top-1 & top-1 \\
\midrule
basic            & 29.72 & 37.71 & 47.74 & 20.14 & 55.16 & 35.80 & 44.76 \\
finest           & 29.42 & 38.67 & 47.89 & \textbf{19.61} & 58.16 & 36.31 & 43.68 \\
brief            & 27.86 & 43.13 & 43.49 & 24.78 & \textbf{61.45} & 36.31 & 44.71 \\
mix              & \textbf{30.09} & \textbf{37.19} & \textbf{48.07} & 20.20 & 59.37 & \textbf{37.94} & \textbf{46.11} \\
basic + bounding & 26.89 & 42.81 & 40.59 & 22.98 & 49.10 & 32.21 & 38.97 \\
brief + bounding & 26.98 & 44.26 & 40.95 & 27.07 & 59.03 & 35.64 & 42.22 \\
brief + finest   & 27.85 & 43.61 & 43.30 & 24.73 & 60.48 & 36.58 & 44.42 \\
\bottomrule
\end{tabular}
\caption{\textbf{Effect of text granularity in region-level supervision on the
development suite.}
Each row trains the MAP head of \searsig using a different choice of text from
the corresponding \strap record, whose fields are illustrated in
\Cref{fig:annot_pipeline}. \emph{Basic} and \emph{finest} use the corresponding
category labels, \emph{brief} uses the free-form description, and \emph{mix}
uniformly samples among all three. \emph{${+}$ bounding} adds an explicit
textual-location clause, while \emph{brief + finest} combines the two fields.
This supervision was selected before examining test results. \emph{Mix}
performs best overall,
\emph{brief} is strongest for attribute recognition, and adding explicit
location text consistently hurts performance. Bold denotes the best result in
each column.}
\label{tab:granularity}
\end{table*}

\subsection{Comparison to Prior Region Methods}
\label{sec:supp-priorwork}

\Cref{tab:priorwork} is the paper's one comparison to prior region methods. It
reads out three frozen towers on ten region benchmarks and the two
dominant-object controls, and it separates the readouts that train nothing from
the ones that train. CLIP-L/14-336 is the tower prior methods were proposed on,
EVA02-CLIP-B/16 repeats the comparison at base size against
PixCLIP~\citep{pixclip}, and SigLIP2-L is the backbone the rest of the paper
uses. The main paper reads the CLIP-L block in \Cref{sec:results-priorwork},
and \Cref{tab:priorwork-base} condenses the EVA02 block into task groups.
\Cref{fig:teaser} plots nine of the rows. The table reports the exact
per-benchmark margins, rather than requiring them to be estimated from a radial
plot.

\paragraph{Every training-free readout trades one column group for another.}
MaskCLIP~\citep{maskclip} is the value-projection readout of
\Cref{sec:related}, the one TextRegion builds on. On CLIP-L it beats
\texttt{[CLS]} pooling on COCO and LVIS, loses the other ten columns, and
is last of its block on eight. The other CLIP-L readouts split the table
between them. MaskInversion and TextRegion take recognition and segmentation,
while \texttt{[CLS]} pooling still holds all three RefCOCO columns.
On SigLIP2 the control is the backbone's own \ac{MAP} readout restricted to the
region, which is what a training-free method has to beat to be worth its cost.
It is beaten on all ten region columns, but by three different readouts, and
none of them beats it everywhere. It holds ImageNet-A outright. On ObjectNet,
crop alone beats it. \Cref{sec:supp-mi-siglip2} reads the SigLIP2 block in detail.

\paragraph{Concurrent work.}
SFF-CLIP~\citepsupp{sffclip} appeared while this work was under review and
targets the same fine-grained gap from the opposite direction. It fine-tunes
both CLIP encoders with a self-annotated region--phrase objective, deriving
regions at training time from text-specific heat maps. We instead keep the
\ac{VLM}'s encoders frozen and train only a lightweight region readout, applied
at inference. \Cref{tab:app-sffclip} compares on COCO region classification,
the one benchmark the two papers share, for fine-tuned models. On masks, our
model leads at both scales, by $8.1$ points (B/16) and $10.4$ points (L/14).
On boxes, SFF-CLIP leads at both scales, by $3.7$ points (B/16) and $1.0$
point (L/14). One caveat: SFF-CLIP fine-tunes on COCO train2017,
making this benchmark in-distribution for it.

\Cref{sec:supp-repro,sec:supp-vocab} document the two configuration choices the
baselines' published specifications leave open, both resolved in the baselines'
favor. \Cref{sec:supp-pixclip} documents the one case where the published
specification is not open but different, and says which PixCLIP cells may be
read against that paper. \Cref{fig:alpha-mi} sweeps MaskInversion's anchor
regularizer, which \Cref{sec:supp-repro} reads.

\begin{table*}[t]
    \centering
    \footnotesize
    \setlength{\tabcolsep}{2.6pt}
    \renewcommand{\arraystretch}{1.1}
    \begin{tabular}{@{}l ccc ccc c c cc cc@{}}
        \toprule
        & \multicolumn{3}{c}{Recognition} & \multicolumn{3}{c}{Referring expr.\ (box)} & Ref.\ seg. & FG-OVD & \multicolumn{2}{c}{Open-vocab.\ seg.} & \multicolumn{2}{c}{Dominant object} \\
        \cmidrule(lr){2-4}\cmidrule(lr){5-7}\cmidrule(lr){8-8}\cmidrule(lr){9-9}\cmidrule(lr){10-11}\cmidrule(lr){12-13}
        & COCO & LVIS & VG & Ref & Ref & Ref & Phrase & & Stuff & Object & IN & Obj \\
        Readout & val2017 & v1 & 5k & COCO & COCO+ & COCOg & Cut & macro & 171 & 81 & A & Net \\
        \midrule
        \multicolumn{13}{@{}l}{\emph{CLIP-L/14-336 backbone} --- \emph{training-free}} \\
        {[}CLS] pooling                    & 23.4 & 7.0 & 19.2 & \underline{43.6} & \underline{46.2} & \underline{59.3} & 47.2 & 27.3 & 16.9 & 41.0 & 53.2 & \underline{51.6} \\
        Crop                               & 49.5 & 18.5 & 35.2 & 32.6 & 37.6 & 56.2 & 45.7 & 40.0 & 20.1 & 48.5 & 47.3 & \textbf{52.9} \\
        MaskCLIP value pooling             & 24.6 & 9.0 & 17.0 & 36.1 & 37.9 & 41.6 & 43.8 & 23.7 & 12.9 & 36.3 & 19.7 & 17.3 \\
        MaskInversion                      & \underline{57.0} & 32.6 & 45.6 & 38.6 & 43.3 & 51.9 & 60.4 & 41.3 & 38.4 & 68.6 & 54.0 & 46.1 \\
        TextRegion                         & 56.7 & \underline{34.9} & \underline{46.8} & 43.1 & 46.0 & 48.3 & 66.7 & \underline{41.5} & \underline{43.5} & \underline{72.3} & \underline{54.1} & 47.2 \\
        \cmidrule(lr){2-13}
        \multicolumn{13}{@{}l}{\emph{trained}} \\
        Alpha-CLIP-L                       & 45.2 & 29.1 & 38.8 & 39.7 & 40.6 & 56.7 & \underline{70.6} & 39.5 & 29.9 & 55.9 & \textbf{59.5} & 48.6 \\
        \textbf{\searclip (Ours)}          & \textbf{73.6} & \textbf{41.5} & \textbf{52.4} & \textbf{53.9} & \textbf{55.0} & \textbf{68.0} & \textbf{71.0} & \textbf{45.5} & \textbf{49.3} & \textbf{78.4} & 51.4 & 49.1 \\
        \midrule
        \multicolumn{13}{@{}l}{\emph{EVA02-CLIP-B/16 backbone, 224px} --- \emph{training-free}} \\
        {[}CLS] pooling                    & 30.7 & 11.9 & 17.7 & 43.0 & 45.2 & 60.3 & 48.5 & 27.9 & 17.3 & 41.7 & 36.1 & 44.5 \\
        Crop                               & 54.5 & 22.6 & 39.6 & 45.3 & 50.3 & \underline{64.5} & 53.3 & 40.6 & 23.0 & 51.2 & \textbf{52.8} & \textbf{53.0} \\
        \cmidrule(lr){2-13}
        \multicolumn{13}{@{}l}{\emph{trained}} \\
        PixCLIP-B/16 (alpha channel)       & 26.8 & 11.9 & 10.5 & 49.2 & \textbf{54.5} & 60.4 & 43.5 & 26.1 & 11.0 & 30.1 & 27.5 & 37.2 \\
        \quad $1.5\times$ crop ${+}$ alpha & 49.6 & 26.1 & 29.3 & 34.4 & 39.1 & 56.7 & 46.1 & 43.8 & 19.6 & 46.6 & \underline{52.2} & \underline{48.4} \\
        \textbf{\searevaclip (Ours)}       & \underline{60.2} & \underline{33.4} & \underline{45.5} & \underline{51.3} & 48.1 & \underline{64.5} & \underline{67.5} & \underline{44.7} & \underline{42.6} & \underline{68.2} & 37.0 & 42.4 \\
        \quad ${+}$ LoRA                   & \textbf{64.7} & \textbf{35.9} & \textbf{48.3} & \textbf{55.4} & \underline{51.9} & \textbf{66.5} & \textbf{68.9} & \textbf{45.7} & \textbf{45.0} & \textbf{71.1} & 36.7 & 43.2 \\
        \midrule
        \multicolumn{13}{@{}l}{\emph{SigLIP2-L/16-384 backbone} --- \emph{training-free}} \\
        Mask pooling (\acs{MAP} head)      & 67.2 & 41.1 & 38.3 & 45.6 & 49.5 & 59.6 & 55.7 & 35.6 & 32.3 & 70.5 & \textbf{73.7} & \underline{64.5} \\
        Crop                               & 54.2 & 23.1 & 37.8 & 46.3 & 53.5 & 67.1 & 52.8 & 37.6 & 22.0 & 49.7 & 64.3 & \textbf{67.8} \\
        MaskInversion                      & 60.4 & 39.0 & 43.9 & 41.3 & 46.4 & 56.8 & 65.0 & 35.9 & 37.8 & 69.5 & 56.4 & 52.4 \\
        TextRegion (native res)            & 75.6 & 41.5 & 46.9 & 31.8 & 34.8 & 47.1 & 63.2 & 31.7 & 41.8 & 79.5 & 56.5 & 55.4 \\
        TextRegion (multi-res $+$ filter)  & 69.3 & 39.2 & 47.8 & 37.5 & 42.5 & 50.9 & 66.7 & 27.2 & 38.6 & 72.6 & 39.6 & 44.3 \\
        \cmidrule(lr){2-13}
        \multicolumn{13}{@{}l}{\emph{trained}} \\
        \textbf{\searsig (Ours)}           & \underline{77.2} & \underline{49.7} & \underline{57.0} & \underline{62.0} & \underline{58.6} & \underline{72.6} & \textbf{73.4} & \underline{55.4} & \underline{52.1} & \underline{82.1} & \underline{66.1} & 58.7 \\
        \quad ${+}$ LoRA                   & \textbf{78.5} & \textbf{50.0} & \textbf{57.1} & \textbf{63.3} & \textbf{59.5} & \textbf{73.8} & \underline{72.8} & \textbf{56.9} & \textbf{52.9} & \textbf{82.4} & 63.4 & 59.7 \\
        \bottomrule
    \end{tabular}
    \caption{\textbf{Comparison with alternative region readout baselines and prior
    state-of-the-art region-recognition methods.}
    Each block compares methods built on the same backbone architecture. The
    first row evaluates the released frozen backbone with the corresponding
    \sear readout and serves as the reference. Alpha-CLIP~\citep{alphaclip} and
    PixCLIP~\citep{pixclip} use their released finetuned checkpoints evaluated
    in our common setup. TextRegion~\citep{textregion} uses its multi-resolution
    and filtering variant unless labeled
    \emph{native res}. The indented PixCLIP row uses the $1.5\times$
    crop-and-alpha variant instead of full-frame alpha conditioning.
    MaskCLIP~\citep{maskclip} uses its value-pooling readout.
    MaskInversion~\citep{maskinversion} is our port with $K{=}10$, learning rate
    $0.1$, and anchor $\alpha{=}0$. All baseline values are produced by our
    evaluation rather than copied from the original papers. The trained \sear
    models lead nearly all region-focused columns in each backbone block, while
    released or prior models often remain stronger on the dominant-object
    controls. All entries
    are top-1 percentages. Bold and underline denote the best and second-best
    results, respectively, within each backbone block.}
    \label{tab:priorwork}
\end{table*}

\begin{table}[t]
    \centering
    \footnotesize
    \setlength{\tabcolsep}{6pt}
    \renewcommand{\arraystretch}{1.15}
    \begin{tabular}{@{}l cc@{}}
        \toprule
        & \multicolumn{2}{c}{COCO} \\
        \cmidrule(lr){2-3}
        Readout & box & mask \\
        \midrule
        \multicolumn{3}{@{}l}{\emph{EVA02-CLIP B/16, 224px}} \\
        SFF-CLIP-B             & \textbf{62.2} & 52.1 \\
        \searevaclip-B (Ours)  & 58.5 & \textbf{60.2} \\
        \midrule
        \multicolumn{3}{@{}l}{\emph{EVA02-CLIP L/14, 336px}} \\
        SFF-CLIP-L             & \textbf{75.2} & 67.3 \\
        \searevaclip-L (Ours)  & 74.2 & \textbf{77.7} \\
        \bottomrule
    \end{tabular}
    \caption{\textbf{Comparison with the concurrent SFF-CLIP~\citepsupp{sffclip} on
    region recognition.}
    We report micro top-1 accuracy of fine-tuned models on the COCO
    val2017 vocabulary using ground-truth boxes or instance masks as region
    geometry. SFF-CLIP fine-tunes on COCO
    train2017, making this benchmark in-distribution for it.  On masks, our model leads at both scales, by $8.1$ points (B/16)
    and $10.4$ points (L/14). On boxes, SFF-CLIP leads at both scales, by
    $3.7$ points (B/16) and $1.0$ point (L/14). Bold marks the better score
    per model size, box and mask scored separately. SFF-CLIP
    reports its base-size backbone as EVA-CLIP, but no public checkpoint of
    that name exists at base size. We use EVA02-CLIP-B/16, the closest
    published match.}
    \label{tab:app-sffclip}
\end{table}

\subsection{Qualitative Open-Vocabulary Segmentation}
\label{sec:supp-ovseg-qual}

\begin{figure*}[t]
    \centering
    \includegraphics[width=\textwidth]{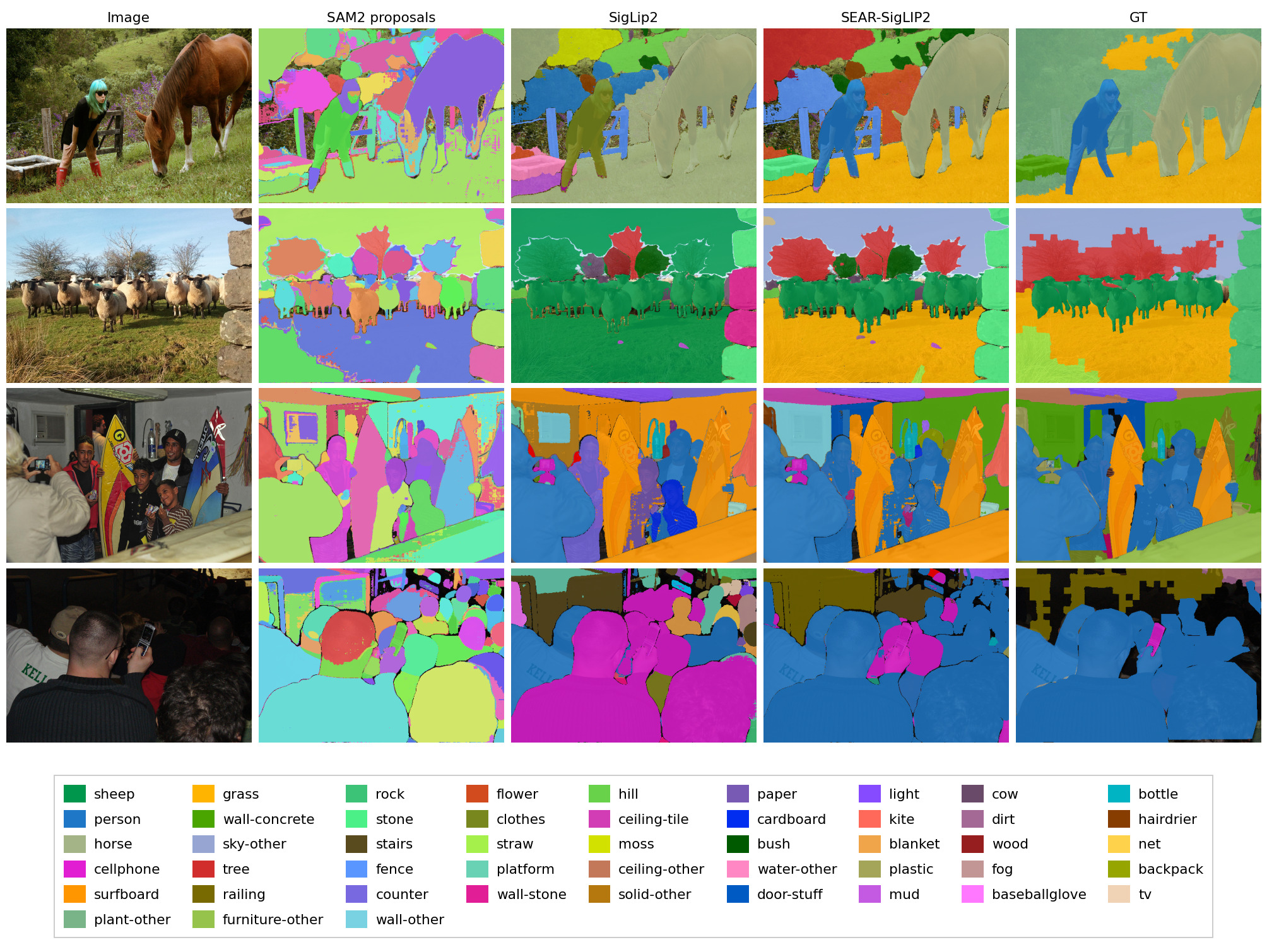}
    \caption{\textbf{Qualitative open-vocabulary segmentation on COCO-Stuff-171.}
    Each row shows, from left to right, the input image, class-agnostic
    SAM2~\citep{sam2} mask proposals, predictions from the frozen
    SigLIP2-L/16-384 baseline, predictions
    from \searsig, and ground truth. Colors in the proposal column distinguish
    individual masks and have no semantic meaning; colors in the three rightmost
    columns denote the classes listed in the legend. Both models classify the same
    SAM2 proposals, so differences between their outputs arise from the assigned
    class labels rather than the proposed regions. The baseline often extends a
    prominent object class into surrounding regions: for example, it labels much
    of the pasture as \emph{horse} in the first row and the ground around the flock
    as \emph{sheep} in the second. In these examples, \searsig better separates
    foreground objects from background classes and more closely follows the ground
    truth.}
    \label{fig:supp-ovseg-qual}
\end{figure*}

\Cref{fig:supp-ovseg-qual} shows qualitative results from the
SAM2-proposal segmentation of \Cref{sec:results-semseg} on
COCO-Stuff-171, comparing the SigLIP2-L baseline and \searsig on identical
proposals.

\subsection{SACo-Gold Per-Domain Breakdown}
\label{sec:supp-saco-per-domain}

The SACo column of \Cref{tab:recognition} is an unweighted mean over six
held-out domains that differ sharply in region density and concept type
(\Cref{tab:app-saco-domains}). \Cref{tab:app-saco-per-domain} breaks down
that mean for all three backbones of
\Cref{sec:supp-backbones} and for both training variants. Every cell uses
annotator~a, which keeps the cost of the $3\times3$ grid bounded.

Rows are labelled by training scope rather than by the model names of
\Cref{sec:benchmarks}. \emph{Pooling head} is the scope of \searsig and
\emph{${+}$ LoRA} that of \searsig-LoRA. Only SigLIP2 ships that head as a
\acs{MAP} head. On CLIP and DINOv3 it is the reinterpreted final block
(\Cref{sec:supp-backbones}). Every trained row is a \strap-only run,
the recipe of \Cref{tab:recognition,tab:priorwork}, so the three blocks differ
only in the frozen trunk.

\paragraph{Gains concentrate in the dense domains.}
For SigLIP2 and DINOv3, improvements (the best trained row over the baseline
row of the same backbone) concentrate on \texttt{sa1b} ($30.5$ regions/image)
and \texttt{crowded} ($61.9$ regions/image): $+14.2$ and $+10.3$~pp for
SigLIP2, $+20.3$ and $+17.2$~pp for DINOv3. These are the images where a
global pooling operator has many objects to average over and a
region-restricted readout has the most to recover. On \texttt{wiki\_common},
by contrast, their baselines already score $89.4$ and $89.6$, and the domain
is sparse at $3.1$ regions per image, so there is little clutter for region
conditioning to resolve. CLIP is different: its baseline is weak on every
domain, and training recovers large margins throughout, $+27.8$ on
\texttt{sa1b}, $+34.3$ on \texttt{crowded}, and over $33$~pp on
\texttt{wiki\_common}, where the baseline scores only $48.3$.

\paragraph{Fine-grained food is the only domain without a gain.}
\texttt{fg\_food} is the sole domain where a baseline is not beaten:
SigLIP2 drops from $60.0$ to $58.4$ and DINOv3 from $60.3$ to $59.0$.
Fine-grained food discrimination depends on the encyclopedic vocabulary acquired
during web pretraining rather than on localization, and region tuning erodes a
little of it, the same tension that motivates the WiSE-FT analysis of
\Cref{sec:supp-wiseft}. On \texttt{fg\_sports}, which
pairs fine-grained labels with cluttered scenes, region tuning still wins on
every backbone.

\paragraph{The readout narrows the gap between backbones.}
Frozen, the three backbones span $25.9$~pp of SACo mean ($30.0$--$55.9$).
After training each backbone's own readout, they span $5.0$~pp
($55.2$--$60.2$). Much of the difference between off-the-shelf backbones in
region recognition arises from how poorly their global pooling handles regions,
rather than from how much their trunks know, which is the claim
\Cref{sec:supp-backbones} makes architecturally. Encoder tuning
helps on top of the head in $13$ of the $18$ backbone--domain cells. Three of
the five exceptions are \texttt{fg\_food}, on every backbone ($58.4 \to 58.0$
for SigLIP2, $52.5 \to 51.4$ for CLIP, $59.0 \to 58.6$ for DINOv3). The other
two are CLIP's \texttt{fg\_sports} ($47.9 \to 47.4$) and DINOv3's
\texttt{wiki\_common} ($91.7 \to 91.4$).

\begin{table*}[t]
    \centering
    \small
    \setlength{\tabcolsep}{2pt}
    \renewcommand{\arraystretch}{1.15}
    \newcommand{\sacohd}[1]{\makebox[14pt][c]{#1}}
    \begin{tabular}{@{}l @{\hspace{16pt}} cc @{\hspace{28pt}} cc @{\hspace{28pt}} cc @{\hspace{28pt}} cc @{\hspace{28pt}} cc @{\hspace{28pt}} cc @{\hspace{32pt}} cc@{}}
        \toprule
        & \multicolumn{2}{c@{\hspace{28pt}}}{\texttt{wiki}} & \multicolumn{2}{c@{\hspace{28pt}}}{\texttt{sa1b}}
        & \multicolumn{2}{c@{\hspace{28pt}}}{\texttt{crowd}} & \multicolumn{2}{c@{\hspace{28pt}}}{\texttt{attr}}
        & \multicolumn{2}{c@{\hspace{28pt}}}{\texttt{food}} & \multicolumn{2}{c@{\hspace{32pt}}}{\texttt{sport}}
        & \multicolumn{2}{c}{Mean} \\
        \cmidrule(l{0.5em}r{\dimexpr0.5em+28pt}){2-3}%
        \cmidrule(l{0.5em}r{\dimexpr0.5em+28pt}){4-5}%
        \cmidrule(l{0.5em}r{\dimexpr0.5em+28pt}){6-7}%
        \cmidrule(l{0.5em}r{\dimexpr0.5em+28pt}){8-9}%
        \cmidrule(l{0.5em}r{\dimexpr0.5em+28pt}){10-11}%
        \cmidrule(l{0.5em}r{\dimexpr0.5em+32pt}){12-13}%
        \cmidrule(lr){14-15}
        Readout & \sacohd{t1$\uparrow$} & \sacohd{ng$\downarrow$}
        & \sacohd{t1$\uparrow$} & \sacohd{ng$\downarrow$}
        & \sacohd{t1$\uparrow$} & \sacohd{ng$\downarrow$}
        & \sacohd{t1$\uparrow$} & \sacohd{ng$\downarrow$}
        & \sacohd{t1$\uparrow$} & \sacohd{ng$\downarrow$}
        & \sacohd{t1$\uparrow$} & \sacohd{ng$\downarrow$}
        & \sacohd{t1$\uparrow$} & \sacohd{ng$\downarrow$} \\
        \midrule
        \multicolumn{15}{@{}l}{\emph{SigLIP2-L/16-384}} \\
        \quad baseline       & 89.4 & 8.7 & 32.9 & 30.3 & 37.9 & 35.4 & 64.7 & \textbf{14.0} & \textbf{60.0} & \textbf{14.3} & 50.4 & 23.4 & 55.9 & 21.0 \\
        \quad Pooling head   & 86.9 & 11.7 & 46.5 & 23.7 & 48.1 & 27.1 & 66.2 & 15.0 & 58.4 & 21.0 & 50.4 & 23.0 & 59.4 & 20.2 \\
        \quad ${+}$ LoRA     & \textbf{90.6} & \textbf{8.5} & \textbf{47.1} & \textbf{22.7} & \textbf{48.2} & \textbf{26.2} & \textbf{66.6} & \textbf{14.0} & 58.0 & 21.0 & \textbf{51.1} & \textbf{21.7} & \textbf{60.2} & \textbf{19.0} \\
        \midrule
        \multicolumn{15}{@{}l}{\emph{CLIP-L/14-336}} \\
        \quad baseline       & 48.3 & 49.6 & 17.3 & 58.2 & 10.1 & 82.0 & 47.4 & 39.3 & 21.9 & 72.7 & 35.3 & 47.8 & 30.0 & 58.3 \\
        \quad Pooling head   & 80.5 & 16.2 & 42.5 & 27.2 & 43.3 & 33.2 & 64.8 & 17.2 & \textbf{52.5} & \textbf{32.5} & \textbf{47.9} & \textbf{27.4} & 55.2 & 25.6 \\
        \quad ${+}$ LoRA     & \textbf{81.9} & \textbf{14.7} & \textbf{45.1} & \textbf{24.8} & \textbf{44.4} & \textbf{32.1} & \textbf{66.1} & \textbf{16.7} & 51.4 & 33.4 & 47.4 & 29.1 & \textbf{56.0} & \textbf{25.1} \\
        \midrule
        \multicolumn{15}{@{}l}{\emph{DINOv3.txt-L/16}} \\
        \quad baseline       & 89.6 & \textbf{6.9} & 16.8 & 46.9 & 22.2 & 50.0 & 64.9 & 15.5 & \textbf{60.3} & \textbf{14.5} & 44.9 & 25.9 & 49.8 & 26.6 \\
        \quad Pooling head   & \textbf{91.7} & 8.2 & 35.3 & 32.3 & 37.9 & 34.5 & 67.5 & 15.2 & 59.0 & 19.5 & 48.2 & \textbf{24.8} & 56.6 & 22.4 \\
        \quad ${+}$ LoRA     & 91.4 & 8.2 & \textbf{37.1} & \textbf{29.8} & \textbf{39.4} & \textbf{33.1} & \textbf{68.4} & \textbf{14.3} & 58.6 & 20.7 & \textbf{48.7} & \textbf{24.8} & \textbf{57.3} & \textbf{21.8} \\
        \bottomrule
    \end{tabular}
    \caption{\textbf{SACo-Gold performance by domain and backbone.}
    The baseline rows evaluate each released frozen backbone with the corresponding
    \sear readout. All trained rows use the same single-stage \strap recipe. Each
    domain reports top-1 accuracy (\emph{t1}) and negative-outrank rate
    (\emph{ng}). \emph{Mean} is the average over the six held-out domains:
    \texttt{wiki\_common}, \texttt{sa1b}, \texttt{crowded},
    \texttt{attributes}, \texttt{fg\_food}, and
    \texttt{fg\_sports\_equipment}. Training provides the largest top-1 gains on
    \texttt{sa1b} and \texttt{crowded}, the two densest domains, and substantially
    narrows the average performance gap between backbones. On
    \texttt{fg\_food}, however, the frozen SigLIP2 and DINOv3 references remain
    strongest. All values are percentages and use annotator~a; bold denotes the
    best result within each backbone block.}
    \label{tab:app-saco-per-domain}
\end{table*}

\subsection{FG-OVD Per-Track Breakdown}
\label{sec:supp-fgovd-tracks}

\Cref{tab:app-fgovd-tracks} does for the FG-OVD column of
\Cref{tab:finegrained} what \Cref{sec:supp-saco-per-domain} does
for SACo: it opens the macro average into its eight tracks, over the same three
backbones and two training variants, and reports the official box conditioning
and PACO instance-mask conditioning side by side for each track. Every trained
row uses the single-stage \strap recipe. Where SACo
varies the \emph{scene} (region density, concept type), FG-OVD holds the object
fixed and varies the \emph{distractor}: how many attributes of the positive
caption a negative replaces, and which attribute type.

\paragraph{The difficulty axis is ordered end to end.}
\emph{Trivial} is the highest and \emph{hard} the lowest of the four difficulty
tracks in every row under both geometries, so no readout collapses the axis.
\emph{Easy} also exceeds \emph{medium} in all but two of the eighteen
row--geometry combinations: frozen CLIP ($22.4$ vs.\ $21.6$) and frozen
DINOv3 ($39.6$ vs.\ $38.4$) both invert them under masks. Both exceptions are
frozen backbones under masks. Every trained row respects the ordering, so
replacing three attributes of the positive caption rather than two reliably
makes a negative easier to reject once a readout is trained.

Where training moves the model is the \emph{hard} end. Frozen SigLIP2 scores
$85.1$ on \emph{trivial} but $19.5$ on \emph{hard}, barely twice the
$1/11 \approx 9.1$ chance rate against ten one-attribute negatives.
\searsig with LoRA lifts \emph{hard} by $+23.1$ against $+9.7$ on \emph{trivial}.
The gain is largest where the negatives sit closest to the positive,
which is what the training-time hard negatives of
\Cref{sec:supp-hardneg} are for. On CLIP the effect is larger still
because its frozen readout fails even on \emph{trivial} ($53.4$, against
$85.1$ for SigLIP2): \searclip recovers that track to $93.3$ with the head alone.

\paragraph{Masks help most where the readout is weakest.}
Mask conditioning specifies the region more precisely than box conditioning
and outperforms it in $63$ of the $72$
track cells (nine reversals: seven of them on DINOv3's two
trained rows, four of the nine on \emph{transparency} or \emph{material}).
One of the $63$ prints as a tie and resolves to mask at full precision.
The size of the advantage shrinks as the readout improves: the macro gap goes
$+7.5$ (frozen) $\to +2.3$ (head) $\to +1.8$ (head ${+}$ LoRA) on SigLIP2, and
$+4.4 \to +0.4 \to -0.2$ on DINOv3, which flips sign at LoRA. A trained region
readout recovers most of what the extra geometric precision provides, so box
versus mask matters less after tuning than before.
Frozen CLIP is the degenerate case: its macro is $27.3$ under both geometries,
because a readout that cannot use the region at all is indifferent to how
precisely that region is specified. Its gap opens only once the readout can use
the region, and then shrinks the same way, $+4.2$ (head) $\to +1.3$ (LoRA).
Frozen DINOv3 is not degenerate this way:
its macro still moves with geometry ($33.8$ box, $38.2$ mask), the same
direction as its head-tuned row.

\paragraph{Transparency can degrade under tuning.}
Encoder tuning wins $40$ of the $48$ track-by-geometry comparisons against
head-only tuning. Four of the eight exceptions are on SigLIP2, split between
\emph{pattern} ($32.8 \to 30.2$ box, $34.3 \to 30.4$ mask) and
\emph{transparency} ($45.5 \to 43.8$, $47.2 \to 46.9$). The other four are on
CLIP, two of them \emph{transparency} again, the rest \emph{easy} and
\emph{color} under masks. DINOv3 has none: its transparency track improves
under LoRA instead, $59.2 \to 61.9$ (box) and $57.9 \to 58.2$ (mask).
On CLIP the loss starts one step earlier. Transparency is the one
track where frozen CLIP is strong in absolute terms ($63.1$ box, $63.8$ mask),
far above its own score on every other track and above every other model's
frozen transparency number. It is also the one track where training costs CLIP accuracy at
all, at the head ($63.1 \to 33.5$ box, $63.8 \to 34.5$ mask) and further under
LoRA ($30.6$, $31.8$), while the other seven gain under both scopes.
The track therefore rewards a prior the pretrained text tower already carries
and region tuning erodes. It is the smallest of the eight and its label set the
most closed, so we read it as a caution about tuning away pretrained attribute
priors rather than as a localization result. WiSE-FT interpolation
(\Cref{sec:supp-wiseft}) can retain that prior if it is worth keeping.

\begin{table*}[t]
    \centering
    \footnotesize
    \setlength{\tabcolsep}{1.5pt}
    \renewcommand{\arraystretch}{1.15}
    \begin{tabular}{@{}l @{\hspace{7.5pt}} cc @{\hspace{7.5pt}} cc @{\hspace{6.5pt}} cc @{\hspace{6.5pt}} cc @{\hspace{6.5pt}} cc @{\hspace{7.5pt}} cc @{\hspace{6.5pt}} cc @{\hspace{6.5pt}} cc @{\hspace{6.5pt}} cc@{}}
        \toprule
        & \multicolumn{2}{c}{} & \multicolumn{8}{c}{\emph{Difficulty}} & \multicolumn{8}{c}{\emph{Substituted attribute}} \\
        \cmidrule(lr){4-11}\cmidrule(lr){12-19}
        Readout & \multicolumn{2}{c}{Macro} & \multicolumn{2}{c}{Hard} & \multicolumn{2}{c}{Medium} & \multicolumn{2}{c}{Easy} & \multicolumn{2}{c}{Trivial} & \multicolumn{2}{c}{Color} & \multicolumn{2}{c}{Material} & \multicolumn{2}{c}{Pattern} & \multicolumn{2}{c}{Transp.} \\
        \cmidrule(lr){2-3}\cmidrule(lr){4-5}\cmidrule(lr){6-7}\cmidrule(lr){8-9}\cmidrule(lr){10-11}\cmidrule(lr){12-13}\cmidrule(lr){14-15}\cmidrule(lr){16-17}\cmidrule(lr){18-19}
        & box & mask & box & mask & box & mask & box & mask & box & mask & box & mask & box & mask & box & mask & box & mask \\
        \midrule
        SigLIP2-L/16-384 - baseline & 35.6 & 43.1 & 19.5 & 25.6 & 35.7 & 46.0 & 37.9 & 47.9 & 85.1 & 90.5 & 37.3 & 44.7 & 19.5 & 25.7 & 18.8 & 25.7 & 31.1 & 38.9 \\
        \quad Pooling head        & 55.4 & 57.7 & 39.5 & 43.3 & 64.5 & 67.0 & 66.9 & 68.5 & 94.6 & 95.3 & 54.0 & 57.5 & 45.1 & 48.4 & \textbf{32.8} & \textbf{34.3} & \textbf{45.5} & \textbf{47.2} \\
        \quad ${+}$ LoRA          & \textbf{56.9} & \textbf{58.7} & \textbf{42.6} & \textbf{44.1} & \textbf{66.7} & \textbf{69.0} & \textbf{70.5} & \textbf{72.7} & \textbf{94.8} & \textbf{95.4} & \textbf{58.4} & \textbf{61.1} & \textbf{48.5} & \textbf{49.5} & 30.2 & 30.4 & 43.8 & 46.9 \\
        \midrule
        CLIP-L/14-336 - baseline  & 27.3 & 27.3 & 12.0 & 12.6 & 21.0 & 22.4 & 21.5 & 21.6 & 53.4 & 48.9 & 19.5 & 20.3 & 15.6 & 16.7 & 12.6 & 12.2 & \textbf{63.1} & \textbf{63.8} \\
        \quad Pooling head        & 45.5 & 49.7 & 26.8 & 30.8 & 53.6 & 59.5 & 57.3 & \textbf{64.3} & 93.3 & 93.6 & 47.4 & \textbf{54.9} & 30.2 & 33.4 & 22.3 & 26.6 & 33.5 & 34.5 \\
        \quad ${+}$ LoRA          & \textbf{48.6} & \textbf{49.9} & \textbf{30.0} & \textbf{31.9} & \textbf{58.4} & \textbf{61.1} & \textbf{63.0} & 63.0 & \textbf{93.5} & \textbf{94.0} & \textbf{52.6} & 54.6 & \textbf{34.4} & \textbf{35.4} & \textbf{26.8} & \textbf{27.0} & 30.6 & 31.8 \\
        \midrule
        DINOv3.txt-L/16 - baseline & 33.8 & 38.2 & 15.2 & 19.3 & 33.4 & 39.6 & 34.6 & 38.4 & 75.6 & 82.4 & 31.2 & 37.3 & 20.3 & 23.0 & 20.8 & 22.5 & 39.6 & 43.3 \\
        \quad Pooling head        & 51.3 & 51.7 & 34.0 & 33.9 & 56.4 & 57.2 & 58.1 & 59.2 & 92.2 & 92.5 & 50.0 & 51.7 & 37.0 & 36.2 & 23.8 & 24.6 & 59.2 & 57.9 \\
        \quad ${+}$ LoRA          & \textbf{54.8} & \textbf{54.6} & \textbf{36.6} & \textbf{36.3} & \textbf{61.2} & \textbf{60.8} & \textbf{61.4} & \textbf{63.0} & \textbf{93.5} & \textbf{93.6} & \textbf{55.0} & \textbf{57.8} & \textbf{40.6} & \textbf{38.4} & \textbf{28.3} & \textbf{28.9} & \textbf{61.9} & \textbf{58.2} \\
        \bottomrule
    \end{tabular}
    \caption{\textbf{FG-OVD performance by track, backbone, and region geometry.}
    The baseline rows evaluate each released frozen backbone with the corresponding
    \sear readout. Each track reports top-1 caption-ranking accuracy using either
    ground-truth boxes or PACO instance masks to specify the region. In the
    difficulty tracks, negative captions replace one (\emph{hard}), two
    (\emph{medium}), or three (\emph{easy}) attributes of the positive caption;
    the \emph{trivial} track instead uses captions sampled from other objects. Each
    attribute-specific track replaces exactly one attribute of the indicated type.
    \emph{Macro} is the average over all eight tracks for the same region geometry.
    Training substantially improves most tracks, especially the difficult
    fine-grained comparisons. Mask conditioning generally outperforms box
    conditioning, although the difference becomes smaller after training.
    Transparency is an exception, particularly for CLIP, where the frozen
    reference remains strongest. All values are percentages; bold denotes the best
    result within each backbone block and geometry.}
    \label{tab:app-fgovd-tracks}
\end{table*}

\subsection{Accuracy by Region Size}
\label{sec:supp-objectsize}

\Cref{sec:supp-saco-per-domain,sec:supp-fgovd-tracks} open the reported means by
domain and by track. \Cref{tab:object-size-ablation} opens them by the third
axis, the area the region covers, in log-spaced bands from $0.5\%$ of the image
to the whole frame.

\paragraph{Small regions are hardest for every readout.}
The narrowest band is the weakest in $19$ of the $24$ rows, before and after
training. The exceptions are the frozen \texttt{sa1b} and COCO rows, weakest at
the widest band, and the \texttt{crowded} block, whose minima sit in the middle
bands. Region conditioning does not remove the small-region penalty. A region
under $1\%$ of the image covers one or two patches at $576$ tokens, so there is
little signal to pool no matter what pools it.

\paragraph{The frozen baseline barely responds to region size.}
On the two dense SACo domains the released backbone scores about the same at
every size: \texttt{sa1b} moves from $32.6$ at the narrowest band to $26.6$ at
the widest, and \texttt{crowded} from $38.5$ to $39.8$. A readout that used the
region would do better as the region grows. The trained readout restores that
trend, to $41.9 \to 52.2$ and $48.3 \to 56.7$. This is the size-resolved form of
the claim \Cref{sec:supp-saco-per-domain} makes per domain: global pooling
ignores the region, and the gain is largest where ignoring it costs most.

\paragraph{The regressions are not size-specific.}
\texttt{fg\_food}, the domain where training does not pay, and
\texttt{wiki\_common}, where the head-only scope loses
(\Cref{sec:supp-saco-per-domain}), spread their losses across the bands rather
than concentrating them in one. No size band explains either regression.

\begin{table*}[t]
    \centering
    \setlength{\tabcolsep}{4pt}
    \begin{tabular*}{\textwidth}{@{\extracolsep{\fill}}lrrrrrrr r@{}}
    \toprule
    & \multicolumn{7}{c}{GT region area (\% of image)} & \\
    \cmidrule(lr){2-8}
    Model & 0.5--1 & 1--2 & 2--5 & 5--10 & 10--25 & 25--50 & 50--100 & all \\
    \midrule
    \multicolumn{9}{l}{\textbf{SACo-Gold} (\texttt{wiki\_common})} \\
    SigLIP2 - baseline & 80.8 & 87.3 & \textbf{92.8} & 93.7 & \textbf{95.5} & \textbf{97.0} & \textbf{94.7} & 89.3 \\
    \searsig & 76.9 & 86.8 & 90.1 & 93.2 & 93.3 & 95.7 & 93.8 & 87.0 \\
    \searsig-LoRA & \textbf{85.6} & \textbf{89.6} & 90.3 & \textbf{95.5} & 93.8 & 95.2 & 93.5 & \textbf{90.5} \\
    \midrule
    \multicolumn{9}{l}{\textbf{SACo-Gold} (\texttt{sa1b})} \\
    SigLIP2 - baseline & 32.6 & 35.4 & 35.1 & 33.2 & 33.4 & 33.6 & 26.6 & 33.0 \\
    \searsig & 41.9 & 50.9 & 50.8 & 52.2 & 56.4 & 57.1 & 52.2 & 46.5 \\
    \searsig-LoRA & \textbf{42.0} & \textbf{52.0} & \textbf{51.8} & \textbf{54.6} & \textbf{57.4} & \textbf{57.8} & \textbf{53.1} & \textbf{47.1} \\
    \midrule
    \multicolumn{9}{l}{\textbf{SACo-Gold} (\texttt{crowded})} \\
    SigLIP2 - baseline & 38.5 & 38.5 & 36.3 & 35.8 & 33.9 & 36.8 & 39.8 & 38.0 \\
    \searsig & \textbf{48.3} & 47.6 & 45.3 & 49.1 & 50.4 & 53.5 & \textbf{56.7} & 48.1 \\
    \searsig-LoRA & 48.0 & \textbf{48.5} & \textbf{45.5} & \textbf{50.6} & \textbf{51.3} & \textbf{55.9} & 56.5 & \textbf{48.2} \\
    \midrule
    \multicolumn{9}{l}{\textbf{SACo-Gold} (\texttt{attributes})} \\
    SigLIP2 - baseline & 61.5 & 66.5 & 68.1 & 64.0 & 68.2 & 62.3 & 64.5 & 64.6 \\
    \searsig & 62.3 & 67.7 & \textbf{70.1} & 69.4 & \textbf{69.7} & 62.9 & \textbf{66.7} & 66.4 \\
    \searsig-LoRA & \textbf{62.8} & \textbf{68.9} & 68.8 & \textbf{69.9} & \textbf{69.7} & \textbf{63.7} & 66.4 & \textbf{66.6} \\
    \midrule
    \multicolumn{9}{l}{\textbf{SACo-Gold} (\texttt{fg\_food})} \\
    SigLIP2 - baseline & \textbf{56.7} & \textbf{61.7} & 62.1 & \textbf{67.2} & \textbf{62.9} & 64.1 & 60.9 & \textbf{60.2} \\
    \searsig & 54.1 & 60.2 & 60.7 & 65.8 & 61.1 & 65.8 & \textbf{62.5} & 58.4 \\
    \searsig-LoRA & 52.3 & 60.7 & \textbf{62.8} & 65.1 & 61.1 & \textbf{66.5} & 61.6 & 58.0 \\
    \midrule
    \multicolumn{9}{l}{\textbf{SACo-Gold} (\texttt{fg\_sports})} \\
    SigLIP2 - baseline & 45.5 & 49.2 & 53.9 & 53.5 & \textbf{54.6} & 50.0 & \textbf{53.0} & 50.4 \\
    \searsig & 46.0 & 49.2 & 54.1 & 53.9 & 54.3 & \textbf{50.5} & 52.1 & 50.5 \\
    \searsig-LoRA & \textbf{47.0} & \textbf{50.2} & \textbf{55.8} & \textbf{54.3} & 54.3 & 49.7 & 51.5 & \textbf{51.1} \\
    \midrule
    \multicolumn{9}{l}{\textbf{COCO} (val2017)} \\
    SigLIP2 - baseline & 63.9 & 70.2 & 71.5 & 70.4 & 71.1 & 70.2 & 59.7 & 67.1 \\
    \searsig & 72.0 & 82.2 & \textbf{84.0} & 82.6 & 80.8 & 78.8 & 78.1 & 77.2 \\
    \searsig-LoRA & \textbf{73.4} & \textbf{84.0} & 83.9 & \textbf{83.6} & \textbf{81.5} & \textbf{80.8} & \textbf{80.6} & \textbf{78.5} \\
    \midrule
    \multicolumn{9}{l}{\textbf{ReImageNet}} \\
    SigLIP2 - baseline & 41.8 & 54.4 & 58.8 & 63.3 & 67.3 & 68.6 & 56.9 & 57.7 \\
    \searsig & \textbf{49.3} & \textbf{65.1} & \textbf{71.9} & \textbf{75.1} & \textbf{75.7} & \textbf{76.7} & \textbf{69.1} & \textbf{67.7} \\
    \searsig-LoRA & 46.4 & 64.5 & 70.5 & 73.7 & 74.3 & 75.1 & 68.8 & 66.3 \\
    \bottomrule
    \end{tabular*}
    \caption{\textbf{Region-recognition accuracy by ground-truth region size.}
    Top-1 accuracy of SigLIP2-L/16-384 is reported by ground-truth region area,
    expressed as a percentage of the image area. The baseline rows evaluate the
    released frozen backbone with the \sear readout. Regions are divided into
    approximately log-spaced area intervals, and \emph{all} reports the aggregate
    accuracy for each dataset. Smaller regions are generally more difficult, while
    training improves performance across most sizes, particularly on the dense
    \texttt{sa1b} and \texttt{crowded} domains. Improvements remain limited on
    \texttt{wiki\_common} and \texttt{fg\_food}. Bold denotes the best result in
    each column within a dataset block.}
\label{tab:object-size-ablation}
\end{table*}

\begin{figure}[t]
    \centering
    \includegraphics[width=\columnwidth]{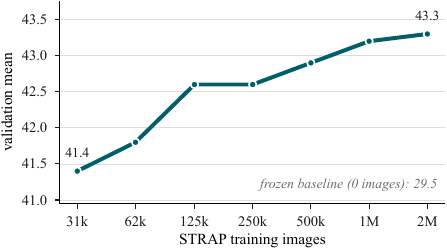}
    \caption{\textbf{Training-data scaling.} Validation-suite mean of
    head-only \sear on SigLIP2-B/16-384 against the number of \strap images,
    on a logarithmic axis.}
    \label{fig:datascale}
\end{figure}

\begin{figure*}[!t]
    \centering
    \includegraphics[width=\textwidth]{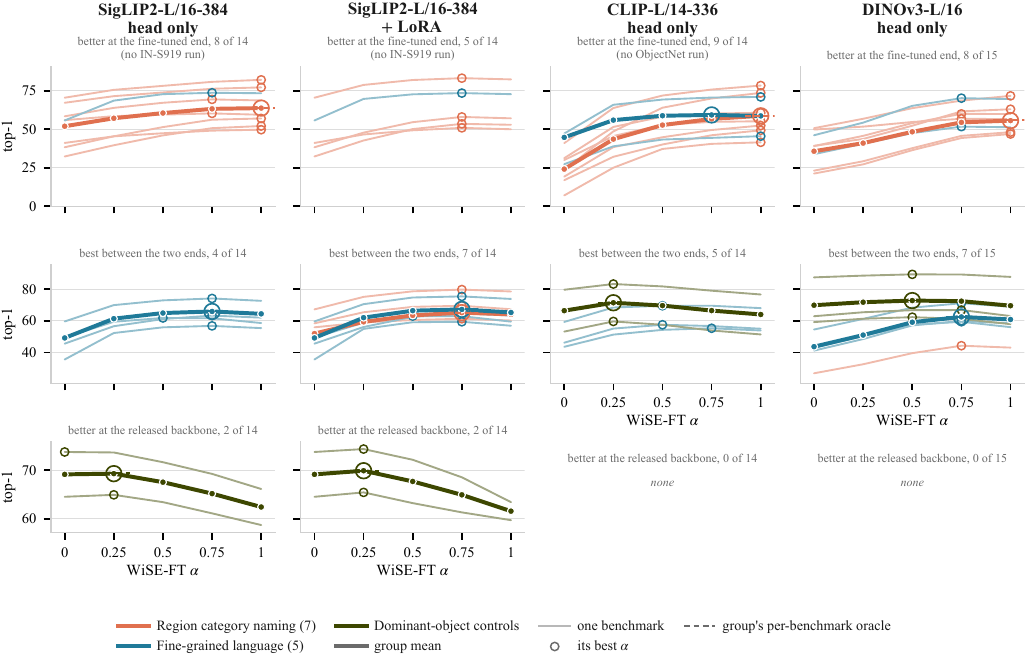}
    \caption{\textbf{Top-1 accuracy across WiSE-FT coefficients, backbones, and
    benchmark groups. WiSE-FT~\citep{wiseft} interpolates released and fine-tuned
    weights to balance region accuracy and zero-shot robustness.}
    Here, $\alpha{=}0$ is the released backbone, $\alpha{=}1$ is the fine-tuned
    model, and intermediate values mix their weights. Region category naming
    comprises COCO, LVIS, SACo, ReIN-hard, VG-5k, Stuff-171, and Object-81;
    fine-grained language comprises PhraseCut, RefCOCO, RefCOCO+, RefCOCOg, and
    FG-OVD; and dominant-object controls comprise ImageNet-S$_{919}$, ImageNet-A,
    and ObjectNet, following \Cref{tab:recognition,tab:finegrained}. Only
    benchmarks evaluated at every $\alpha$ in a column are included. Rows separate
    benchmarks that prefer the fine-tuned endpoint, an intermediate coefficient,
    or the released endpoint;
    a benchmark enters the middle row only when an intermediate $\alpha$ exceeds
    both endpoints by more than one percentage point. Empty panels are retained to
    keep the rows aligned across columns. Thin curves show individual benchmarks,
    and their rings mark the best $\alpha$. Each bold curve averages all retained
    benchmarks in one task group and is drawn once, in the row matching the shape
    of that group mean; its ring marks the best single $\alpha$ for the group. The
    short oracle tick shows the average obtained when $\alpha$ is selected
    separately for each benchmark. The vertical gap from the ring to this tick is
    therefore the top-1 accuracy lost by using one coefficient for the whole group.}
    \label{fig:alpha-wiseft}
\end{figure*}

\begin{figure}[t]
    \centering
    \includegraphics[width=\columnwidth]{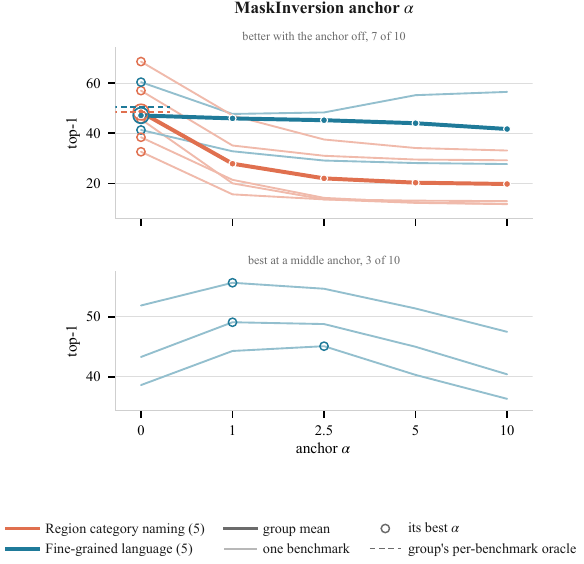}
    \caption{\textbf{Top-1 accuracy across MaskInversion~\citep{maskinversion}
    anchor weights and
    benchmark groups. The anchor weight $\alpha$ controls how strongly the region
    embedding is pulled toward the full-image embedding.}
    At $\alpha{=}0$, the anchor is disabled and only the region objective is
    optimized. Region category naming comprises COCO, LVIS, VG-5k, Stuff-171, and
    Object-81. Fine-grained language comprises RefCOCO, RefCOCO+, RefCOCOg,
    PhraseCut, and FG-OVD. Rows separate benchmarks that perform best with the
    anchor disabled or at an intermediate $\alpha$. No benchmark is best at the
    strongest anchor, so that row has no members and is not drawn. Curves, rings,
    and oracle ticks read as in \Cref{fig:alpha-wiseft}. The three
    referring-expression benchmarks peak between $\alpha{=}1$ and $2.5$ and fall
    beyond it. Every other benchmark is best with the anchor disabled. The
    fine-grained group therefore has members in both rows, and the two that want
    the anchor off lose more than the three that peak gain, so no single anchor
    weight serves the full suite.}
    \label{fig:alpha-mi}
\end{figure}

\begin{figure}[t]
    \centering
    \includegraphics[width=\columnwidth]{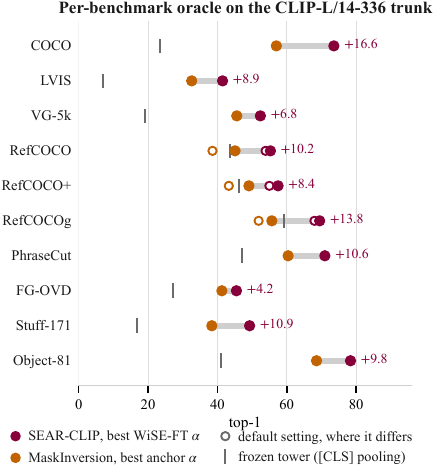}
    \caption{\textbf{Per-benchmark best-coefficient (oracle) comparison of
    MaskInversion~\citep{maskinversion} and \searclip.}
    MaskInversion anchors region embeddings to the full-image embedding, whereas
    \searclip uses WiSE-FT~\citep{wiseft} to interpolate the released and
    fine-tuned checkpoints.
    Each filled dot shows the best top-1 accuracy obtained for that benchmark over
    the method's coefficient sweep: anchor
    $\alpha\in\{0,1,2.5\}$ for MaskInversion and WiSE-FT
    $\alpha\in\{0,0.25,0.5,0.75,1\}$ for \searclip. A hollow dot marks the fixed
    setting used elsewhere in the paper when it differs from the oracle:
    $\alpha{=}0$ for MaskInversion and $\alpha{=}1$ for \searclip. This occurs only
    on the three referring-expression benchmarks. The vertical tick marks the
    released frozen tower with \texttt{[CLS]} pooling. Values beside the
    \searclip dots give its improvement over the corresponding MaskInversion
    oracle. Even when both coefficients are selected separately for every
    benchmark, \searclip leads on all ten benchmarks by 4.2--16.6 top-1 points.}
    \label{fig:oracle-mi-sear}
\end{figure}

\subsection{Training-Data Scaling}
\label{sec:supp-datascale}

We train the head on uniform random subsets of \strap, from 31k images to the
full 2M, at a 1:1 CC3M/DataComp ratio. Every run gets the same optimization
budget, about 11.7k steps at batch size 512, so only the number of unique
images varies. The backbone is SigLIP2-B/16-384. \Cref{fig:datascale}
reports the validation-suite mean at the best checkpoint of each run.

The first 31k images give most of the full-data gain. Beyond 125k images, each
doubling adds about $0.2$ points. The two smallest subsets overfit under the
fixed budget. They peak after about 500 steps and then decline. Larger
backbones may saturate later.

\subsection{Baseline Reproducibility (MaskInversion's Learning Rate)}
\label{sec:supp-repro}

Running prior region methods under a shared protocol required resolving
configuration choices that the original sources do not fully determine. We
document them here, because in at least one case the ambiguity is larger than the
effect being measured.

\paragraph{Scope.}
We evaluate MaskInversion~\citep{maskinversion} as one readout among several under
a single shared region-recognition protocol, on a frozen CLIP-L/14@336 backbone
(\texttt{openai/clip-vit-large-patch14-336}). This is \emph{not} a reproduction of
that paper's Table~2, which uses CLIP-L/14@224 on a different task suite. Our
numbers are internally comparable to the other readouts in
\Cref{tab:priorwork} and should not be read against the published
MaskInversion figures. The method specification itself is unambiguous and we
follow it: the localized embedding is initialized from the global embedding and
optimized with a soft Dice loss between the bilinearly-upsampled LeGrad
explainability map and the target mask, plus an anchor regularizer
$\alpha\,(1-\cos(\mathrm{LET},\text{global}))$.

\paragraph{What the paper specifies.}
\Cref{tab:app-maskinv-hparams}(a) summarizes the optimization setup. Section~4.2
(``Implementation Details'') describes it in one sentence:

\begin{quote}\small
``For the MaskInversion optimization, we use the AdamW optimizer (Kingma, 2014)
with 10 gradient descent iterations. We set the regularization parameter $\alpha$
to 5 for RefCOCO and RefCOCO+, and to 0 for all other datasets.''
\end{quote}

The inference resolution is stated separately in Appendix~L (``Limitations''):

\begin{quote}\small
``\dots in this work, we used bicubic interpolation on the pretrained positional
embedding of the ViT to increase the resolution at inference from 224x224 to
448x448.''
\end{quote}

\paragraph{The unstated hyperparameter.}
Neither arXiv version specifies a learning rate, schedule, Adam beta parameters,
or weight decay anywhere in the main text or appendices A--N. The
released implementation does not resolve this, because it disagrees with itself by
$5\times$: the \texttt{MaskInversion} class default is \texttt{lr}${=}0.1$, while
both author-written example scripts and the README's customization snippet set
\texttt{lr}${=}0.5$ (the README's \emph{quickstart} blocks construct
\texttt{MaskInversion(model)} with no arguments, so they silently run at $0.1$).
Neither value can be attributed to the paper, so we selected the learning rate by
measurement and report it as a hyperparameter \emph{we} chose.

\paragraph{Sensitivity.}
\Cref{tab:app-maskinv-hparams}(b) quantifies both settings. Two points matter for
anyone reproducing this method. First, \textbf{the learning rate is the single
most consequential unstated choice}: running at $0.5$ instead of $0.1$ costs
roughly $22$ points of region top-1, far larger than any other configuration
effect we measured. We use $0.1$, which is also the value at which we verified our
implementation against the official one for numerical parity. Second,
\textbf{resolution should not be lowered to the backbone's native size}: our
initial configuration used $336$ on the reasoning that it is the CLIP-L/14@336
checkpoint's native resolution and avoids resampling the positional embeddings.
Measurement contradicted this: $448$ gains ${+}3.25$ top-1 on full COCO
val2017, and $448$ is also the paper's stated protocol, so $336$ is
off-protocol as well as worse. We keep $K{=}10$ as specified.

\paragraph{Anchor regularizer.}
$\alpha$ is the one hyperparameter the source makes dataset-dependent: $5$ on
RefCOCO and RefCOCO+, $0$ everywhere else. We run $\alpha{=}0$ on every
benchmark, so one configuration serves the whole suite.
\Cref{fig:alpha-mi} measures what that costs. The anchor helps the three
referring columns and costs the other seven, by up to $34$ points on \ac{VG}, so
no positive $\alpha$ is defensible across the suite.
Its best setting for referring expressions lies between $1$ and $2.5$, where
MaskInversion does overtake \texttt{[CLS]} pooling on RefCOCO and RefCOCO+. At
the source's own $\alpha{=}5$ it does not, so \Cref{sec:results-priorwork} reads
the same sign under either published setting. Past its peak the anchor's own
gain decays: at $\alpha{=}10$ all three referring columns are below
$\alpha{=}0$.

\paragraph{The anchor divides the fine-grained group.}
\Cref{fig:alpha-mi} splits the benchmarks by where along the sweep each is
best, as \Cref{fig:alpha-wiseft} does for WiSE-FT. Every category-naming
benchmark is best with the anchor off, so that group behaves like a WiSE-FT
group. Fine-grained language does not. Its three referring columns peak at a
middle anchor and PhraseCut and FG-OVD are best with it off, which puts one
group in both rows of the figure. Its members disagree about whether to use the
anchor at all rather than about where to stop along the sweep, and one setting
for all five of them gives up $3.2$ points against tuning per benchmark. No
WiSE-FT group gives up more than half a point (\Cref{sec:supp-wiseft}). This is
the difference between a coefficient that trades one thing for another and one
that splits a task family down the middle.

\paragraph{The lead persists under per-benchmark tuning.}
\Cref{tab:priorwork} compares MaskInversion and \searclip at their fixed
settings. \Cref{fig:oracle-mi-sear} instead gives each one its best coefficient
on every benchmark separately, the most generous reading MaskInversion's own
sweep supports. \searclip still leads on all ten columns, by $4.2$ to $16.6$
points of top-1. The anchor moves MaskInversion on three of them and closes none.

\paragraph{Our configuration.}
AdamW, $K{=}10$, \texttt{lr}${=}0.1$, \texttt{weight\_decay}${=}0$,
$\alpha{=}0$, last-layer explainability (\texttt{layer\_index}${=}{-}1$), official
min--max map normalization, images and masks both at $448{\times}448$.
\Cref{sec:supp-mi-siglip2} carries the same configuration over to
SigLIP2 (at that backbone's native $384$px) and asks what the method is worth
on a backbone whose region pooling works.

\paragraph{Reporting recommendation.}
Any evaluation of MaskInversion should state its learning rate explicitly and
describe it as a chosen value, not a published one. Comparisons against
MaskInversion are otherwise not interpretable: the difference between the two
learning rates present in the authors' own repository is larger than the
difference between MaskInversion and the baselines it is being compared to.

\paragraph{Other baselines.}
Alpha-CLIP~\citep{alphaclip} and TextRegion are run at their
published settings. TextRegion keeps its native 80-template ensemble
(\Cref{sec:supp-benchmarks}). Alpha-CLIP needed two further adjudications, the
reference resolution and the class-name vocabulary. \Cref{sec:supp-vocab}
treats both, since neither ambiguity is specific to that method.

\begin{table}[t]
    \centering
    \footnotesize
    \setlength{\tabcolsep}{4pt}
    \renewcommand{\arraystretch}{1.15}
    \begin{tabular}{@{}l l c c@{}}
        \toprule
        \multicolumn{4}{@{}l}{\emph{(a) Optimization setup as published}} \\
        \midrule
        Hyperparameter  & Paper             & \multicolumn{2}{l}{Source / note} \\
        \midrule
        Optimizer       & AdamW             & \multicolumn{2}{l}{cited as ``Kingma 2014'' (Adam)} \\
        Iterations $K$  & 10                & \multicolumn{2}{l}{Sec.\ 4.2; plateau shown in App.\ D} \\
        $\alpha$        & 5 / 0             & \multicolumn{2}{l}{5 for RefCOCO(+), 0 otherwise} \\
        Resolution      & $448^2$           & \multicolumn{2}{l}{App.\ L, bicubic pos.-emb.\ interp.} \\
        \addlinespace[1pt]
        Learning rate   & \emph{not stated} & \multicolumn{2}{l}{code: $0.1$ class default, $0.5$ scripts} \\
        Weight decay    & \emph{not stated} & \multicolumn{2}{l}{--} \\
        Schedule, betas & \emph{not stated} & \multicolumn{2}{l}{--} \\
        \midrule
        \multicolumn{4}{@{}l}{\emph{(b) What the unstated \texttt{lr} and the resolution are worth}} \\
        \midrule
        Eval set    & \texttt{lr} & Res.  & top-1 \\
        \midrule
        300 images  & 0.1 & $448$ & \textbf{57.48} \\
                    & 0.1 & $336$ & 54.70 \\
                    & 0.5 & $448$ & 35.31 \\
                    & 0.5 & $336$ & 34.39 \\
        \addlinespace[1pt]
        val2017     & 0.1 & $448$ & \textbf{56.96} \\
                    & 0.1 & $336$ & 53.71 \\
        \bottomrule
    \end{tabular}
    \caption{\textbf{MaskInversion~\citep{maskinversion} reproducibility:
    published and unstated optimization choices.}
    \emph{(a)} The published protocol specifies AdamW, $K{=}10$ optimization
    iterations, dataset-dependent anchor weight $\alpha$, and $448^2$ input
    resolution, but does not specify the learning rate, weight decay, schedule, or
    Adam betas. The released implementation is inconsistent about the learning
    rate: the class default is \texttt{lr}${=}0.1$, whereas the example scripts and
    README customization example use \texttt{lr}${=}0.5$.
    \emph{(b)} Sensitivity on COCO region recognition with a frozen
    CLIP-L/14-336. On the same 300-image subset, changing the learning rate from
    $0.1$ to $0.5$ at $448$px reduces top-1 accuracy by approximately $22$ points.
    On full COCO val2017 ($4{,}952$ images and $36{,}781$ regions), using $448$px
    instead of $336$px improves accuracy by $3.25$ points. The subset and full-set
    results should not be compared directly. All runs use AdamW, $K{=}10$,
    $\alpha{=}0$, and weight decay $0$; in the $336$px runs, masks are still
    rasterized at $448$px. \textbf{Bold} marks the best result within each
    evaluation set.}
    \label{tab:app-maskinv-hparams}
\end{table}

\subsection{Baseline Reproducibility (the Class-Name Vocabulary)}
\label{sec:supp-vocab}

Zero-shot classification results are conventionally specified by four things:
the checkpoint, the dataset split, the prompt template, and the metric. We
report here that this specification is incomplete. The \emph{class-name
vocabulary} (the surface strings substituted into the template) is a fifth
degree of freedom that moves accuracy by several points, is rarely stated, and
differs silently between otherwise faithful reimplementations.

We encountered this while reproducing Alpha-CLIP~\citep{alphaclip} as a
mask-conditioned baseline on ImageNet-S~\citep{imagenets}. Our initial
reproduction scored $83.28$ macro top-1 (ViT-L/14@336, GRIT-20M full finetune,
full $12{,}419$-image validation split) against the $79.61$ reported for the
same checkpoint,\footnote{The value $79.61$ is the @336 entry of the authors'
released model zoo. The paper's Table~2 reports $77.41$ for ViT-L/14 at
$224$~px. Since we evaluate the @336 checkpoint, $79.61$ is the applicable
reference.} an unexplained advantage of $3.67$ points in our favor. Auditing
our pipeline against the authors' released evaluation script confirmed
agreement on every conventionally reported axis: checkpoint, the 919-way
candidate set, the $12{,}419$ validation images, the single prompt template
\texttt{``a photo of \{\}.''}, the macro-averaged metric, and the oracle
ground-truth semantic masks supplied
through the alpha channel. This reproduction deliberately adopts the authors'
template rather than the shared SigLIP template of
\Cref{sec:supp-benchmarks}: the goal here is to recover \emph{their}
number, not to compare methods under our protocol.

The discrepancy lay entirely in how the 919 class names were derived. The
authors' script builds each name from the WordNet synset offset encoded in the
WordNet ID, taking the first lemma verbatim. We had used the prompt-engineered
OpenAI CLIP vocabulary. These disagree materially for \textbf{262 of 919
classes ($28.5\%$)}, and the disagreement is systematically favorable to the
engineered list, which exists precisely to resolve the polysemy and archaism of
raw WordNet lemmas: \texttt{cock}$\rightarrow$\texttt{rooster},
\texttt{water\_ouzel}$\rightarrow$\texttt{American dipper},
\texttt{common\_iguana}$\rightarrow$\texttt{green iguana},
\texttt{African\_chameleon}$\rightarrow$\texttt{chameleon}. A further
\textbf{387 of 919} WordNet lemmas retain literal underscores
(\texttt{European\_fire\_salamander}), a token form absent from CLIP's
pretraining distribution. The WordNet vocabulary additionally collapses two
distinct classes, the bird \texttt{n02012849} and the machine
\texttt{n03126707}, onto the string \texttt{crane}, leaving $918$ distinct candidate strings and
rendering that pair indistinguishable from text alone, a distinction the
engineered list preserves as \texttt{crane bird} and
\texttt{construction crane}.

\Cref{tab:app-vocab} isolates the effect: the two arms differ only in the
vocabulary. With the vocabulary matched, our reproduction lands within $0.19$
points of the published Alpha-CLIP figure ($79.42$ vs.\ $79.61$) and $0.70$
points of the implied CLIP baseline. Macro top-5 agrees exactly ($95.31$ vs.\
$95.31$).
We regard the baseline as reproduced.

\paragraph{Consequences.}
First, the vocabulary accounts for the whole of the original
$3.67$-point discrepancy and slightly overshoots it, leaving our
vocabulary-matched run $0.19$ points \emph{below} the published value. Our
matched run retains three further deviations from the authors' script. We resize
anisotropically to $336^2$ rather than center-cropping to the short side and
then resizing. We evaluate in \texttt{fp32} rather than \texttt{fp16}. We
rebuild foreground masks from the ImageNet-S segmentation maps rather than
consuming the authors' pre-baked run-length annotations. Their joint
contribution is bounded by that $0.19$-point residual. Preprocessing geometry
contributed far less than the choice of class names.

Second, and more importantly for cross-paper comparisons, the \emph{relative}
claim is robust to the choice of vocabulary, even though the absolute numbers
are not. Alpha-CLIP's
advantage over whole-image CLIP is ${+}5.56$ under the engineered vocabulary and
${+}5.83$ under WordNet, against ${+}5.32$ published. A method comparison
conducted entirely within a single vocabulary is therefore sound. Transferring
absolute numbers across papers is not. This is why the
label space is held fixed across methods within each benchmark and why we
report the class-name source alongside the prompt template for every zero-shot
result in this work. We recommend the practice generally.

\paragraph{Limitations.}
We did not ablate preprocessing geometry, numerical precision, or mask
provenance individually, and characterize their joint contribution only as the
residual above. We did not verify that our reconstructed masks are
pixel-identical to the authors' released annotations. The comparison uses the
authors' released checkpoint throughout. We did not retrain.

\begin{table}[t]
    \centering
    \footnotesize
    \setlength{\tabcolsep}{4pt}
    \renewcommand{\arraystretch}{1.15}
    \begin{tabular}{@{}l cc c@{}}
        \toprule
        & \multicolumn{2}{c}{Vocabulary} & \\
        \cmidrule(lr){2-3}
        & OpenAI & WordNet & Published \\
        \midrule
        Alpha-CLIP (mask in $\alpha$)   & $83.28$ & $79.42$ & $79.61$ \\
        CLIP-L/14@336 (whole image)     & $77.72$ & $73.59$ & $74.29^{\dagger}$ \\
        \midrule
        Alpha-CLIP gain over CLIP       & $+5.56$ & $+5.83$ & $+5.32$ \\
        \bottomrule
    \end{tabular}
    \caption{\textbf{Effect of class-name vocabulary when reproducing
    Alpha-CLIP~\citep{alphaclip} on ImageNet-S.}
    Zero-shot macro top-1 accuracy on the full $12{,}419$-image, 919-class
    ImageNet-S validation split for mask-conditioned Alpha-CLIP and whole-image
    CLIP-L/14@336. Both vocabularies represent the same classes using different
    text strings: \emph{OpenAI} uses the prompt-engineered, disambiguated CLIP
    class names, whereas \emph{WordNet} uses the first synset lemma selected by the
    authors' evaluation code. All other evaluation settings are fixed. Switching
    from OpenAI to WordNet lowers accuracy by approximately four points for both
    models and closely reproduces the published Alpha-CLIP result
    ($79.42$ vs.\ $79.61$). Alpha-CLIP's gain over CLIP remains similar across
    vocabularies, showing that the vocabulary primarily affects absolute scores.
    We use the OpenAI vocabulary for the other results in this paper.
    $^{\dagger}$ denotes a value inferred from the published $+5.32$-point gain.}
    \label{tab:app-vocab}
\end{table}

\subsection{Baseline Reproducibility (PixCLIP's Readout Protocol)}
\label{sec:supp-pixclip}

PixCLIP~\citep{pixclip} is the base-size region-conditioning baseline of
\Cref{tab:priorwork}. Several of its published numbers come from protocols that
differ from the one every other row of our tables shares. We state here what we
ran, what we verified against the authors' own numbers, and which of our cells
must not be read against their paper.

\paragraph{Checkpoint and scale.}
The only public PixCLIP artifact is \texttt{HudeKing/PixCLIP\_B\_16}, an
EVA02-CLIP-B/16 visual tower at $224$px. The paper's ViT-L/14 ablations have no
released weights. Every PixCLIP cell we report is therefore B/16@224, size-matched
against our Alpha-CLIP-B/16 and CLIP-B/16 columns and never against the L/14@336
rows. The checkpoint holds the visual tower, a $4096{\rightarrow}1280$ text
adaptor and \texttt{logit\_scale}. The text encoder is LLM2CLIP's bidirectional
Llama-3-8B (\texttt{microsoft/\allowbreak LLM2CLIP-\allowbreak Llama-3-\allowbreak 8B-\allowbreak Instruct-\allowbreak CC-\allowbreak Finetuned}), which
we run with LLM2Vec mean pooling over the instruction-free tail, as the authors'
code does.

\paragraph{Verification of the port.}
We re-implemented the inference path rather than vendoring it, because the
released text stack does not import under the Transformers version our code base
pins. To check the re-implementation we reproduced the one published PixCLIP
number whose visual readout protocol is unambiguous: zero-shot classification
on ImageNet-S919 with the foreground mask supplied through the alpha channel and no cropping. The
authors report $69.57$ top-1. Our harness obtains $73.80$ macro and $74.56$ micro
over the same $919$ classes.
We attribute the difference to the class-name
vocabulary and the prompt template, neither of which the paper specifies, and
which \Cref{sec:supp-vocab} shows is worth about four points on this benchmark.
We use the OpenAI ImageNet class names with our shared template. We therefore
treat the visual tower, the mask patch embedding, the text tower and the adaptor
as correctly aligned.

\paragraph{The published readout is four protocols, not one.}
Both papers evaluate through one file, Alpha-CLIP's
\texttt{eval/COCO/mask\_image\_test.py}, which PixCLIP reuses. The file has a
separate entry point per benchmark, and they do not agree on how the region
reaches the encoder. Instance-COCO region recognition enlarges the \ac{GT} box
by $1.5\times$, takes a square white-padded crop, and passes the instance mask
restricted to that crop through the alpha channel. ImageNet-S919 passes the
whole image with alpha and no crop. LVIS zero-pads to square and then passes the
whole image with alpha, a third variant for which neither paper publishes a
number. Their \ac{REC} evaluation does not rank by similarity at all. So
crop-and-alpha holds for region recognition, and alpha on the full frame for the
classification benchmarks. A published number is only interpretable against the entry point
that produced it.

\paragraph{Which of our rows this makes comparable.}
Our region-conditioning axis holds pure alpha fixed, so our \texttt{alpha} rows
deliver the region to a full-frame $224$px input and a small object occupies
well under one $16{\times}16$ patch. Against Instance-COCO that is the
ImageNet-S conditioning applied to a region benchmark, which is why those rows
read low. It is the right control for our own columns and the wrong one for the
authors' headline $76.68$. \Cref{tab:app-pixclip-readout} therefore quotes a
published number only on the rows that match upstream's entry point, and leaves
the rest blank. Two further rows are omitted for the same reason. An
ordinary-CLIP row at a tight box read as a nine-point gap against the paper's
$64.21$, but upstream's CLIP baseline receives the same $1.5\times$ square crop
and a different prompt, so that comparison varies two factors at once. A
crop-without-alpha
row has the same confound and so does not isolate the mask channel. Closing
either needs one run of upstream's crop with alpha off, which we did not do.

\Cref{tab:app-pixclip-readout} re-runs Instance-COCO under the published readout
with everything else fixed. The
conditioning alone accounts for most of the apparent deficit, ${+}22.2$ points
for PixCLIP and ${+}13.2$ for Alpha-CLIP. It also reverses the ordering of the
two models, from Alpha-CLIP ahead by $7.6$ under full-frame conditioning to
PixCLIP ahead by $1.5$ under the published one, the direction the paper reports.

Adopting the authors' prompt as well closes the rest of the gap for Alpha-CLIP and
most of it for PixCLIP. Alpha-CLIP reaches $70.66$ against its published $71.08$,
and PixCLIP $71.15$ against $76.68$. We regard Alpha-CLIP as reproduced. Under
the same evaluation pipeline, Alpha-CLIP matches its published result within
$0.5$ points, whereas PixCLIP remains $5.5$ points below its published result.
That localizes PixCLIP's residual to its
model-specific components, either our re-implementation of the LLM2Vec text path
or the released checkpoint, which the authors do not state to be the one their
table measures. It does not localize it to the region conditioning, the regions,
the metric or the class bank, all of which the reproduced row shares. Our
PixCLIP cells elsewhere stay under our shared prompt, for consistency with the
rest of the paper.

\begin{table}[t]
    \centering
    \footnotesize
    \setlength{\tabcolsep}{4pt}
    \renewcommand{\arraystretch}{1.15}
    \begin{tabular}{@{}l l cc c@{}}
        \toprule
        Model (ViT-B/16) & Region conditioning & Top-1 & Top-5 & Paper \\
        \midrule
        \multicolumn{5}{@{}l}{\emph{Instance-COCO, our shared prompt}} \\
        PixCLIP    & $1.5\times$ crop ${+}$ alpha & $69.98$ & $87.58$ & -- \\
        PixCLIP    & full frame ${+}$ alpha       & $47.77$ & $71.46$ & -- \\
        Alpha-CLIP & $1.5\times$ crop ${+}$ alpha & $68.50$ & $86.96$ & -- \\
        Alpha-CLIP & full frame ${+}$ alpha       & $55.34$ & $80.19$ & -- \\
        \midrule
        \multicolumn{5}{@{}l}{\emph{Instance-COCO, upstream's prompt: matched}} \\
        PixCLIP    & $1.5\times$ crop ${+}$ alpha & $71.15$ & $88.49$ & $76.68$ \\
        Alpha-CLIP & $1.5\times$ crop ${+}$ alpha & $70.66$ & $88.23$ & $71.08$ \\
        \midrule
        \multicolumn{5}{@{}l}{\emph{ImageNet-S919, upstream's protocol: matched}} \\
        PixCLIP    & whole image ${+}$ alpha      & $73.80$ & --      & $69.57$ \\
        \bottomrule
    \end{tabular}
    \caption{\textbf{Effect of region-conditioning and prompt protocols when
    reproducing PixCLIP~\citep{pixclip} and Alpha-CLIP~\citep{alphaclip}.}
    All models use ViT-B/16 at 224px. In \emph{$1.5\times$ crop ${+}$ alpha}, the
    ground-truth box is enlarged and converted to a square padded crop, while the
    corresponding instance mask is supplied through the alpha channel.
    \emph{Full frame ${+}$ alpha} instead supplies the mask with the complete
    image, as used in our other comparisons. For Instance-COCO, we report mean
    per-class top-1 and top-5 accuracy over $36{,}781$ ground-truth regions and 80
    classes, matching the metrics reported by the two methods rather than
    necessarily the benchmark's official metric. The first block uses our shared
    prompt; the second additionally adopts the upstream prompt for comparison with
    the published values. Crop-and-alpha conditioning improves top-1 by $22.2$
    points for PixCLIP and $13.2$ points for Alpha-CLIP relative to full-frame
    conditioning, reversing their ordering. Under the matched upstream protocol,
    Alpha-CLIP is reproduced within $0.5$ points, whereas PixCLIP remains $5.5$
    points below its published result. ImageNet-S919 uses the upstream
    whole-image-plus-alpha protocol and reports macro top-1 over 919 classes. The
    \emph{Paper} column is populated only for protocol-matched comparisons; ``--''
    indicates that no matched published value or measured metric is available.}
    \label{tab:app-pixclip-readout}
\end{table}

\paragraph{The conditioning gap is a resolution effect.}
Our comparison rows use full-frame conditioning, the Alpha-CLIP rows included,
so comparisons between our own columns stay controlled. Only comparisons against
either published table need the matched readout, and \Cref{tab:priorwork} carries
it as a second PixCLIP row.
On LVIS~v1 val ($80{,}555$ \ac{GT} regions, $1203$-way, mean
per-class accuracy) the published readout moves PixCLIP from $12.4$ to $33.6$ and
Alpha-CLIP from $18.6$ to $31.1$, again reversing the ordering. The gain
is proportionally largest where the full frame costs most. The small-area band
rises from $8.8$ to $20.3$ for PixCLIP, a $2.3\times$ gain, while the
large-object band goes from $25.9$ to $37.2$, a $1.4\times$ gain against a
tight-crop baseline of $39.4$.
We read this as resolution rather than a
property of either mask mechanism. At $224$px with $16$px patches, a small
object spans less than one patch of the full frame.

\paragraph{Referring expressions use a different readout too.}
The paper's \ac{REC} results come from the ReCLIP harness~\citep{reclip}: object
proposals from a pretrained detector~\citepsupp{mattnet} with SAM~\citepsupp{sam} masks,
the \texttt{parse} method for explicit spatial-relation decomposition of the
expression, and an ensemble of two visual conditionings whose scores are summed,
the full image with alpha and the image with a Gaussian-blurred background with
alpha. Our \ac{REC} rows are deliberately none of these. They score the raw
expression by a single cosine similarity against a single full-image alpha
embedding over \ac{GT} candidate boxes, the readout every other model in our
tables is held to. We do not run the published protocol, so our \ac{REC} numbers
are not a reproduction of it and we do not compare the two.

\paragraph{Short text is the weak regime.}
Independently of protocol, PixCLIP is weakest on the short category-name text our
region-recognition benchmarks use, and the authors' own retrieval results show
it. PixCLIP scores $52.7$ I2T on short-caption MSCOCO, below CLIP-B/16's $55.4$,
and reaches $96.7$ on long-caption DOCCI. Its text tower is an \ac{LLM} adapted
to long localized descriptions. We observe the same asymmetry. PixCLIP's alpha
readout beats Alpha-CLIP's by $13.2$ points on RefCOCO \ac{REC} and loses to it by
$17.3$ on PhraseCut mask classification, which queries with short category
phrases.
We therefore read our COCO and LVIS PixCLIP cells as evidence about the
type of text these benchmarks probe, not as a refutation of the
region-conditioning mechanism.

\paragraph{Remaining differences.}
The authors' COCO evaluation uses bicubic resizing and \texttt{float32},
whereas our harness uses bilinear resizing under \texttt{bfloat16} autocast. Their COCO
prompt is \texttt{``a photo of \{\}.''} against the
\texttt{``This is a photo of \{\}.''} all our rows share. On LVIS they classify
against the raw underscored category name, where we average the L2-normalized
embeddings of a category's synonyms. None of these is large enough to account for
the gaps above, and each is held fixed across all our columns.

\subsection{MaskInversion on SigLIP2}
\label{sec:supp-mi-siglip2}

MaskInversion~\citep{maskinversion} obtains a region embedding from a frozen
\ac{VLM} by test-time optimization: a \acf{LET} is initialized at the global
image embedding and updated for $K$ steps so that its
LeGrad~\citep{legrad} explainability map matches the region mask under a soft
Dice loss, while the backbone remains frozen throughout. The method was
published on CLIP,
where it improves over its baselines by a wide margin.
\Cref{sec:results-priorwork} shows why that margin needs a caveat:
CLIP-L has no usable region pooling (\texttt{[CLS]} pooling reaches only $23.4$
top-1 on COCO against MaskInversion's $57.0$, \Cref{tab:priorwork}),
so the method is compared against a failing control. We ask what remains
of it on a backbone whose pooling works. We port MaskInversion
to SigLIP2-L and read it against that backbone's own mask pooling on the ten
region benchmarks of \Cref{tab:priorwork} and its two dominant-object controls.
\Cref{sec:supp-repro}
covers the separate question of which hyperparameters the original
specification leaves open. Here they are fixed at the values adjudicated there.

\paragraph{Port recipe.}
CLIP's LeGrad recipe differentiates the score through the trunk
self-attention. SigLIP2 has no CLS token, so we follow LeGrad's own SigLIP
recipe: for each selected layer, the \ac{MAP} head is re-applied to that layer's
tokens (with an explicit softmax, so the probe-to-patch attention
probabilities stay in the graph), and the map is the ReLU'd gradient of the
score with respect to those probabilities, followed by the background-sink
correction and min--max normalization. The optimization loop is the official
one: \ac{LET} initialized at the global (\acs{MAP}-pooled) embedding, AdamW,
$K{=}10$, \texttt{lr}${=}0.1$, no weight decay, soft Dice at mask resolution,
anchor regularizer $\alpha{=}0$ (the paper's setting for all non-referring
datasets), last layer only, at most $16$ regions optimized jointly per chunk.
Our implementation is oracle-validated against the official OpenCLIP-based
release on identical pixels and weights: global-embedding cosine $0.99999$,
final-\acs{LET} cosine $0.9997$, and per-iteration Dice agreeing to within
$4{\cdot}10^{-4}$ for SigLIP at $224$px.

\paragraph{Resolution.}
The CLIP column runs at $448$px, the resolution of the official example
scripts. On the $336$-native CLIP-L this yields a finer $32{\times}32$
explainability grid and is worth ${+}3.25$ top-1 on COCO
(\Cref{tab:app-maskinv-hparams}(b)). SigLIP2-L/16 is $384$-native: $384$px already
yields a $24{\times}24$ grid with \emph{no} positional-embedding resampling, so
we evaluate at the native $384$ and treat the resolution as part of the
protocol. This is the one hyperparameter the two backbones do not share, and
the caption of \Cref{tab:priorwork} states it.

\paragraph{Protocol.}
Every row of the SigLIP2 block of \Cref{tab:priorwork} reads out the same
frozen SigLIP2-L/16@384 checkpoint, so nothing but the readout differs
within a column. Benchmarks,
region sources and candidate sets follow \Cref{sec:supp-benchmarks}. The CLIP-L
block of that table carries the published backbone at its own $448$px protocol,
so the two MaskInversion rows are one method on two towers.

\paragraph{No gain over a working pooling baseline.}
On its published CLIP-L backbone, MaskInversion beats that tower's
\texttt{[CLS]} pooling on eight of the twelve columns. On
SigLIP2 it beats mask pooling on four of twelve, and it is $17.3$ points behind
on ImageNet-A. The four it wins are PhraseCut (${+}9.3$), \ac{VG} (${+}5.6$),
Stuff-171 (${+}5.5$) and FG-OVD (${+}0.3$), which are where SigLIP2's pooling is
weakest. This supports one reading: test-time mask inversion compensates
for weak pooling, and adds little on top of pooling that works. The method's
published margin largely measures CLIP's failing region pooling.

\paragraph{Cost.}
Measured on one A100 over full COCO val2017 (readout throughput, text bank
excluded): mask pooling is effectively free off the cached forward
(${\sim}0.06$\,ms per region), crop re-encoding costs $7.1$\,ms per region, and
MaskInversion $13.6$\,ms per region at $384$px, against $123$--$135$\,ms in the
published $448$px CLIP-L configuration. The port is two orders of magnitude
more expensive than the pooling it fails to beat, so the cost argument of
\Cref{sec:results-runtime} applies to it as well.

\paragraph{Caveats.}
\emph{(i)} The referring columns run the anchor regularizer at $\alpha{=}0$, the
paper's setting for every \emph{other} dataset, which keeps hyperparameters
constant across the suite. \Cref{fig:alpha-mi} measures what the anchor is
worth on the backbone the method was published on.
\emph{(ii)} ImageNet-A and ObjectNet are dominant-object columns. Both take
SAM~3 text-prompted regions from the \ac{GT} label with whole-image fallback
($16\%$ and $28\%$ of regions respectively), so they shrink the headroom of any
region readout over the whole image.

\paragraph{No training-free readout beats pooling everywhere.}
Each wins a different column group. TextRegion at native resolution takes the
recognition and segmentation columns (COCO ${+}8.4$, LVIS ${+}0.4$, Stuff-171
${+}9.5$, Object-81 ${+}9.0$), its multi-resolution variant takes \ac{VG}
(${+}9.5$) and PhraseCut (${+}11.0$), and crop takes the three RefCOCO columns,
FG-OVD and ObjectNet. Mask pooling holds ImageNet-A outright. The
largest training-free gain anywhere in the block is ${+}11.0$.

\paragraph{TextRegion's variants trade recognition for referring.}
Its two configurations separate cleanly. The multi-resolution variant with
filtering is better on the referring columns (RefCOCO ${+}5.7$, RefCOCO+
${+}7.7$, RefCOCOg ${+}3.8$ over native resolution) and worse on the recognition
ones (COCO ${-}6.3$, LVIS ${-}2.3$, FG-OVD ${-}4.5$). Both fall far below mask
pooling on ImageNet-A (${-}17.2$ and ${-}34.1$).

\paragraph{The trained head is a different regime.}
\searsig beats every training-free readout, at both scopes, on all ten region
columns, by margins over pooling ($+8.6$ to $+21.3$) that no test-time procedure
approaches. Both trained rows are \emph{below} mask pooling on ImageNet-A and
ObjectNet. So is every training-free readout on ImageNet-A, and all but crop on
ObjectNet. This is consistent with those benchmarks measuring whole-image
robustness rather than region discrimination (caveat~(ii) above).

\section{Generalization Across Backbones: Details}
\label{sec:supp-crossbackbone}
\label{sec:supp-backbones}

The readout of \Cref{sec:architecture} requires a pooling operation
whose keys and values can be restricted to a region. SigLIP2 provides one
directly: its \ac{MAP} head. CLIP~\citep{clip} and DINOv3~\citep{dinov3} do not:
both prepend a CLS token and read the global embedding out of a final
attention block, the backbone's last encoder layer in CLIP and the last
block of the text-alignment head in DINOv3. That block, however, plays
structurally the same role as a \ac{MAP} head: it is the layer in which the
CLS token gathers the patch information that enters the image embedding,
with the image's own CLS token in place of a learned probe. We therefore
reinterpret the final block as the pooling head and treat the preceding
blocks as the frozen trunk.

\paragraph{CLIP.}
Region pooling runs the final vision block with the CLS token as the sole
query while restricting its keys and values to the CLS token plus the
region's patch tokens, then applies the post-LayerNorm and visual projection.
Only the \texttt{[CLS]} self-attention row is computed, because the readout
discards the patch-token outputs. The per-region cost is therefore linear in
region size.

\paragraph{DINOv3.}
We use the text-aligned dino.txt head~\citep{dinotxt} on the DINOv3
backbone~\citep{dinov3}. The token prefix contains the CLS and four register
tokens, all of which are kept in the key--value set. The head's final block
runs over $[\mathrm{CLS}, \text{registers}, \text{region patches}]$. After
the head's LayerNorm, the region embedding concatenates the block's CLS
output with the mean of its region-patch outputs, mirroring the model's
global embedding. The released head has no projection. Because this
embedding needs the block's patch outputs, full attention is run over the
restricted sequence rather than the CLS query row alone. Over the full grid,
the computation equals the model's own image embedding.

\paragraph{Dedicated heads and capacity.}
As with SigLIP2, the pooling tail (final block, normalization, projection
where present) can be deep-copied into a standalone region head that is
trained while
the original modules serve the global path unchanged
(\Cref{sec:architecture}). Copying additional trailing encoder blocks
into the region tail yields a capacity ladder between head-only training and
adapter-based tuning of the encoder. Parameter counts stay comparable across
backbones: ${\sim}13.4$M for CLIP ViT-L/14's final block, ${\sim}12.7$M for
DINOv3 ViT-L/16's, and ${\sim}12.6$M for SigLIP2's \ac{MAP} head. Head-only
comparisons therefore match in capacity.

\section{Evaluation Protocol}
\label{sec:supp-protocol}

This appendix expands the benchmark overview of \Cref{sec:benchmarks} with
per-benchmark splits, metric definitions, vocabulary construction, secondary
metrics, and the region-geometry analysis.

\subsection{Benchmarks, Metrics, and Vocabularies}
\label{sec:supp-benchmarks}

\Cref{tab:app-benchmarks} summarizes every
benchmark used in the main paper: its split, label-space size, region source, and
headline metric. This section expands on the points that most affect
comparability: what counts as a region, what the metric averages over, how the
class names are constructed, and where our protocol deviates from a published
one.

\paragraph{Common protocol.}
Unless stated otherwise, benchmarks use oracle region specifications, isolating
representation quality from open-vocabulary localization. Native ground-truth
masks are used where available. For datasets that ship no masks, masks are
generated once with
SAM~3~\citep{sam3} prompted by the ground-truth box (\ac{VG}, ReImageNet)
or the ground-truth class name (ImageNet-A, ObjectNet) and then frozen. A mask
is converted to a patch bag by keeping patches with $\geq 25\%$
coverage. Class names are lowercased (the tokenizers are case-sensitive) and
embedded with the single template \texttt{``This is a photo of \{\}.''}. The two
exceptions are referring expressions and FG-OVD captions, which are embedded
verbatim. The same encoder is read out in several ways: mask-/box-conditioned
attention pooling over the region's patch bag (the headline readout),
crop-and-re-encode through the global path (a control that region training
should barely move), \ac{GAP} over the region's patches, and the
published per-region baselines Alpha-CLIP~\citep{alphaclip} and
MaskInversion~\citep{maskinversion}, which re-encode or re-optimize per region.
Headline numbers use the complete configured evaluation set. The one systematic
exception is the class-stratified LVIS subset described below. Recognition and
classification benchmarks report micro top-1, referring-expression
comprehension reports Acc@0.5, FG-OVD reports top-1 ranking accuracy, and
segmentation reports
\ac{mIoU}. \Cref{tab:app-metrics-macro} adds the macro (per-class mean)
counterpart where it is defined.

\paragraph{Fine-grained region--language understanding.}
These benchmarks require more than naming the object: the model must resolve
compositional language (referring expressions) or single-attribute distinctions
(FG-OVD).

\emph{Referring expressions.}
We use \textbf{RefCOCO} and \textbf{RefCOCO+}~\citep{referitgame,refcoco} with
the standard UNC splits (val / testA-people / testB-non-people),
\textbf{RefCOCOg} with the UMD split~\citep{refcocogumd} (val / test), and
\textbf{PhraseCut}~\citep{phrasecut} (test split, \ac{VG} images). The RefCOCOg
Google split is excluded because its validation images leak into training. Two
protocols are run. \emph{(A) Referring-expression comprehension} follows the
zero-shot ReCLIP protocol~\citep{reclip}: given an expression, the model scores
every candidate box of the image and is correct if the selected box has
\ac{IoU}~$\geq 0.5$ with a gold box. Candidates come from two sources, reported
separately: all annotated COCO boxes of the image (ground truth, crowd regions
included) and the MAttNet~\citepsupp{mattnet} detector proposals from the ReCLIP
release. \emph{(B) Referred-mask classification} follows the MaskInversion
protocol~\citep{maskinversion}: the model classifies the expression over the
image's candidate \emph{masks}. We report protocol~B top-1 on PhraseCut test,
the PhraseCut column of \Cref{tab:finegrained}. RefCOCOg is box-only.
\emph{Deviations:} expressions are embedded raw (no prompt template). Our \ac{IoU}
test is inclusive ($\geq 0.5$) where ReCLIP is strict ($> 0.5$), though with
ground-truth candidates ties have measure zero. MaskInversion's evaluation code
is not public, so protocol~B is reconstructed from the paper. Regions are
maximally sparse: one referent per expression.

\emph{Fine-grained open-vocabulary ranking.}
\textbf{FG-OVD}~\citep{fgovd} attaches to each annotated object one positive
caption and up to ten hard negatives obtained by substituting a single
attribute, over PACO-LVIS~\citepsupp{paco} objects on COCO-2017 images. We use all
eight tracks: four difficulty tracks (\emph{hard}, \emph{medium}, \emph{easy}
= 1/2/3 attributes replaced, \emph{trivial} = shuffled negatives) and four
attribute tracks (\emph{color}, \emph{material}, \emph{pattern},
\emph{transparency}), macro-averaged. Both the official box conditioning and
PACO instance-mask conditioning are evaluated. \emph{Deviations:} the official
leaderboard metric is detection \ac{mAP}, which \emph{degenerates under ground-truth
boxes}: hard negatives never appear as ground truth, so every positive is a
lone true positive and \ac{AP}~$\equiv$~1 (verified empirically). We therefore report
per-object top-1 ranking accuracy, with ties scored against the positive as
in the official ranking code. Captions are embedded verbatim.

\paragraph{Basic-level region recognition.}
The task is to name a given region. The benchmarks differ in vocabulary size,
region density, mask quality, and how negatives are constructed.

\emph{COCO.} All of val2017 with instance annotations: 4{,}952 images and
36{,}781 ground-truth instance masks over the closed 80-class
vocabulary~\citep{coco} (${\approx}7.4$ regions per image). Each region is
classified against all 80 classes. We report micro and macro top-1.

\emph{LVIS.} LVIS~v1 val~\citep{lvis}: 19{,}809 images, 244{,}707 instances,
1{,}203 classes (${\approx}12.4$ regions per image, strongly small-object
biased). Every LVIS number we report is measured on a $5{,}000$-image
class-stratified subset of that split (\texttt{limit}${=}5000$), constructed so
that \emph{all} rare-class instances and every val category survive and only the
frequent band is subsampled. It covers $80{,}555$ regions ($16.1$ per image) and
the $1{,}035$
categories that occur in val. Following the region-classification protocol of
CLOC~\citep{cloc}, every ground-truth region is classified against the fixed
1{,}203-way vocabulary. LVIS ships both geometries. The reported column is the
ground-truth mask. \Cref{tab:app-metrics-macro} adds macro top-1. We
additionally report COCO size bands (small~$<32^2$,
medium~$<96^2$) and the patch-bag size distribution. \emph{Deviations:}
per-class text embeddings average the official synonym list, and parenthetical
WordNet glosses are stripped from class names (ablated). Headline numbers and
ablation sweeps alike use the $5{,}000$-image subset described above, so LVIS
cells are comparable with each other but are not full-split numbers.

\emph{SACo-Gold.} SACo-Gold is the human-annotated
promptable-concept-segmentation benchmark released with SAM~3~\citep{sam3}.
Each (image,
noun-phrase) query either carries exhaustive instance masks for every matching
instance (positive) or is \emph{verified absent} (negative). We regroup queries
per image: the model must name each positive region among the image's present
phrases plus up to 20 verified-absent hard negatives. Because absences are
verified rather than sampled, SACo supports a true false-positive probe: the
\emph{negative-outrank rate}, the fraction of regions where a verified-absent
phrase outranks the correct one. Every domain is independently annotated by
three annotators (a/b/c). We evaluate a single annotator, annotator~a, in every
number we report. \Cref{tab:app-saco-domains} describes all seven
domains. Six of the seven draw images from a MetaCLIP pool~\citepsupp{metaclip}.
\emph{sa1b} draws from SA-1B~\citepsupp{sam}. The \emph{metaclip} domain is our
development set and is excluded from every reported test score. The reported SACo
score is the unweighted mean over the six held-out domains, with
\emph{wiki\_common} (generic concepts and approximately $3.5\times$ more
evaluated images than the dev domain) as the single-domain headline.
\Cref{tab:granularity,tab:app-hardneg} are the only tables
that print dev-domain numbers, for choices settled before test evaluation. \emph{Deviations:} the official SACo
metric is cgF1, an instance-level, image-gated detection metric over the oracle
of the three annotators, computed on predicted masks. Our recognition protocol
reuses the gold masks as classification targets and is therefore \emph{not}
comparable to the SAM~3 leaderboard.

\emph{Visual Genome.} We use a frozen 5{,}000-image shard of \ac{VG}~\citep{visualgenome}
(\texttt{VG\_100K} tree only) containing 74.7k object regions
(${\approx}14.9$ per image) after filtering: regions
$\geq 0.5\%$ of the image area, box deduplication at \ac{IoU}~0.7.
Class identity is the WordNet synset, not the surface string
(\emph{man}, \emph{guy}, \emph{person} are one class), prompted with the
synset's most frequent \ac{VG} name. The vocabulary is the 1{,}000 most frequent
synsets (95.3\% coverage of surviving objects). Each region is scored against
the image's present phrases plus 20 \emph{sampled} negatives. Because \ac{VG} is not
exhaustively annotated, negatives exclude every present synset and all of its
WordNet hypernyms/hyponyms, and, unlike SACo, carry no verified-absence
guarantee. Co-present WordNet relatives of a region's class are removed from its
candidate row. \ac{VG} ships boxes only, so every reported number conditions on
the frozen SAM~3 mask prompted by the ground-truth box. The shard (image subset,
vocabulary, and sampled negatives) is frozen to
JSON so that runs weeks apart answer byte-identical questions. The test shard is
built with the development-shard images explicitly excluded.

\emph{ReImageNet.} ReImageNet~\citep{reimagenet} re-annotates the
ImageNet-1k validation set (50k images) with synonym-complete admissible label
sets and per-object boxes. It has two splits. The \emph{full} split scores every
annotated box over all 50k images. The \emph{hard} split keeps only the images
carrying at least two distinct annotated classes (14{,}664 images, 948 classes),
so every one of its images is a multi-object image. Every reported ReIN-hard
cell uses the hard split. \Cref{tab:object-size-ablation} is the one table on the
full split, and its ReImageNet block therefore does not compare against those
cells. The hard split
is not a standard benchmark, but it belongs with basic-level recognition rather
than with the robustness sets. The images are plain ImageNet validation images,
not a distribution shift, and the query is an object name rather than a
referring expression. What it adds over COCO and LVIS is a large label space on
images that were never annotated for multiple objects in the first place.
Scoring is ReaL-style~\citepsupp{real}. A prediction counts as correct if it lies in the box's
admissible set. That is a necessary correction here, not a lenient one, because
a single box often admits more than one ImageNet label. Some cases are
near-synonym classes that ImageNet keeps apart, such as \emph{laptop} and
\emph{notebook}. ImageNet's 13 duplicate-class groups are credited as equivalent
for exactly this reason. Other cases are genuine overlaps, such as a woolen
object that is admissible under both its material class and its object class. A
box carries 2--3 valid classes in those cases. ReImageNet ships no masks, so
the reported hard-split evaluation uses frozen SAM~3 masks prompted by the
ground-truth boxes. The full-split region-size analysis instead conditions
directly on the annotated boxes.

\emph{Open-vocabulary segmentation as mask retrieval.} On
COCO-Stuff-171~\citep{cocostuff} and the 81-class COCO-Object variant
(GroupViT~\citep{groupvit} class lists, val, 5{,}000 images each), the per-class
union mask of each class present in an image is pooled and ranked against the
full dataset vocabulary. We report micro top-1, with the macro counterpart in
\Cref{tab:app-metrics-macro}. This probes embedding quality on \emph{stuff}
classes and large amorphous regions absent from the instance-centric benchmarks.
\emph{Deviations:} query regions are semantic per-class union masks, whereas
MaskInversion~\citep{maskinversion} used instance masks. We use the single
SigLIP template rather than an 80-template ensemble~\citep{textregion}. This
is a ground-truth-geometry retrieval probe, not full open-vocabulary
segmentation (per-patch \ac{mIoU} and SAM-proposal-based protocols are reported
separately in the last two columns of \Cref{tab:recognition}).

\emph{Masked classification.} ImageNet-S$_{919}$~\citep{imagenets} validation:
12{,}419 images with pixel-precise foreground masks for the image's class over
919 classes (one merged foreground region per image). Class names follow the
OpenAI CLIP list, for comparability with the published
Alpha-CLIP~\citep{alphaclip} numbers. \Cref{tab:app-metrics-macro} adds macro
top-1.

\paragraph{Out-of-distribution robustness.}
Region adaptation must not erode the backbone's robustness. These are
whole-image benchmarks (one label per image, no ground-truth geometry) run
through the same region pipeline.

\emph{ImageNet-A and ObjectNet.} ImageNet-A~\citep{imageneta} (7{,}500 natural
adversarial images, 200 classes) and ObjectNet~\citep{objectnet} (18{,}574
images, the 113 ImageNet-overlapping classes, red-border crop applied).
\emph{Deviations:} both are scored against the \emph{full} $998$-way ImageNet
vocabulary rather than the 200-/113-class subsets, because without verified
negatives a reduced vocabulary would silently turn the task into an easier
few-way one. Region conditioning uses a SAM~3 mask text-prompted with the
ground-truth class name (an oracle localizer). When no mask is returned, the
whole image is used.

\paragraph{Region density.}
The suite deliberately spans two orders of magnitude in regions per image
(\Cref{tab:app-benchmarks}, Reg./img): from a single whole-image region
(\ac{OOD} sets, ImageNet-S) through sparse referents (referring expressions, one per
expression, and SACo \emph{wiki\_common}, 3.1) and mid-density instance sets (COCO
7.4, FG-Food 10.1, \ac{VG} 14.9, LVIS 16.1) to crowded scenes (SACo
\emph{sa1b} 30.5, \emph{metaclip} 33.7, \emph{crowded} 61.9). Density matters
in two ways. Representationally, denser benchmarks have smaller regions: a large
fraction of LVIS regions covers only 1--2 patches at a resolution of $576$
visual tokens, which is
where conditioned pooling and crop readouts diverge. We therefore report
size bands and patch-bag histograms. Computationally, pooled readouts share one
encoder pass per image (${\approx}0.06$\,ms per region), whereas per-region
methods (crop, Alpha-CLIP, MaskInversion) pay at least a full pass per region
($7$--$14$\,ms on an A100), a gap of over $100\times$ that grows linearly with
density
(\Cref{sec:results-runtime}).

\paragraph{Open-vocabulary segmentation endpoints.}
For COCO-Stuff-171 and COCO-Object-81, SAM2.1~\citep{sam2} \ac{AMG} produces
class-agnostic mask proposals. Each proposal is embedded, classified against
the fixed dataset vocabulary, and pasted back into the image following the
TextRegion protocol. The resulting semantic map is evaluated with \ac{mIoU}.
These are the two SAM2-proposal columns of \Cref{tab:recognition} and are
distinct from the ground-truth-union-mask retrieval rows described above.

\paragraph{Metric definitions.}
\emph{Top-1 micro} averages over regions and is therefore dominated by frequent
classes. It is the headline metric for the recognition and classification
rows. \emph{Top-1 macro} first
averages within each class and therefore differs from the micro average whenever
the class distribution is uneven.
It barely separates on the dominant-object controls, where each image carries one
labeled region. \Cref{sec:supp-metrics} reports it where class-wise averaging
is defined. \emph{Mask-cls} is top-1 over a
candidate set of \ac{GT} instance masks. Candidate inflation
silently changes the difficulty of the task and is the most common source of
non-comparable published numbers, which is why the candidate source is stated
for every protocol above. \emph{mIoU} is standard per-class
intersection-over-union on the semantic segmentation benchmarks.

\paragraph{Class names and vocabulary construction.}
The label space is fixed and shared across all methods within each benchmark.
Names are normalized by replacing underscores and hyphens with spaces and by
lowercasing them during tokenization. For LVIS, every official synonym is
embedded separately with the common template. Parenthetical WordNet glosses
are stripped, and the normalized synonym embeddings are averaged to form the
class embedding. Visual Genome uses the most frequent name of each retained
synset. COCO-Stuff-171 and COCO-Object-81 retain their official ordered class
lists so that class indices align with the segmentation labels. ImageNet-S uses
the OpenAI CLIP class-name list, while the robustness and ReImageNet evaluations
use the same 998-entry ImageNet vocabulary. \Cref{sec:supp-vocab} shows that the
choice of ImageNet-S class-name strings alone moves zero-shot accuracy by
roughly four points.

\paragraph{Prompting.}
All methods use the single SigLIP template \texttt{``This is a photo of \{\}.''}
We avoid prompt ensembles because template engineering is a confound orthogonal to
region conditioning and typically worth more than the effects we are measuring.
The one exception is TextRegion, which we report with its native 80-template
ensemble (\Cref{tab:priorwork}). This favors the
baseline, so it does not weaken our conclusions. Free-form queries (referring
expressions, \ac{VG} region names, FG-OVD descriptions) are fed to the text encoder
untemplated, as the query is already a full phrase.

\paragraph{Validation suite and model selection.}
All checkpoint and hyper-parameter selection uses a dedicated development suite
that is disjoint from every reported benchmark. During training, the live model
is evaluated on this suite using the same code path as the offline benchmarks.
The suite combines two
probes. \emph{(i) SACo-Gold metaclip$_a$} (598 images, evaluated in full):
mask-conditioned region recognition with verified-absent hard negatives. This is
the dev domain of \Cref{tab:app-saco-domains}, whose numbers therefore enter no
reported test score and appear in \Cref{tab:granularity,tab:app-hardneg}
alone. \emph{(ii) A frozen 500-image \ac{VG} dev shard}
(${\approx}6$--$7$k regions, box-conditioned), providing three signals: synset
region recognition, attribute recognition (color and material, with the noun held
fixed and only the adjective varying), and within-image region--caption retrieval
over \ac{VG}'s human region descriptions. The selection monitor is the mean of two
equally weighted axes: basic-level naming (mean of the SACo and \ac{VG}
recognition top-1) and fine-grained understanding (mean of attribute top-1 and
caption retrieval top-1). A downstream monitor is necessary because in-domain
validation retrieval keeps improving monotonically while region quality peaks
and then decays. Selecting on the training-domain loss would systematically
return over-trained checkpoints.

The dev/test firewall is enforced by construction. The SACo test score uses only
the six held-out domains. The \ac{VG} test shard is built with the dev-shard images
explicitly excluded (an earlier seed-based construction overlapped by 11 images
and was replaced). Best-vs-last checkpoint selection is additionally
sanity-checked on held-out data. WiSE-FT~\citep{wiseft} interpolation is
reported as a full $\alpha$-trace on the test benchmarks
(\Cref{fig:alpha-wiseft}) rather than argmax-selected on the dev suite.

\begin{table*}[t]
    \centering
    \scriptsize
    \setlength{\tabcolsep}{2.5pt}
    \renewcommand{\arraystretch}{1.15}
    \begin{tabular}{@{}l l l r l l l l@{}}
        \toprule
        Benchmark & Task & Split & Imgs & Reg./img & Region geometry & Label space / candidates & Headline metric \\
        \midrule
        \multicolumn{8}{@{}l}{\emph{Fine-grained region--language understanding} (\Cref{tab:finegrained})} \\
        RefCOCO / RefCOCO+   & ref.\ expr.\ (REC) & UNC val/testA/testB & 1{,}500 & 1 per expr.          & GT + MAttNet boxes  & candidate boxes            & Acc@0.5 \\
        RefCOCOg (UMD)       & ref.\ expr.\ (REC) & UMD val/test        & 1{,}300 & 1 per expr.          & GT + MAttNet boxes  & candidate boxes            & Acc@0.5 \\
        RefCOCO(+), PhraseCut & referred-mask cls.        & val / test          & 2{,}545 & 1 per expr.          & GT masks            & candidate masks            & top-1 \\
        FG-OVD (8 tracks)    & attribute cap.\ ranking  & all tracks          & 1{,}707 & 1 pos, $\leq$10 negs & GT box, PACO mask   & per-object captions        & top-1, 8-track mean \\
        \midrule
        \multicolumn{8}{@{}l}{\emph{Basic-level region recognition} (\Cref{tab:recognition})} \\
        COCO                 & region recog.       & val2017          & 4{,}952  & 7.4       & GT masks           & 80 classes                & micro top-1 \\
        LVIS v1              & region recog.       & val, 5k subset   & 5{,}000  & 16.1      & GT masks           & 1{,}203 classes (r/c/f)   & micro top-1 \\
        SACo-Gold (6 dom.)   & region recog.       & test domains     & 7{,}376  & 2.8--61.9 & GT masks           & phrases + verified negs   & micro top-1          \\
        Visual Genome        & region recog.       & frozen 5k shard  & 5{,}000  & 14.9      & SAM3(gtbox)         & 1k synsets + negs & top-1 \\
        ReImageNet-hard      & box-level recog.    & IN-val re-annot. & 14{,}664 & multi-class & SAM3(gtbox)       & 998-way; 948 represented & ReaL top-1 \\
        \quad \emph{full} split & box-level recog. & IN-val re-annot. & 50{,}000 & all boxes & GT boxes           & admissible sets     & ReaL top-1 \\
        COCO-Stuff-171       & class-mask retrieval & val             & 5{,}000  & 8.5       & GT union masks     & 171 classes               & micro top-1 \\
        COCO-Object-81       & class-mask retrieval & val             & 5{,}000  & 2.9       & GT union masks     & 81 classes                & micro top-1 \\
        ImageNet-S$_{919}$   & masked cls.\           & validation    & 12{,}419 & 1         & GT fg masks        & 919 classes               & micro top-1 \\
        \midrule
        \multicolumn{8}{@{}l}{\emph{Out-of-distribution robustness} (\Cref{fig:alpha-wiseft})} \\
        ImageNet-A           & region recog.\ (whole) & test             & 7{,}500  & 1           & SAM3(label)      & 998-way vocab          & top-1 \\
        ObjectNet            & region recog.\ (whole) & test             & 18{,}574 & 1           & SAM3(label)      & 998-way vocab          & top-1 \\
        \midrule
        \multicolumn{8}{@{}l}{\emph{Open-vocabulary segmentation endpoints} (\Cref{tab:recognition})} \\
        COCO-Stuff-171 (seg) & open-vocab.\ seg. & \texttt{ovseg\_regions} & 5{,}000  & --      & SAM2.1 AMG props.       & 171 classes    & mIoU \\
        COCO-Object-81 (seg) & open-vocab.\ seg. & \texttt{ovseg\_regions} & 5{,}000  & --      & SAM2.1 AMG props.       & 81 classes     & mIoU \\
        \bottomrule
    \end{tabular}
    \caption{\textbf{Overview of benchmarks and evaluation protocols.}
    For each evaluation setting, the table specifies the task, split, number of
    images, region or candidate density, region geometry provided to the model,
    candidate label space, and headline metric. Benchmarks are grouped by the
    capability they evaluate: fine-grained region--language understanding,
    basic-level region recognition, out-of-distribution robustness, and
    open-vocabulary segmentation. \emph{GT} denotes ground truth.
    \emph{SAM3(label)} and \emph{SAM3(gtbox)} are frozen SAM~3~\citep{sam3} masks prompted by
    the ground-truth class name or box, respectively; \emph{AMG props.} denotes
    class-agnostic automatic mask proposals. Visual Genome and ReImageNet-hard
    use \emph{SAM3(gtbox)}, while the full-split ReImageNet region-size analysis
    uses raw ground-truth boxes. The \emph{Headline metric} is the primary score
    reported for that benchmark.
    ReImageNet-hard contains 948 represented classes; predictions are ranked
    over the 998-entry vocabulary and scored against each box's admissible label
    set. SACo-Gold negatives are verified absent, whereas Visual Genome
    negatives are sampled and do not carry an absence guarantee. Fixed
    vocabularies are shared across methods and
    all category labels use the template \texttt{``This is a photo of \{\}.''};
    free-form expressions and captions are embedded verbatim. The COCO-Stuff and
    COCO-Object retrieval rows form one union mask for each class present in an
    image. Counts are the splits actually evaluated. Where a row spans several
    splits, the figure is the \emph{val} split; RefCOCO and RefCOCO+ share their
    images, and the referred-mask row gives PhraseCut test, its largest
    component. LVIS is the $5{,}000$-image
    class-stratified subset that every reported LVIS number uses --- it retains all
    rare-class instances and every val category, and covers $80{,}555$ regions ---
    not the $19{,}809$-image full val split. The SACo-Gold count sums the six
    held-out domains and excludes the \texttt{metaclip} development domain.
    ``--'' denotes a non-applicable or unavailable count.}
    \label{tab:app-benchmarks}
\end{table*}

\begin{table}[t]
    \centering
    \footnotesize
    \setlength{\tabcolsep}{2pt}
    \renewcommand{\arraystretch}{1.1}
    \begin{tabular}{@{}l l r r r@{}}
        \toprule
        Domain & Role & Imgs & Regions & Reg./img \\
        \midrule
        \texttt{metaclip}       & dev (excluded)   &    598 & 20{,}144 & 33.7 \\
        \midrule
        \texttt{wiki\_common}   & test (headline)  & 2{,}098 &  6{,}448 &  3.1 \\
        \texttt{sa1b}           & test             &    993 & 30{,}306 & 30.5 \\
        \texttt{crowded}        & test             &    815 & 50{,}417 & 61.9 \\
        \texttt{attributes}     & test             & 1{,}328 &  3{,}663 &  2.8 \\
        \texttt{fg\_food}       & test             &    999 & 10{,}041 & 10.1 \\
        \texttt{fg\_sports\_equip.} & test         & 1{,}143 &  5{,}075 &  4.4 \\
        \bottomrule
    \end{tabular}
    \caption{\textbf{SACo-Gold domains.}
    The image and region statistics correspond to annotator~a, which is used
    throughout our SACo-Gold evaluation. The domains cover generic concepts
    (\texttt{metaclip}, \texttt{wiki\_common}), SA-1B scenes
    (\texttt{sa1b}), crowded scenes, attribute-qualified phrases, and
    fine-grained food and sports equipment. All domains except \texttt{sa1b} draw
    from a MetaCLIP pool; \texttt{sa1b} draws from SA-1B. The
    \texttt{metaclip} domain is used for model
    selection and excluded from test results. The reported SACo-Gold score is the
    unweighted mean over the other six domains, with \texttt{wiki\_common} also
    reported separately as the single-domain headline.}
    \label{tab:app-saco-domains}
\end{table}

\subsection{Secondary Metrics}
\label{sec:supp-metrics}

The main paper prints one metric per benchmark. The
secondary metrics are collected here, grouped by metric family rather than by
benchmark.

\Cref{tab:app-metrics-macro} pairs the printed micro top-1 with its macro
counterpart. The two summaries disagree on the long-tailed benchmarks. On LVIS
the finetunes gain $8.6$ and $8.9$ micro but only $1.1$ and $-0.1$ macro. On
ReImageNet the sign flips outright, and macro leaves the baseline ahead. Region
training concentrates its gain in the classes that carry many regions. A
region-weighted average cannot show that.
The SACo-Gold negative-outrank rate is reported per domain and per backbone in
\Cref{tab:app-saco-per-domain}.

\begin{table}[t]
    \centering
    \footnotesize
    \setlength{\tabcolsep}{3pt}
    \renewcommand{\arraystretch}{1.15}
    \begin{tabular}{@{}l *{6}{>{\centering\arraybackslash}p{26pt}}@{}}
        \toprule
        & \multicolumn{2}{c}{baseline} & \multicolumn{2}{c}{\searsig} & \multicolumn{2}{c}{${+}$ LoRA} \\
        \cmidrule(lr){2-3}\cmidrule(lr){4-5}\cmidrule(lr){6-7}
        Benchmark & micro & macro & micro & macro & micro & macro \\
        \midrule
        COCO              & 67.2 & 79.9 & 77.2 & \textbf{83.5} & 78.5 & 83.4 \\
        LVIS              & 41.1 & 47.4 & 49.7 & \textbf{48.5} & 50.0 & 47.3 \\
        ReIN-hard         & 58.4 & \textbf{74.6} & 68.7 & 73.3 & 67.3 & 71.6 \\
        Stuff$_{171}$     & 32.3 & 46.9 & 52.1 & 59.8 & 52.9 & \textbf{60.0} \\
        Object$_{81}$     & 70.5 & 80.3 & 82.1 & \textbf{85.3} & 82.4 & 85.0 \\
        \midrule
        IN-S$_{919}$      & 86.9 & \textbf{86.3} & 84.9 & 83.5 & 84.5 & 83.1 \\
        IN-A              & 73.7 & \textbf{73.2} & 66.1 & 66.5 & 63.4 & 63.9 \\
        \bottomrule
    \end{tabular}
    \caption{\textbf{Micro- versus macro-averaged top-1 accuracy.}
    Micro accuracy averages over regions and therefore emphasizes frequent
    classes, whereas macro accuracy averages the per-class scores equally. We
    report both for the released SigLIP2-L/16-384 baseline, \searsig, and
    \searsig-LoRA under the same evaluation protocol. Region-training gains are
    generally smaller under macro averaging; on ReImageNet-hard, macro accuracy
    leaves the baseline ahead, indicating that the micro gains are concentrated
    in classes with more regions. The baseline also remains strongest on the
    dominant-object controls. All values are percentages; bold denotes the best
    macro result in each row, while micro values are not bolded.}
    \label{tab:app-metrics-macro}
\end{table}

\subsection{Box versus Mask Conditioning}
\label{sec:supp-geometry}

The main paper reports one fixed region geometry per benchmark, as specified in
\Cref{tab:app-benchmarks}. FG-OVD ships both ground-truth boxes and PACO
instance masks~\citepsupp{paco}, so it permits a controlled comparison without
changing the evaluated objects. \Cref{tab:app-fgovd-tracks} reports both
geometries per track and per backbone. Masks win $63$ of the $72$
track cells, and the mask advantage shrinks as the readout is trained
(\Cref{sec:supp-fgovd-tracks}).

That shrinkage matters for deployment, because boxes are what a
detector emits and masks cost a second model. It also means the mask columns of
the main paper are the conservative choice for the baseline rather than a
favorable one: the baseline is the row that gains most from masks.

\begin{table*}[t]
    \centering
    \footnotesize
    \setlength{\tabcolsep}{5pt}
    \renewcommand{\arraystretch}{1.15}
    \begin{tabular}{@{}l cc cc cc cc cc cc@{}}
        \toprule
        & \multicolumn{2}{c}{LVIS} & \multicolumn{2}{c}{COCO} & \multicolumn{2}{c}{SACo-Gold}
        & \multicolumn{2}{c}{ReIN-hard} & \multicolumn{2}{c}{RefCOCO$^\dagger$} & \multicolumn{2}{c}{RefCOCO+$^\dagger$} \\
        \cmidrule(lr){2-3}\cmidrule(lr){4-5}\cmidrule(lr){6-7}\cmidrule(lr){8-9}\cmidrule(lr){10-11}\cmidrule(lr){12-13}
        Readout & box & mask & box & mask & box & mask & box & mask & box & mask & box & mask \\
        \midrule
        SigLIP2 - baseline & 37.6 & 41.1 & 58.6 & 67.1 & 54.4 & 55.9 & 47.0 & 57.7 & 45.6 & 50.0 & 49.5 & 56.0 \\
        \searsig            & 48.1 & 49.7 & 74.1 & 77.2 & 59.0 & 59.4 & 61.0 & 67.7 & 62.0 & 65.0 & 58.6 & 63.1 \\
        \searsig-LoRA        & 48.3 & 50.0 & 76.7 & 78.5 & 59.6 & 60.2 & 60.6 & 66.3 & 63.3 & 65.5 & 59.5 & 62.7 \\
        \bottomrule
    \end{tabular}
    \caption{\textbf{Effect of region geometry: ground-truth boxes versus
    masks.}
    Micro top-1 accuracy for the released SigLIP2-L/16-384 baseline, \searsig, and
    \searsig-LoRA on six benchmark groups. Except for the $^\dagger$ columns,
    each box--mask pair evaluates the same regions and labels, changing only the
    geometry supplied to the readout. SACo-Gold is the unweighted mean over its six
    test domains. ReImageNet ships boxes only, so its mask column is a
    SAM~3~\citep{sam3} mask prompted by the ground-truth box rather than an
    annotated mask, as in \Cref{tab:recognition}'s ReIN-hard cells. For RefCOCO
    and RefCOCO+, the box and mask columns additionally use different
    evaluation protocols: box results use standard IoU$\geq0.5$-gated
    referring-expression accuracy, whereas mask results use ungated top-1
    classification over candidate masks. Their differences therefore cannot be
    attributed solely to geometry. The mask-conditioned result is higher in
    every pair. On the four geometry-controlled benchmarks, the mask advantage
    is generally smaller after region training, indicating reduced sensitivity
    to the supplied geometry.
    FG-OVD box--mask results are reported separately by track and backbone in
    \Cref{tab:app-fgovd-tracks}.}
    \label{tab:app-geometry}
\end{table*}

Six more benchmark groups make the same comparison at the region level,
\Cref{tab:app-geometry}. Masks win at every readout on every column: LVIS,
COCO, SACo-Gold (the unweighted mean over its six domains), ReIN-hard,
RefCOCO, and RefCOCO+.

\subsection{Train--Test Overlap Audit}
\label{sec:supp-dedup}

The training side of the audit is every image any of our recipes uses, 5.88M in
total. It is a superset of the 2M \strap images and includes the
concept-grounding source of \Cref{sec:supp-annotsource}. The test side is the
full source folder of every benchmark, 340K images. It includes all of COCO
train2017, from which RefCOCO/+/g, LVIS, and FG-OVD draw. We match images by
exact hash and by SSCD copy-detection descriptors~\citep{sscd}.

\paragraph{Exact copies.}
One training image is byte-identical to a benchmark image. It is a COCO photo
re-hosted on a blog and scraped into CC3M, and it belongs to no evaluated split.

\paragraph{Near-copies.}
Each RefCOCO/+/g split holds at most 5. COCO, LVIS, and FG-OVD stay below
$0.3\%$. The web-sourced SACo-Gold domains hold the most, up to $4\%$ at the
strict SSCD threshold and $17\%$ at the loose one.

\paragraph{Effect on the results.}
We re-evaluate every model with all flagged images removed. The RefCOCO/+/g
gains over the baseline change by at most $0.13$ points. Across 250
model--benchmark cells, the gain drops by more than $0.2$ points in 5, by
$0.38$ at most. In other cells it rises, by up to $1.2$. Per-image gain
correlates negatively with semantic similarity to the training set, with
Spearman $\rho$ between $-0.05$ and $-0.09$ on RefCOCO/+/g and every $95\%$
interval below zero. Memorization predicts the opposite sign.

\section{Training Setup}
\label{sec:supp-trainsetup}

This appendix gives the complete training recipe and measures two of its
choices on their own: training-time hard negatives and the WiSE-FT
coefficient.

\subsection{Training Details}
\label{sec:supp-training}

\Cref{tab:app-training} gives the complete recipe for the two headline SigLIP2
models. We next detail the construction of the training pairs, the trainable
parameters, and the optimization schedule.

\begin{table*}[t]
    \centering
    \footnotesize
    \setlength{\tabcolsep}{5pt}
    \renewcommand{\arraystretch}{1.15}
    \begin{tabular}{@{}l l l@{}}
        \toprule
         & \searsig (head-only) & \searsig (${+}$ LoRA) \\
        \midrule
        \multicolumn{3}{@{}l}{\textit{Shared by both columns}} \\
        Optimizer          & \multicolumn{2}{l@{}}{AdamW, $\beta{=}(0.9,0.999)$, $\epsilon{=}10^{-8}$, weight decay $0.05$} \\
        Schedule           & \multicolumn{2}{l@{}}{cosine decay, $500$ warmup steps} \\
        Precision          & \multicolumn{2}{l@{}}{bf16, gradient clipping at $1.0$, no gradient accumulation} \\
        Objective          & \multicolumn{2}{l@{}}{in-batch SigLIP (\Cref{eq:region}), no soft matching} \\
        Region definition  & \multicolumn{2}{l@{}}{box overlap $\geq 0.25$, box area $\geq 0.005$ of the image, parts kept, fully occluded dropped} \\
        Regions per image  & \multicolumn{2}{l@{}}{at most $6$, drawn uniformly at random (not by salience)} \\
        Text granularity   & \multicolumn{2}{l@{}}{per region, uniform over basic label / finest label / free-form description} \\
        Text tower         & \multicolumn{2}{l@{}}{frozen} \\
        Seed               & \multicolumn{2}{l@{}}{$0$} \\
        Model selection    & \multicolumn{2}{l@{}}{best dev mean (\Cref{sec:supp-benchmarks}), evaluated $8\times$ per epoch and at step $0$} \\
        \midrule
        \multicolumn{3}{@{}l}{\textit{Data}} \\
        Source             & \multicolumn{2}{l@{}}{\strap, from the released weights} \\
        Images             & \multicolumn{2}{l@{}}{$2.00$M \quad($1{,}000{,}000$ CC3M ${+}$ $1{,}000{,}000$ DataComp)} \\
        Region--text pairs per epoch & \multicolumn{2}{l@{}}{${\approx}8.0$M \quad($3.99$ accepted regions per image)} \\
        Hard negatives     & \multicolumn{2}{l@{}}{$\leq 2$ per region} \\
        \midrule
        \multicolumn{3}{@{}l}{\textit{Optimization}} \\
        Trainable          & \ac{MAP} head $+$ $s,\beta$; $12.6$M & $+$ LoRA $r{=}16$, $\alpha{=}32$ on $24$ blocks; $15.7$M \\
        Learning rate      & $5{\times}10^{-4}$ & $5{\times}10^{-4}$ head, $1{\times}10^{-4}$ adapters \\
        Images per batch   & $512$ & $192$ \\
        Regions per batch $B$ & ${\approx}2.0$k & ${\approx}0.8$k \\
        Steps per epoch    & $3{,}906$ & $10{,}416$ \\
        Epoch budget       & $8$ & $8$ \\
        Selected at step   & $24{,}875$ (epoch $6.4$) & $83{,}248$ (epoch $8.0$) \\
        \midrule
        \multicolumn{3}{@{}l}{\textit{Cost}} \\
        GPU                & $1{\times}$ A100-40GB & $1{\times}$ H200-140GB \\
        Peak memory        & $20.7$\,GB & $102$\,GB \\
        \bottomrule
    \end{tabular}
    \caption{\textbf{Training recipe and computational setup.}
    The table reports the data, optimization hyperparameters, trainable
    parameters, checkpoint selection, and computational cost used to train
    \searsig and \searsig-LoRA. Training starts from the released
    SigLIP2-L/16-384 weights and uses $2.00$M \strap images, with up to six regions
    and two annotation-derived hard negatives per region. Region text is sampled
    uniformly from the basic label, finest label, and free-form description.
    Training runs for eight epochs, and checkpoints are selected using the
    development-suite mean defined in \Cref{sec:supp-benchmarks}. The head-only
    configuration uses batches of $512$ images because the frozen vision backbone
    requires no stored backward activations. LoRA training adapts all 24 vision
    blocks and therefore uses batches of $192$ images to fit activation memory.
    Consequently, it also sees fewer regions and in-batch negatives per
    optimization step. No grounded-concept pretraining is used.}
    \label{tab:app-training}
\end{table*}

\paragraph{From records to region--text pairs.}
\Cref{sec:benchmarks} defines the three text fields from which we draw positive
text. At load time, every localized object contributes its box as a candidate
region, except for fully occluded and negligibly small objects. We uniformly
sample at most six regions per image. Across epochs, this sampling also exposes
the model to smaller and less salient objects in crowded images. Each selected
region receives exactly one positive text. The two label fields use the
template
\texttt{``This is a photo of \{\}.''}.
Labels are normalized by replacing underscores with spaces. Empty rendered text
falls back to \texttt{``an object''}, and every string is capped at $200$
characters. SigLIP2 lowercases the strings before tokenization.

\paragraph{Image preprocessing.}
Images are deterministically resized to $384{\times}384$, converted to tensors,
and normalized with the mean and standard deviation of the released Hugging
Face processor. We apply no random crop, horizontal flip, color jitter, or
other image augmentation, thereby preserving the alignment between each
annotation box and the model's patch grid.

\paragraph{Hard negatives.}
\Cref{eq:region} defines the negative-only columns. Each selected region
contributes at most two of its \emph{confusable-with} labels. Each is rendered
as the same text type as that region's positive, so a basic-level positive is
contrasted against basic-level negatives rather than against a description.
We remove normalized text collisions and labels that match the basic-to-fine
hierarchy of any batch positive, then append the remaining unique strings as
batch-wide negative-only columns. \Cref{sec:supp-hardneg} isolates the effect
of these columns.

\paragraph{Trainable parameters.}
Training updates the pooling head $m$ together with the sigmoid scale $s$ and
bias $\beta$ of \Cref{eq:region}, both initialized from the pretrained model.
\Cref{sec:benchmarks} gives the counts on SigLIP2-L: the head-only scope has
$12.6$M trainable parameters, and adding LoRA raises the total to $15.7$M. The
SigLIP2-B head-only model used in \Cref{sec:supp-hardneg} has $7.1$M trainable
parameters. Under the \emph{${+}$ LoRA} scope, the adapters use a dropout rate
of $0.05$ and operate on the four attention projections. The block MLPs remain
untouched. The pooling head is trained as ordinary weights rather than adapted
and is therefore optimized identically under both scopes.

\paragraph{Optimization and reproducibility.}
Both scopes use the settings in the upper block of
\Cref{tab:app-training}: AdamW with a learning rate of $5{\times}10^{-4}$,
cosine decay, $500$ warmup steps, weight decay of $0.05$ with norms and biases
exempt, $\epsilon{=}10^{-8}$, bf16 precision, and gradient clipping at $1.0$.
Under LoRA the adapters use a separate learning rate of $1{\times}10^{-4}$, while the pooling
head retains the head-only rate of $5{\times}10^{-4}$. Only the backbone deltas
are treated differently. All experiments use seed $0$, and every reported
result is from one run at this seed. Each run uses a single NVIDIA H200 or A100
GPU. The batch size is $512$ images for the head-only runs, whose frozen tower
stores no backward activations, and $192$ for the LoRA runs, which retain
activations through all 24 blocks. These are the largest batch sizes that fit
on one GPU. We tune only the learning rate and retain the default values for
all other hyperparameters. Training uses PyTorch~2.10, torchvision~0.25,
Transformers~5.0, Hydra~1.3.2, and CUDA~12.9.

\paragraph{Training schedule.}
Both models start from the released weights and train in one stage on \strap:
$1.00$M annotated CC3M records and $1.00$M annotated DataComp records, with
hard negatives enabled. The two training scopes use identical records from the
same fixed indexes, as well as the same seed, epoch budget, and data-processing
pipeline. Their batch sizes differ, so neither batch composition nor the number
of in-batch negatives is matched.
A fixed, seed-$0$ carve of $2{,}000$ CC3M records provides only in-store loss
and retrieval diagnostics. Checkpoint selection uses the external dev mean of
\Cref{sec:benchmarks}, not this carve.

The training budget is $8$ epochs. We evaluate on the dev suite eight times per
epoch and report the best checkpoint. Neither model peaks early: the head-only
checkpoint is selected at step $24{,}875$, after $6.4$ epochs, and the LoRA
checkpoint at step $83{,}248$ of $83{,}328$, at the end of the final epoch.

A grounded-concept stage can precede \strap training using the annotations of
\Cref{sec:supp-annotsource}, but it is not part of this recipe.
\Cref{sec:supp-trainsource} isolates its effect
(\Cref{tab:app-trainsource}).

\paragraph{Other backbones.}
\searclip of \Cref{tab:priorwork} and \seardino also train only on \strap, using
the learning rate, batch size, schedule, region filters, text-field sampling, hard
negatives, epoch budget, and seed of \Cref{tab:app-training}. They replace the
\ac{MAP} head with the pooling head of \Cref{sec:supp-backbones}, over
CLIP-L/14 at $336$ and the text-aligned DINOv3-L, respectively. One setting
differs: neither trunk has a learned logit bias, causing the sigmoid objective
of \Cref{eq:region} to saturate on its negatives. Both therefore use symmetric
softmax cross-entropy.

\subsection{Effect of Training-Time Hard Negatives}
\label{sec:supp-hardneg}

We isolate the hard-negative term of \Cref{eq:region} with two otherwise
identical warm-started runs, at Base scale rather than the large backbone of
\Cref{tab:app-training}. \Cref{tab:app-hardneg} reports the comparison on the
development suite.

The term improves false-positive control. The negative-outrank rate drops on both
development datasets ($37.1 \to 34.7$ on SACo, $18.1 \to 16.8$ on the \ac{VG}
shard): the extra negative-only columns directly penalize ranking a confusable
category above the correct one. Attribute recognition improves, naming and
retrieval move little, and the overall development mean favors the
hard-negative run ($45.0$ vs.\ $44.5$).

\begin{table*}[t]
\centering
\begin{tabular}{lccccccc}
\toprule
Training & \multicolumn{2}{c}{SACo (metaclip)} & \multicolumn{2}{c}{VG region} & VG attribute & VG cap.\ i2t & VG cap.\ t2i \\
 & top-1 $\uparrow$ & neg-outrank $\downarrow$ & top-1 $\uparrow$ & neg-outrank $\downarrow$ & top-1 & top-1 & top-1 \\
\midrule
without hard negatives & 31.32 & 37.11 & 50.51 & 18.07 & 57.38 & \textbf{38.92} & \textbf{47.41} \\
with hard negatives    & \textbf{31.55} & \textbf{34.73} & \textbf{50.81} & \textbf{16.79} & \textbf{59.42} & 38.38 & 46.95 \\
\bottomrule
\end{tabular}
\caption{\textbf{Effect of training-time hard negatives on the development
suite.}
We compare two otherwise identical warm-started SigLIP2-B/16-384 training
runs with the same data and seed, differing only in whether annotation-derived
hard negatives are used. These negatives come from the \strap
\emph{confusable-with} field and are added as negative-only training texts.
Results are reported at each run's best development checkpoint on the SACo
\texttt{metaclip} domain and frozen Visual Genome development shard defined in
\Cref{sec:supp-benchmarks}; no test benchmark is included.
\emph{Neg-outrank} is the percentage of regions for which a distractor phrase
scores above the correct phrase, so lower is better. The VG caption columns
measure within-image region--caption retrieval in both directions. Hard
negatives substantially reduce the negative-outrank rate, by $2.38$ points on
SACo and $1.28$ points on VG, while slightly improving recognition and
attribute accuracy and slightly reducing caption retrieval. All values are
percentages; bold denotes the better result in each
column, respecting the direction of the metric.}
\label{tab:app-hardneg}
\end{table*}

\subsection{WiSE-FT: \acs{OOD} Robustness and the Full $\alpha$ Grid}
\label{sec:supp-wiseft}
\label{sec:supp-alpha-grid}

Region tuning trades zero-shot robustness for region accuracy.
WiSE-FT~\citep{wiseft} controls this trade by interpolating the
weights of the released backbone ($\alpha{=}0$) and the fine-tuned model
($\alpha{=}1$), followed by evaluation of the interpolated model.
\Cref{fig:alpha-wiseft} sweeps $\alpha\in\{0,.25,.5,.75,1\}$ over the
benchmarks of \Cref{tab:recognition,tab:finegrained}, on SigLIP2-L for both
training scopes and on CLIP-L for the head-only scope. The two SAM2-proposal
segmentation columns are excluded, as is ImageNet-S, which has no runs at
intermediate $\alpha$.

\paragraph{Interpolation recovers \acs{OOD} robustness.}
Region and language accuracies generally rise with $\alpha$, while performance on
the dominant-object controls declines. \Cref{sec:results-recognition} quantifies
this cost at $\alpha{=}1$. At $\alpha{=}0.25$, ImageNet-A and ObjectNet return
to the frozen level under both training scopes.

\paragraph{An intermediate coefficient can outperform the endpoint.}
Under LoRA, $\alpha{=}0.75$ beats $\alpha{=}1$ on all fourteen measured columns,
ImageNet-A included. Under head-only training, it wins nine of fourteen,
losing five of the seven category-naming columns. Thus, the final quarter of the
fine-tuning direction can reduce accuracy as well as robustness. The middle row
of \Cref{fig:alpha-wiseft} counts the benchmarks this holds for outright, the
ones an interior $\alpha$ beats both endpoints on by more than a point: four of
fourteen under head-only training, seven under LoRA and five on CLIP-L.

\paragraph{No group needs its own coefficient.}
Inside a group the benchmarks nearly share one best coefficient. Giving a group its own
best $\alpha$ rather than tuning per benchmark costs at most half a point of
top-1, and exactly nothing on four of the nine group-and-column pairs of
\Cref{fig:alpha-wiseft}. The groups differ from each other instead. The
dominant-object controls peak at $\alpha{=}0.25$ on all three columns and
fine-grained language at $0.75$ on all three, while category naming peaks at the
fine-tuned end itself on both head-only columns. That difference between
groups, not any spread inside one, is what a single global coefficient absorbs.

\paragraph{Reported results use no interpolation.}
Every result in \Cref{tab:recognition,tab:finegrained,tab:priorwork} uses the
fine-tuned head at $\alpha{=}1$. The reported comparisons therefore require no
interpolation coefficient. The complete grid documents this choice.

\paragraph{CLIP favors the fine-tuned endpoint.}
The CLIP-L column of the same figure supports a different operating point: every
region column peaks at $\alpha{=}1$. CLIP's frozen region readout fails
(\Cref{tab:priorwork}), so interpolation moves the model toward this weak
endpoint, and half of the COCO gain is already lost at $\alpha{=}0.25$.
Referring expressions are the exception. All three RefCOCO splits peak at an
intermediate $\alpha$, as the whole language group does on SigLIP2, while
PhraseCut and FG-OVD peak at $\alpha{=}1$ with the region columns. All three
controls peak at $\alpha{=}0.25$, above the tuned end and above the frozen
backbone wherever the frozen cell is measured.

\clearpage
\makeatletter\global\@colroom\@colht\global\vsize\@colht\makeatother
\raggedbottom
\bibliographystylesupp{aaai2027}
\bibliographysupp{references}

\end{document}